\documentclass{article}
\usepackage[final,main]{neurips_2026}

\usepackage[utf8]{inputenc}
\usepackage[T1]{fontenc}

\usepackage{amsmath,amssymb,amsthm,mathtools}

\usepackage{enumitem}

\usepackage{booktabs}
\usepackage{longtable}
\usepackage{array}
\usepackage{multirow}
\usepackage{subcaption}
\usepackage{graphicx}

\usepackage{algorithm}
\usepackage{algpseudocode}

\usepackage{microtype}
\usepackage{hyperref}
\usepackage{url}
\usepackage{xcolor}
\usepackage{nicefrac}
\usepackage{multicol}

\usepackage{tikz}
\usetikzlibrary{positioning,arrows.meta,patterns,shapes.geometric,calc,decorations.pathreplacing}

\usepackage{pgfplots}
\pgfplotsset{compat=1.18}
\usetikzlibrary{calc}

\usepackage[capitalize,noabbrev]{cleveref}

\crefname{assumption}{Assumption}{Assumptions}
\crefname{definition}{Definition}{Definitions}
\crefname{corollary}{Corollary}{Corollaries}
\crefname{proposition}{Proposition}{Propositions}
\crefname{lemma}{Lemma}{Lemmas}
\crefname{remark}{Remark}{Remarks}
\crefname{claim}{Claim}{Claims}

\theoremstyle{plain}
\newtheorem{theorem}{Theorem}[section]
\newtheorem{proposition}[theorem]{Proposition}
\newtheorem{lemma}[theorem]{Lemma}
\newtheorem{corollary}[theorem]{Corollary}

\theoremstyle{definition}
\newtheorem{definition}[theorem]{Definition}
\newtheorem{assumption}[theorem]{Assumption}
\theoremstyle{remark}
\newtheorem{remark}[theorem]{Remark}

\newtheorem*{theorem*}{Theorem}
\newtheorem*{proposition*}{Proposition}
\newtheorem*{lemma*}{Lemma}
\newtheorem*{corollary*}{Corollary}
\newtheorem*{conjecture*}{Conjecture}

\theoremstyle{plain}

\newcommand{\R}{\mathbb{R}}
\newcommand{\E}{\mathbb{E}}
\newcommand{\cX}{\mathcal{X}}
\newcommand{\cY}{\mathcal{Y}}
\DeclareMathOperator*{\argmin}{arg\,min}

\DeclareMathOperator{\Var}{Var}
\newcommand{\norm}[1]{\left\lVert #1 \right\rVert}
\newcommand{\abs}[1]{\left\lvert #1 \right\rvert}

\newcommand{\cN}{\mathcal{N}}
\newcommand{\cL}{\mathcal{L}}
\newcommand{\KL}{\mathrm{KL}}
\newcommand{\1}{\mathbf{1}}
\newcommand{\bg}{\mathrm{bg}}
\newcommand{\cR}{\mathcal{R}}

\definecolor{taskA}{HTML}{1F4E79}      %
\definecolor{taskB}{HTML}{B85C2A}      %
\definecolor{cfaxis}{HTML}{2E7D5B}     %
\definecolor{tcaxis}{HTML}{6B3FA0}     %
\definecolor{alarm}{HTML}{B33A3A}      %
\definecolor{neutral}{HTML}{4A4A4A}    %
\definecolor{light}{HTML}{D9D9D9}      %
\definecolor{verylight}{HTML}{F0F0F0}  %
\definecolor{mid}{HTML}{8C8C8C}        %

\definecolor{vit}{HTML}{1F4E79}        %
\definecolor{clipcol}{HTML}{B85C2A}    %
\definecolor{dino}{HTML}{2E7D5B}       %

\title{The Structural Bias of $\ell_2$-Regularized Cross-Entropy Heads in Class-Incremental Learning: Characterization, Limits, and a Gauge-Anchoring Fix}

\author{%
  Milad Khademi Nori \\
  Department of Computer Science\\
  Toronto Metropolitan University\\
  Toronto, ON, Canada\\
  \texttt{mkn@torontomu.ca} \\
  \And
  Guanghui Wang\thanks{Presenting author.} \\
  Department of Computer Science\\
  Toronto Metropolitan University\\
  Toronto, ON, Canada\\
  \texttt{wangcs@torontomu.ca} \\
}

\begin{document}

\maketitle

\begin{abstract}
Class-incremental learners that train an $\ell_2$-regularized softmax head separately on each task inherit a structural cross-task bias that no data or tuning removes. Assuming Gaussian features with shared covariance, we characterize the bias in closed form. Each task's head anchors at its centroid, so all cross-task decisions shift by one fixed offset, identical for all class pairs. The offset survives vanishing weight decay and is invariant to sample size and task order. That invariance makes the diagnosis falsifiable, and the correction is applied as one line at evaluation time. The margin a stronger backbone provides is the same quantity that enlarges the offset. We construct geometries where cross-task error stays bounded away from zero at any margin, and geometries where it tends to one. Under a testable separation condition, confusion decays exponentially. \emph{Post-hoc de-centering} adds the offset to each task's weights and one scalar to its thresholds, matching the Bayes-optimal cross-task discriminator in the population limit. The same operation underlies LDA-style heads (SLDA, FeCAM, NCM). We identify it as the per-task affine correction that eliminates the structural bias, supported by an empirical diagnostic on five published methods and a finite-sample analysis. On the benchmarks the released protocol regenerates, the correction's effect is mixed
and is reported as measured: the ordering WT $<$ FIX $<$ J holds on the two DomainNet
configurations (DINOv2 $50.6 < 53.1 < 68.3$; CLIP $53.8 < 62.9 < 71.5$), with the
scale-matched correction recovering the gap on one of the three DomainNet backbones
(DINOv2, $93\%$) and over-correcting on the other two, while on CIFAR-100 the unscaled
correction lands $24$ to $40$ points below the accepted values and below the
within-task baseline. The accepted recovery range of $82$--$94\%$ of the
joint--sequential gap (mean $90.5\%$) is not reproduced under the released protocol and
is withdrawn; the benchmark rows the released code cannot regenerate are withdrawn to
the provenance ledger, and every remaining empirical number is regenerated from the
released caches.
\end{abstract}

\noindent Code available at \url{https://github.com/miladkhademinori/structural-bias}

\section{Introduction}
\label{sec:intro}

Class-incremental learning (CIL) with frozen pretrained backbones is the dominant continual-classification paradigm, with prompt-based~\citep{wang2022learning,wang2022dualprompt,smith2023coda} and adapter- or projection-based~\citep{zhang2023slca,mcdonnell2023ranpac,zhou2024expandable} families routinely reaching $80$--$90\%$ final accuracy~\citep{masana2020class,zhou2024revisiting}. We argue this picture obscures a structural issue in the standard head, the $\ell_2$-regularized softmax cross-entropy classifier trained on one task at a time.

The head carries a population-level bias on cross-task discriminators. The bias survives vanishing weight-decay strength $\lambda$, unlimited per-task data (sample size $n_t$), and unbounded inter-task margin $\gamma_{\min}$, the smallest squared Mahalanobis distance between task centroids (\Cref{sec:setup}, \eqref{eq:gamma}). Worse, the bias grows as the backbone improves: its size scales with that same margin (\Cref{thm:bias}). On unfavourable feature geometries, the cross-task error converges to $1$, however strong the backbone.

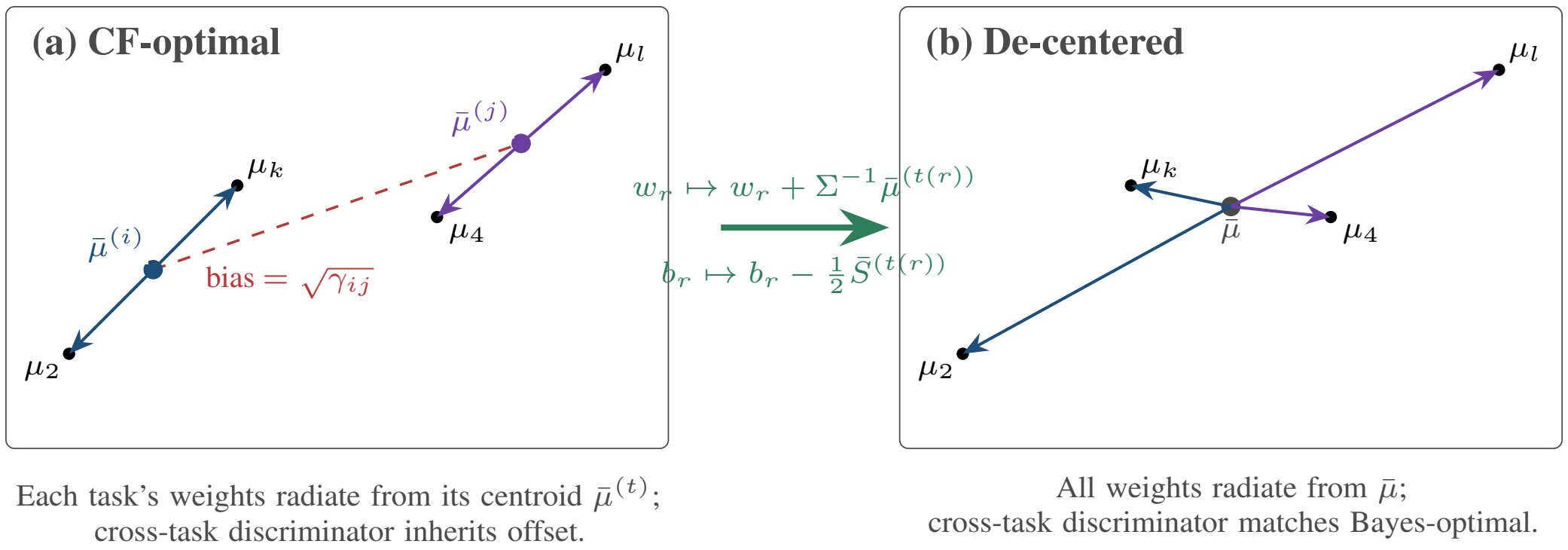
\begin{figure}[t]
\centering
\resizebox{\linewidth}{!}{%
\begin{tikzpicture}[
    scale=0.85,
    every node/.style={font=\small},
    classmark/.style={circle, fill=black, inner sep=1pt},
    centroid/.style={circle, draw=black, fill=white, line width=0.5pt, inner sep=1.4pt},
    weightarrow/.style={-{Stealth[length=2mm, width=1.6mm]}, line width=0.7pt},
    transformarrow/.style={-{Stealth[length=4mm, width=3mm]}, line width=1.4pt, cfaxis},
]

\begin{scope}[shift={(0, 0)}]

\coordinate (mubari) at (1.0, 0.2);
\coordinate (mubarj) at (4.5, 1.4);
\coordinate (mu_k)   at (1.8, 1.0);
\coordinate (mu_2)   at (0.2, -0.6);
\coordinate (mu_l)   at (5.3, 2.1);
\coordinate (mu_4)   at (3.7, 0.7);

\draw[neutral, line width=0.3pt, rounded corners=2pt]
    (-0.4, -1.5) rectangle (5.9, 2.7);
\node[anchor=north west, font=\small\bfseries, neutral]
    at (-0.3, 2.65) {(a) CF-optimal};

\draw[alarm, dashed, line width=0.6pt] (mubari) -- (mubarj);

\node[classmark] at (mu_k) {};
\node[classmark] at (mu_2) {};
\node[classmark] at (mu_l) {};
\node[classmark] at (mu_4) {};

\node[anchor=south west, font=\scriptsize, fill=white, inner sep=0.5pt] at ($(mu_k) + (0.06, 0.04)$) {$\mu_k$};
\node[anchor=north east, font=\scriptsize, fill=white, inner sep=0.5pt] at ($(mu_2) + (-0.04, -0.04)$) {$\mu_2$};
\node[anchor=south west, font=\scriptsize, fill=white, inner sep=0.5pt] at ($(mu_l) + (0.06, 0.04)$) {$\mu_l$};
\node[anchor=north west, font=\scriptsize, fill=white, inner sep=0.5pt] at ($(mu_4) + (0.08, -0.04)$) {$\mu_4$};

\node[centroid, taskA] at (mubari) {};
\node[anchor=south east, font=\scriptsize, taskA, fill=white, inner sep=0.5pt] at ($(mubari) + (-0.04, 0.04)$)
    {$\bar\mu^{(i)}$};
\node[centroid, tcaxis] at (mubarj) {};
\node[anchor=south east, font=\scriptsize, tcaxis, fill=white, inner sep=0.5pt] at ($(mubarj) + (-0.06, 0.04)$)
    {$\bar\mu^{(j)}$};

\draw[weightarrow, taskA] (mubari) -- (mu_k);
\draw[weightarrow, taskA] (mubari) -- (mu_2);
\draw[weightarrow, tcaxis] (mubarj) -- (mu_l);
\draw[weightarrow, tcaxis] (mubarj) -- (mu_4);

\node[anchor=north, font=\scriptsize, alarm, fill=white, inner sep=1pt]
    at (2.3, 0.28)
    {bias $= \sqrt{\gamma_{ij}}$};

\node[anchor=north, font=\scriptsize, neutral, align=center, text width=5.4cm]
    at (2.75, -1.62)
    {Each task's weights radiate from its centroid $\bar\mu^{(t)}$;\\cross-task discriminator inherits offset.};

\end{scope}

\begin{scope}[shift={(6.4, 0)}]
\draw[transformarrow] (0, 0.6) -- (1.6, 0.6);
\node[anchor=south, font=\scriptsize, cfaxis, align=center] at (0.8, 0.7)
    {$w_r \mapsto w_r + \Sigma^{-1}\bar\mu^{(t(r))}$};
\node[anchor=north, font=\scriptsize, cfaxis, align=center] at (0.8, 0.5)
    {$b_r \mapsto b_r - \tfrac{1}{2}\bar S^{(t(r))}$};
\end{scope}

\begin{scope}[shift={(8.5, 0)}]

\coordinate (mubar)  at (2.75, 0.8);
\coordinate (mu_k_b) at (1.8, 1.0);
\coordinate (mu_2_b) at (0.2, -0.6);
\coordinate (mu_l_b) at (5.3, 2.1);
\coordinate (mu_4_b) at (3.7, 0.7);

\draw[neutral, line width=0.3pt, rounded corners=2pt]
    (-0.4, -1.5) rectangle (5.9, 2.7);
\node[anchor=north west, font=\small\bfseries, neutral]
    at (-0.3, 2.65) {(b) De-centered};

\node[classmark] at (mu_k_b) {};
\node[classmark] at (mu_2_b) {};
\node[classmark] at (mu_l_b) {};
\node[classmark] at (mu_4_b) {};

\node[anchor=south west, font=\scriptsize, fill=white, inner sep=0.5pt] at ($(mu_k_b) + (0.06, 0.04)$) {$\mu_k$};
\node[anchor=north east, font=\scriptsize, fill=white, inner sep=0.5pt] at ($(mu_2_b) + (-0.04, -0.04)$) {$\mu_2$};
\node[anchor=south west, font=\scriptsize, fill=white, inner sep=0.5pt] at ($(mu_l_b) + (0.06, 0.04)$) {$\mu_l$};
\node[anchor=north west, font=\scriptsize, fill=white, inner sep=0.5pt] at ($(mu_4_b) + (0.08, -0.04)$) {$\mu_4$};

\node[centroid, neutral] at (mubar) {};
\node[anchor=north, font=\scriptsize, neutral, fill=white, inner sep=0.5pt] at ($(mubar) + (0, -0.10)$)
    {$\bar\mu$};

\draw[weightarrow, taskA] (mubar) -- (mu_k_b);
\draw[weightarrow, taskA] (mubar) -- (mu_2_b);
\draw[weightarrow, tcaxis] (mubar) -- (mu_l_b);
\draw[weightarrow, tcaxis] (mubar) -- (mu_4_b);

\node[anchor=north, font=\scriptsize, neutral, align=center, text width=5.4cm]
    at (2.75, -1.62)
    {All weights radiate from $\bar\mu$;\\cross-task discriminator matches Bayes-optimal.};

\end{scope}

\end{tikzpicture}}

\caption{Geometry of post-hoc de-centering (Definition~\ref{def:fix}). 
\textbf{(a)}~Under within-task softmax with $\ell_2$ regularization, 
the CF-optimal head fixes the gauge per task (Lemma~\ref{lem:gauge}); 
task~$i$'s weights $w_r^\dagger$ radiate from $\bar\mu^{(i)}$, 
task~$j$'s from $\bar\mu^{(j)}$, so every cross-task discriminator
inherits the weight-space offset $\Sigma^{-1}(\bar\mu^{(j)} - \bar\mu^{(i)})$
with $\Sigma$-norm $\sqrt{\gamma_{ij}}$ (\Cref{thm:bias}). \textbf{(b)}~The
correction rigidly translates each task's weight cloud so that all
weights radiate from the global origin $\bar\mu$. The class 
means and the within-task discriminator differences (Remark~\ref{rem:fix-within}) 
are unchanged; cross-task discriminators 
$w_k^{\mathrm{fix}} - w_l^{\mathrm{fix}} = \Sigma^{-1}(\mu_k - \mu_l)$ 
match the Bayes-optimal head exactly (\Cref{thm:fix}).}
\label{fig:gauge-anchor}
\label{fig:gauge-mismatch} %
\end{figure}

The bias has a closed form under our working assumption (Assumption~\ref{ass:gauss}): backbone features of each class are Gaussian with a shared covariance $\Sigma$, and the CF-optimal weight for class $r$ (Definition~\ref{def:cf-optimal}) is $w_r^\dagger = \Sigma^{-1}(\mu_r - \bar\mu^{(t)})$, with $\mu_r$ the class feature mean and $\bar\mu^{(t)}$ the average over the classes of task $t$. The softmax leaves each task free to choose its own weight origin; regularization pins that origin to the task centroid (the gauge). Joint training would pin all weights to one global origin, and \Cref{fig:gauge-anchor} draws the mismatch.

For two classes from different tasks, the cross-task discriminator --- the pair (weight difference, threshold difference) --- alone decides every comparison of those two classes. For the sequentially trained head it is off by one fixed vector, $\Sigma^{-1}(\bar\mu^{(j)} - \bar\mu^{(i)})$, of size $\sqrt{\gamma_{ij}}$, the inter-task centroid distance (\Cref{thm:bias}); the same vector for every class pair in the block (Corollary~\ref{cor:invariance}), surviving vanishing weight decay and invariant to sample size and task order (Corollary~\ref{cor:invariants}). Hence the paradox of the opening paragraph: the same improvement that enlarges the margin enlarges the bias.

\begin{figure*}[t]
\centering
\includegraphics[width=1.0\linewidth]{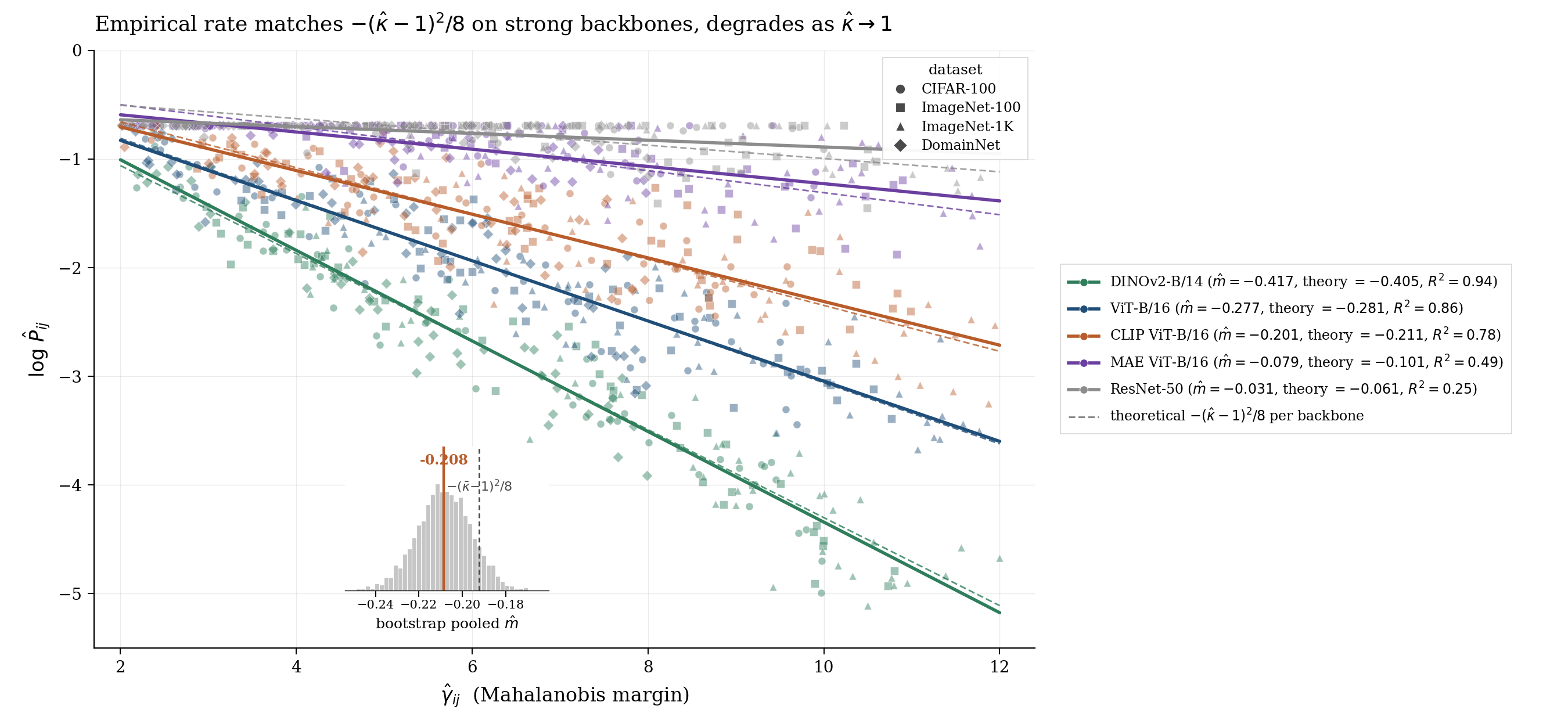}
\caption{Empirical $\log \hat P_{ij}$ versus inter-task margin $\hat\gamma_{ij}$
across $1000$ cross-task pairs ($200$ per backbone, aggregated over CIFAR-100,
ImageNet-100, ImageNet-1K, and DomainNet); DomainNet enters as
the shared-label, domains-as-tasks stress test that violates the
disjoint-label-set assumption (\Cref{sec:experiments}). Solid lines are per-backbone OLS
fits; dashed lines are theoretical predictions $-(\hat\kappa-1)^2/8$ from
\Cref{thm:kappa-bound}, anchored at each backbone's data centroid. The exhibit
plots the accepted fits. Under the released protocol the regenerated slopes are
negative on every backbone and shallower than the kappa-derived predictions by
factors of 1.7 to 3.3 (R$^2$ 0.32 to 0.81), and the accepted agreement statements
are withdrawn to the provenance ledger. The inset shows the distribution of
pooled bootstrap slope estimates ($n = 2000$ resamples) of the accepted pooled
slope ($-0.208$) against the theoretical pooled prediction
($-(\bar\kappa - 1)^2/8 = -0.192$ for mean $\bar\kappa = 2.24$).}
\label{fig:rate-validation}
\end{figure*}

Whether the bias is destructive depends on geometry. When cross-class distances exceed inter-task distances by a factor $\kappa > 1$ (squared: $D_{kl} \geq \kappa^2 \gamma_{ij}$; Assumption~\ref{ass:kappa}), task confusion decays exponentially in the margin; the rate matches prototype heads at $\kappa = 2$ (\Cref{thm:kappa-bound}). As $\kappa$ approaches $1$, we construct configurations where confusion stays bounded away from zero or tends to one, no matter the margin (\Cref{thm:negative-quarter,thm:negative-one}, \Cref{fig:negative-constructions}). No unconditional bound exists; a head-level modification is required. The measured cross-task rates against this prediction are exhibited in \Cref{fig:rate-validation}.

We propose \emph{post-hoc de-centering} (Definition~\ref{def:fix}): an evaluation-time correction
that adds each task's centroid offset to its weights and one scalar to its thresholds;
training is unchanged. \Cref{thm:fix} proves the de-centered head matches the
Bayes-optimal cross-task discriminator, restoring an unconditional bound on task
confusion (Corollary~\ref{cor:fix-bound}). Our contributions are threefold: a gauge-theoretic
derivation of the correction from the structural bias on cross-entropy heads; a
falsifiable empirical diagnostic across five published CIL methods; and a
finite-sample analysis whose $n_t^{-1/4}$ rate is a signature of the bias.

The
empirical riders on these contributions are reported as measured under the released
protocol wherever it regenerates them; rows without a run record carry per-row
provenance in the tables, and accepted values sit in the provenance ledger. The
accepted gap-recovery range of $82$--$94\%$ (mean $90.5$) is not reproduced: on
CIFAR-100, de-centering lands $24$ to $40$ points below the accepted values and below
the uncorrected head ($46.2$ to $62.5$ against accepted $85.7$ to $86.5$); on
DomainNet the ordering WT $<$ FIX $<$ J holds ($50.6 < 53.1 < 68.3$ DINOv2; $53.8 <
62.9 < 71.5$ CLIP) and the scale-matched correction recovers the gap on one of three
backbones (DINOv2, $93\%$), over-correcting on the other two. The accepted
bias-direction cosine of at least $0.92$ corresponds to neither regenerated statistic
family (pair-averaged $0.986$ to $0.9997$, the gauge identity; per-pair $0.22$ to
$0.35$ with cross-pair CV $0.21$ to $0.32$), so agreement is tested and reported per
pair and the accepted floor is withdrawn. The regenerated OLS rate slopes are negative
on every backbone and shallower than the kappa-derived prediction by factors of $1.7$
to $3.3$ (CLIP $-0.045$ against $-0.0755$; ViT $-0.053$ against $-0.176$; $R^2$
$0.32$ to $0.81$), and the within-$5\%$ agreement claim is withdrawn. The diagnostic
recovers $\sim 6$ accuracy points on pure within-task CE methods
(\Cref{tab:diagnostic}); its released checkpoints were not retrained. The correction
also has a precise connection to classical discriminant methods, which we now state.

\textbf{Relation to LDA-based class-incremental classifiers.}
Several CIL methods use shared-covariance LDA discriminants as classifier heads (SLDA~\citep{hayes2020slda}, FeCAM~\citep{goswami2023fecam}, NCM heads in the iCaRL family~\citep{icarl}); post-hoc de-centering (Definition~\ref{def:fix}) produces exactly this discriminant in the population limit. Our contribution is not the discriminant but the identification of the closed-form structural bias of the trained head, of which this discriminant is the unique per-task affine correction (\Cref{thm:fix}), together with the diagnostic apparatus ($\kappa$, cosine, predicted slope) and the finite-sample analysis (\Cref{thm:lambda-schedule}) absent from prior LDA-CIL work (extended remarks in \Cref{app:fix-extended}).

\paragraph{Paper roadmap.}
\Cref{sec:setup} fixes notation and the working assumption. \Cref{sec:bias} derives the closed form and the structural bias (\Cref{thm:closedform,thm:bias}); \Cref{sec:negative} establishes the negative constructions and the conditional positive rate. \Cref{sec:fix} introduces post-hoc de-centering, proves its exactness, and states the finite-sample schedule. \Cref{sec:experiments} reports the regenerated benchmark record, the diagnostic on five published methods, and the controls. Proofs and extended material occupy \Cref{app:notation} onward. Throughout, withdrawn accepted-run values are named as such and live in the provenance ledger; every remaining number is regenerated from the released caches.

\section{Setup}
\label{sec:setup}

We consider
class-incremental learning over $T$ tasks with disjoint task-specific label subsets $\cY^{(t)}$ of size $C$, $\cY = \bigcup_t \cY^{(t)}$, $|\cY| = N = TC$, uniform global prior $\pi_y = 1/N$. At phase $t$, the learner observes $(x, y)$ with $y \in \cY^{(t)}$ and produces, after phase $T$, a single classifier over the full label set. A frozen pretrained backbone $\phi: \cX \to \R^d$ is given. For each class $r$ write $\mu_r := \E[\phi(x) \mid y = r]$, per-task centroids $\bar\mu^{(t)} := \tfrac{1}{C}\sum_{r \in \cY^{(t)}} \mu_r$, and global centroid $\bar\mu := \tfrac{1}{N}\sum_r \mu_r$. The inter-task Mahalanobis margin and cross-class distance are
\begin{equation}
\label{eq:gamma}
\gamma_{ij} := \norm{\bar\mu^{(i)} - \bar\mu^{(j)}}_{\Sigma^{-1}}^2, \qquad
D_{kl} := \norm{\mu_k - \mu_l}_{\Sigma^{-1}}^2, \qquad
\gamma_{\min} := \min_{i \neq j} \gamma_{ij},
\end{equation}
where $\Sigma$ is the pooled within-class covariance under the following assumption. A complete index of the notation, with defining formulas, is given in \Cref{tab:notation} in \Cref{app:notation}.

\begin{assumption}[Gaussian class-conditionals, shared full-rank covariance]
\label{ass:gauss}
All of the following hold:
(i) Gaussian features: $\phi(x) \mid y = r \,\sim\, \cN(\mu_r, \Sigma_r)$ for every class $r \in \cY$;
(ii) shared covariance: $\Sigma_r = \Sigma$ for all $r \in \cY$;
(iii) full rank: $\Sigma \succ 0$.
\end{assumption}

\textbf{Practical scope.} Assumption~\ref{ass:gauss} describes the regime where frozen layer-normalized backbones empirically sit: approximately Gaussian class-conditional features with near-shared covariance, which is why the analysis applies directly to natural-image benchmarks. On those benchmarks the bias direction is tested per pair under the released protocol, with both statistic families and their accepted-value withdrawals reported in \Cref{sec:experiments} (\Cref{tab:bias-direction}).

The assumption fails in two measurable ways --- heteroskedasticity (the $\Sigma_r$ differ across classes; \Cref{thm:closedform,thm:bias} hold only to first order in $\norm{\Sigma_r - \Sigma}$) and aliasing (the no-aliasing constant $\kappa$ of Assumption~\ref{ass:kappa}, computable from training features before any head is trained; pure within-task CE methods leave $3$--$8\%$ of cross-task pairs with $\hat\kappa < 1$, exactly where Corollary~\ref{cor:no-uniform-bound} rules out a uniform bound). Both failure modes carry empirical signatures and are checkable in advance, so the theory's applicability is decidable before committing to a training run; the signatures are tabulated in \Cref{app:notation}.

The classifier head is linear over backbone features: $\ell_r(x) := w_r^\top \phi(x) + b_r$. The standard $\ell_2$-regularized softmax cross-entropy with weight-decay strength $\lambda > 0$ on a class-$y$ batch is
\begin{equation}
\label{eq:ce-full}
\cL_{\mathrm{full}}(W, b; x, y) = -\log \frac{\exp(\ell_y(x))}{\sum_{r \in \cY} \exp(\ell_r(x))} + \tfrac{\lambda}{2}\sum_r \norm{w_r}^2 + \tfrac{\lambda}{2}\sum_r b_r^2,
\end{equation}
which we call \emph{full softmax}. We regularize biases as well as weights with the same $\lambda$; this breaks the residual $1$-dimensional bias gauge in within-task training and selects $\sum_{r \in \cY^{(t)}} b_r = 0$. Class-incremental learners cannot evaluate \eqref{eq:ce-full} since future classes are unseen and rehearsal-free methods discard past data; essentially every CE-based CIL method since iCaRL~\citep{icarl} therefore trains with a \emph{within-task softmax}:
\begin{equation}
\label{eq:ce-within}
\cL_{\mathrm{within}}^{(t)}(W, b; x, y) = -\log \frac{\exp(\ell_y(x))}{\sum_{r \in \cY^{(t)}} \exp(\ell_r(x))} + \tfrac{\lambda}{2} \sum_{r \in \cY^{(t)}} (\norm{w_r}^2 + b_r^2),
\end{equation}
where partition and regularizer range only over the current task's classes; heads for previously seen or future classes are not updated.

\begin{definition}[$\lambda \to 0^+$ population limit]
\label{def:pop-limit}
Fix weight-decay strength $\lambda > 0$ and per-task sample size $n_t$. The population limit of sequential within-task training under \eqref{eq:ce-within} is the iterated limit taken in two stages: (i) $n_t \to \infty$: each phase-$t$ sub-head is replaced by the minimizer of the population within-task risk $\E_{(x,y) \sim p^{(t)}}[\cL_{\mathrm{within}}^{(t)}]$, where $p^{(t)}$ is the distribution of $(x,y)$ restricted to labels $y \in \cY^{(t)}$; (ii) that minimizer converges as the weight decay vanishes ($\lambda \to 0^+$). Closed-form statements about the limiting head, in particular \Cref{thm:closedform,thm:bias}, hold at stage (ii) unless stated otherwise; finite-$\lambda$ and finite-$n_t$ deviations are quantified in \Cref{sec:finite-sample}.
\end{definition}

We follow~\citet{khademi2025task} in decomposing the population risk into pairwise losses:
\begin{equation}
\label{eq:pairwise}
P_{kl} := \Pr_{x \sim p(\cdot \mid y = k)}[\ell_l(x) > \ell_k(x)], \qquad |P_{ij}| := \sum_{k \in \cY^{(i)}, l \in \cY^{(j)}} P_{kl},
\end{equation}
the probability the head ranks the wrong class $l$ above true class $k$, summed over off-diagonal task blocks. Controlling $|P_{ij}|$ for $i \neq j$ is the structural problem of class-incremental learning.

\begin{definition}[Cross-task discriminator]
\label{def:xdisc}
Let $(W,b)$ be a head and $k \neq l$ two classes. The discriminator between $k$ and $l$ is the pair $(w_k - w_l,\, b_k - b_l)$: its first entry is the weight part, its second the threshold part. It determines every comparison of $k$ against $l$, since $\ell_k(x) > \ell_l(x)$ holds exactly when $(w_k - w_l)^\top \phi(x) + (b_k - b_l) > 0$. If $t(k) \neq t(l)$, say $k \in \cY^{(i)}$, $l \in \cY^{(j)}$, $i \neq j$, the pair $(k,l)$ is a cross-task class pair and $(w_k - w_l, b_k - b_l)$ a cross-task discriminator; otherwise it is within-task. Under Assumption~\ref{ass:gauss} with uniform priors, the Bayes-optimal discriminator has weight part $\Sigma^{-1}(\mu_k - \mu_l)$ and threshold part $-\tfrac12(\mu_k^\top \Sigma^{-1}\mu_k - \mu_l^\top \Sigma^{-1}\mu_l)$.
\end{definition}

\begin{definition}[CF-optimal head]
\label{def:cf-optimal}
The catastrophic-forgetting-optimal (CF-optimal) head $(W^\dagger, b^\dagger)$ is the population limit of sequential within-task training (the $n_t \to \infty$ stage of Definition~\ref{def:pop-limit}): $(w_r^\dagger, b_r^\dagger)$ for $r \in \cY^{(t)}$ minimize $\E_{(x,y) \sim p^{(t)}}[\cL_{\mathrm{within}}^{(t)}]$ at phase $t$ ($p^{(t)}$ is the distribution of $(x,y)$ restricted to labels $y \in \cY^{(t)}$) and are never modified subsequently.
\end{definition}

Any cross-task error of the CF-optimal head $(W^\dagger, b^\dagger)$ of Definition~\ref{def:cf-optimal} is a property of the within-task objective itself, not of optimization difficulty, finite samples, or sequential update interference.

\textbf{The geometric view.} Under within-task training, weights radiate from the per-task centroid $\bar\mu^{(t)}$; jointly, from the global centroid $\bar\mu$ (\Cref{thm:closedform}, Remark~\ref{rem:full-vs-within}); the bias is the $\sqrt{\gamma_{ij}}$ origin mismatch (\Cref{sec:bias}); \Cref{fig:gauge-anchor} draws both with the correction (Definition~\ref{def:fix}).

\textbf{One negative example.} \Cref{fig:negative-constructions} previews why no unconditional bound can hold: an anti-aligned task pair keeps the cross-task error flat at $\Phi(-1/\sqrt{2}) \approx 0.24$ for every inter-task margin (\Cref{thm:negative-quarter}), and a single outlier class drives it to $1$ (\Cref{thm:negative-one}); the Bayes head eliminates the bias in the first case only.

\section{The Closed Form and the Structural Bias}
\label{sec:closedform}
\label{sec:bias}

We derive the CF-optimal head in three steps --- a block-decoupling lemma, a gauge-fix lemma, and a closed-form theorem under Assumption~\ref{ass:gauss} (proofs in \Cref{app:closedform}) --- and read off the structural bias it induces on cross-task discriminators.

\begin{lemma}[Block decoupling]
\label{lem:block}
Let $(W^\dagger, b^\dagger)$ be the CF-optimal head of Definition~\ref{def:cf-optimal}. For each task $t$, $\{(w_r^\dagger, b_r^\dagger) : r \in \cY^{(t)}\}$ are the unique minimizers of
\begin{equation}
\label{eq:per-task}
\cR^{(t)}(W^{(t)}, b^{(t)}) := \E_{(x, y) \sim p^{(t)}}\!\left[ -\log \frac{\exp(\ell_y(x))}{\sum_{r \in \cY^{(t)}} \exp(\ell_r(x))} \right] + \tfrac{\lambda}{2} \sum_{r \in \cY^{(t)}} (\norm{w_r}^2 + b_r^2),
\end{equation}
and depend on no class statistics outside $\cY^{(t)}$.
\end{lemma}

Lemma~\ref{lem:block} is the operational meaning of CF-optimal training: each task's sub-head sees only its own data and classes, so the cross-task structure of the head is determined by the per-task subproblems alone.

\begin{lemma}[Gauge fix]
\label{lem:gauge}
At the minimizer of \eqref{eq:per-task}, the per-task weights and biases satisfy $\sum_{r \in \cY^{(t)}} w_r^\dagger = 0$ and $\sum_{r \in \cY^{(t)}} b_r^\dagger = 0$.
\end{lemma}

The within-task softmax has a $(d+1)$-dimensional gauge freedom (joint shifts $w_r \mapsto w_r + v$, $b_r \mapsto b_r + c$ leave its probabilities unchanged); the $\ell_2$ regularizer on both $W$ and $b$ breaks it, selecting the unique minimum-norm representative on the gauge orbit.

\begin{theorem}[Closed form of the CF-optimal head]
\label{thm:closedform}
Assume (H1) Assumption~\ref{ass:gauss} (Gaussian class-conditionals with shared full-rank covariance), and (H2) the $\lambda \to 0^+$ population limit of Definition~\ref{def:pop-limit}. Then, for every task $t$ and every $r \in \cY^{(t)}$, the CF-optimal head satisfies
\begin{equation}
\label{eq:Wstar}
w_r^\dagger = \Sigma^{-1}(\mu_r - \bar\mu^{(t)}), \qquad
b_r^\dagger = -\tfrac{1}{2} \mu_r^\top \Sigma^{-1} \mu_r + \tfrac{1}{2C} \sum_{s \in \cY^{(t)}} \mu_s^\top \Sigma^{-1} \mu_s,
\end{equation}
at stage (ii) of (H2).
\end{theorem}

\emph{In words: the within-task head weights are the class means relative to the task centroid, whitened by the shared covariance and shrunk by the weight decay.}

\begin{remark}[Fixed-$\lambda$ shrinkage]
\label{rem:shrinkage}
At fixed $\lambda > 0$, before stage (ii) of (H2), both coordinates of \eqref{eq:Wstar} hold up to a first-order multiplicative shrinkage by $(1 - \lambda \alpha_t)$, where $\alpha_t > 0$ is a task-specific constant that does not depend on $r$; higher-order corrections in $\lambda$ are not characterized.
\end{remark}

\Cref{thm:closedform} is the LDA discriminant centered at the per-task mean~\citep{efron1975efficiency}; the centering $\bar\mu^{(t)}$ is local to task $t$, generally different from the global centroid $\bar\mu$, and no $\lambda > 0$ repositions it (first-order shrinkage preserves the direction of $w_r^\dagger$).

\begin{remark}[Comparison with full softmax]
\label{rem:full-vs-within}
Under full softmax \eqref{eq:ce-full} on jointly available data, the analogous calculation gives $w_r^\star = \Sigma^{-1}(\mu_r - \bar\mu)$ at the global centroid $\bar\mu$. The two heads differ by the inter-task offset $w_r^\star - w_r^\dagger = \Sigma^{-1}(\bar\mu^{(t(r))} - \bar\mu)$. This offset is the only difference between joint training and CF-optimal sequential training in the population.
\end{remark}

The mismatch between the per-task centering $\bar\mu^{(t)}$ of \Cref{thm:closedform} and the global centering of joint training (Remark~\ref{rem:full-vs-within}) produces a population-level bias on cross-task discriminators. Comparing the CF-optimal head with the Bayes-optimal cross-task discriminator under Assumption~\ref{ass:gauss} with uniform priors~\citep{DudaHart2nd} pins it down.

\begin{theorem}[Structural bias of the CF-optimal head]
\label{thm:bias}
Assume (H1) Assumption~\ref{ass:gauss} (Gaussian class-conditionals with shared full-rank covariance), and (H2) the $\lambda \to 0^+$ population limit of Definition~\ref{def:pop-limit}. Then the weight part of the cross-task discriminator (Definition~\ref{def:xdisc}) at the CF-optimal head differs from its Bayes-optimal counterpart $\Sigma^{-1}(\mu_k - \mu_l)$ by
\begin{equation}
\label{eq:bias}
\big(w_k^\dagger - w_l^\dagger\big) - \Sigma^{-1}\big(\mu_k - \mu_l\big) = \Sigma^{-1}\big(\bar\mu^{(j)} - \bar\mu^{(i)}\big),
\end{equation}
for every cross-task class pair $k \in \cY^{(i)}$, $l \in \cY^{(j)}$, $i \ne j$. The offset is one fixed vector per task block (Corollary~\ref{cor:invariance}) and has $\Sigma$-norm $\sqrt{\gamma_{ij}}$, where for weight vectors $\norm{w}_{\Sigma}^2 := w^{\top} \Sigma\, w$ (the threshold gap is resolved two paragraphs below).
\end{theorem}

The proof is direct from \Cref{thm:closedform} (full derivation in \Cref{app:bias}). The inter-task margin $\gamma_{ij}$ is the quantity a stronger backbone is supposed to make large, and the concurrent prototype-based envelope for task confusion decays as $\exp(-\gamma_{ij}/8)$ (our shared-covariance convention for $\gamma_{ij}$ differs from the pair-averaged convention of \citet{khademi2026mahalanobis}); \Cref{thm:bias} says the cross-entropy head's bias \emph{grows} with the same quantity.

\begin{corollary}[Class-pair invariance]
\label{cor:invariance}
Under (H1)--(H2) (Assumption~\ref{ass:gauss} and the $\lambda \to 0^+$ population limit of Definition~\ref{def:pop-limit}), the bias $\Sigma^{-1}(\bar\mu^{(j)} - \bar\mu^{(i)})$ is the same vector for all $C^2$ cross-task class pairs $(k, l) \in \cY^{(i)} \times \cY^{(j)}$.
\end{corollary}

Corollary~\ref{cor:invariance} reduces the cross-task block of the head from a $C^2$-parameter object to a single $d$-dimensional offset per task pair: every cross-task discriminator in block $(i,j)$ is translated by the same fixed vector, and a single per-task correction can in principle cancel the entire $C^2$-block of bias simultaneously (\Cref{sec:fix}).

\begin{corollary}[Invariants of the bias]
\label{cor:invariants}
The bias $\Sigma^{-1}(\bar\mu^{(j)} - \bar\mu^{(i)})$ in \eqref{eq:bias} is independent of (i) the weight decay as the decay vanishes (at fixed decay, the offset is preserved to first order), (ii) the per-task sample size $n_t$ in the population limit, (iii) task ordering, (iv) the class pair $(k, l)$ within block $(i, j)$, and (v) the inter-task margin $\gamma_{ij}$, except in magnitude: the direction does not depend on $\gamma_{ij}$, and the magnitude scales as $\sqrt{\gamma_{ij}}$.
\end{corollary}

Item (v) is the most consequential: strengthening the backbone enlarges the magnitude of the bias proportionally to $\sqrt{\gamma_{ij}}$; whether this produces worse cross-task error is the subject of \Cref{sec:negative}. The companion threshold gap, computed in \Cref{app:bias} (equation~\eqref{eq:thresh-gap}), depends only on the task pair (a scalar shift, not an angular bias) and is absorbed by the correction of \Cref{sec:fix}.

\section{Negative and Conditional Results}
\label{sec:negative}
\label{sec:positive}

\Cref{thm:bias} establishes that the structural bias has magnitude $\sqrt{\gamma_{ij}}$ in $\Sigma$-norm. Whether this magnitude translates into cross-task misclassification depends on alignment: if the bias direction is orthogonal to the cross-class direction, it does not affect classification; if aligned, it rotates the decision boundary directly across the cross-class margin. We exhibit two configurations: the first (\Cref{thm:negative-quarter}) is anti-aligned and produces cross-task error converging to a positive constant independent of $\gamma_{\min}$; the second (\Cref{thm:negative-one}) sharpens this to error converging to $1$. Together they rule out any unconditional exponential bound (Corollary~\ref{cor:no-uniform-bound}). The synthetic experiment of \Cref{sec:exp:synthetic} verifies both predictions by direct sequential training and falsifies the alternative hypothesis that the bias is a finite-sample or optimization artifact.

\begin{theorem}[Anti-aligned construction]
\label{thm:negative-quarter}
There exists a family of configurations $(\phi_a)_{a > 0}$ satisfying Assumption~\ref{ass:gauss}, with $T = 2$, $C = 2$, $d = 2$, $\Sigma = I$, and class means
\begin{equation}
\label{eq:neg-config}
\mu_1 = e_1, \quad \mu_2 = -e_1, \quad \mu_3 = a e_1 + e_2, \quad \mu_4 = a e_1 - e_2,
\end{equation}
such that $\gamma_{12}(\phi_a) = a^2 \to \infty$ as $a \to \infty$, and yet for every $\lambda \geq 0$ and every $a > 0$,
$P_{13}(W^\dagger, b^\dagger; \phi_a) = \Phi(-1/\sqrt{2}) \approx 0.2398$
(writing $P_{kl}(W, b; \phi)$ for the $P_{kl}$ of \eqref{eq:pairwise} with head and configuration explicit; by symmetry, the same value holds for $P_{14}, P_{23}, P_{24}$).
\end{theorem}

The Bayes-optimal error on this construction, $\Phi(-\tfrac12 \sqrt{(a-1)^2 + 1}) \to 0$ as $a \to \infty$, contrasts with the flat CF-optimal error of \Cref{thm:negative-quarter}; the gap between the two curves is the structural bias drawn in \Cref{fig:negative-constructions} (full proof in \Cref{app:antialigned}).

\begin{theorem}[Catastrophic construction]
\label{thm:negative-one}
There exists a family of configurations $(\psi_a)_{a > 0}$ satisfying Assumption~\ref{ass:gauss}, with $T = 2$, $C_1 = 2$, $C_2 = 3$ (per-task counts $C_t$ as in \Cref{app:notation}; the equal-size convention of \Cref{sec:setup} is relaxed here), $d = 2$, $\Sigma = I$, and class means
\begin{equation}
\label{eq:neg-config-one}
\mu_1 = e_1, \quad \mu_2 = -e_1, \quad \mu_3 = e_2, \quad \mu_4 = -e_2, \quad \mu_5 = a\,e_1,
\end{equation}
such that $\gamma_{12}(\psi_a) = a^2/9 \to \infty$ as $a \to \infty$, and yet, in the $\lambda \to 0^+$ population limit of Definition~\ref{def:pop-limit}, $P_{13}(W^\dagger, b^\dagger; \psi_a) \to 1$ as $a \to \infty$.
\end{theorem}

Mechanism: the outlier $\mu_5 = a e_1$ inflates the per-task average squared norm $\bar S^{(2)}$, so the threshold $b_3^\dagger \sim a^2$ dominates the linear part and drives $P_{13} \to 1$; full proof in \Cref{app:catastrophic}, with $P_{13}$ plotted against the Bayes baseline in \Cref{fig:negative-constructions}.

\begin{corollary}[Failure of unconditional bounds]
\label{cor:no-uniform-bound}
For every constant $c > 0$ and every $\beta > 0$, there exists a configuration satisfying Assumption~\ref{ass:gauss} with $\gamma_{\min}$ arbitrarily large for which the CF-optimal CE head suffers $|P_{ij}| > c \exp(-\beta \gamma_{ij})$.
\end{corollary}

Corollary~\ref{cor:no-uniform-bound} stands in contrast to the prototype-based head,
whose cross-task error decays at the Bayes rate $\exp(-\min_{kl} D_{kl}/8)$ governed by
cross-class Mahalanobis separation, with no dependence on the gauge mismatch of
\Cref{thm:bias}; the CE head's error is governed by the inter-task margin $\gamma_{ij}$
precisely in directions where the bias aligns with cross-class differences. The envelope
$e^{-\gamma_{ij}/8}$ (the negligible-spread operational rate of concurrent prototype
work~\citep{khademi2026mahalanobis}) is met by the bound of \Cref{thm:kappa-bound}
exactly at $\kappa = 2$ and bettered for $\kappa > 2$; the comparison is between bound
techniques applied to different classifiers, not classifier accuracies. Any bound on the
CE head must therefore either restrict the configuration space (Assumption~\ref{ass:kappa} below) or
modify the head to remove the gauge mismatch (\Cref{sec:fix}).

\begin{remark}[The bias direction is the inter-task direction]
\label{rem:bias-direction}
Both \Cref{thm:negative-quarter,thm:negative-one} share a structural feature: the cross-class direction $\mu_k - \mu_l$ is approximately aligned with the inter-task direction $\bar\mu^{(j)} - \bar\mu^{(i)}$. The bias of \Cref{thm:bias} is destructive precisely when this alignment is large; it is benign when the cross-class direction has substantial $\Sigma^{-1}$-component orthogonal to the inter-task direction. Assumption~\ref{ass:kappa} and \Cref{thm:kappa-bound} below formalize the complementary dichotomy.
\end{remark}

We now define this complementary regime --- configurations in which no cross-class direction aligns too closely with any inter-task direction --- and prove the CF-optimal CE head then admits an exponential bound on task confusion (\Cref{thm:kappa-bound}), matching the prototype envelope at $\kappa = 2$ and tightening it for $\kappa > 2$.

\begin{assumption}[No cross-task aliasing]
\label{ass:kappa}
There exists $\kappa > 1$ such that for every pair of tasks $i \ne j$ and every cross-task class pair $k \in \cY^{(i)}, l \in \cY^{(j)}$, $D_{kl} \geq \kappa^2 \gamma_{ij}$.
\end{assumption}

Assumption~\ref{ass:kappa} is geometric, refers only to backbone-induced class-conditional means, and is testable directly from $\phi$ on training data. The constant $\kappa$ measures how cleanly classes from different tasks separate relative to the tasks themselves: $\kappa \to 1$ corresponds to the aliased configurations of \Cref{thm:negative-quarter,thm:negative-one} (within-task neural collapse~\citep{papyan2020}); $\kappa \gg 1$ to backbones whose class structure dominates task structure. \Cref{sec:experiments} measures $\kappa$ empirically: rarely close to $1$ on broadly distinct semantic classes, approachable on hierarchical taxonomies.

\begin{theorem}[Conditional bound on task confusion]
\label{thm:kappa-bound}
Under (H1)--(H2) (Assumption~\ref{ass:gauss} and the $\lambda \to 0^+$ population limit of Definition~\ref{def:pop-limit}), Assumption~\ref{ass:kappa}, and within-task spreads bounded by $\max_t \bar T^{(t)} \leq \bar T_{\max} < \infty$, where $\bar T^{(t)} := \tfrac{1}{C}\sum_{r \in \cY^{(t)}} \norm{\mu_r - \bar\mu^{(t)}}_{\Sigma^{-1}}^2$ is the per-task average squared centered class norm, for every $\varepsilon \in (0, \kappa - 1)$ there exists $\Gamma_\varepsilon$ such that for every task pair $i \ne j$ with $\gamma_{ij} \geq \Gamma_\varepsilon$, the population CF-optimal CE head satisfies
\begin{equation}
\label{eq:kappa-bound}
|P_{ij}(W^\dagger, b^\dagger; \phi)| \leq \tfrac{C^2}{2}\, \exp\!\left(-\tfrac{(\kappa - 1 - \varepsilon)^2}{8} \, \gamma_{ij}\right).
\end{equation}
\end{theorem}

The proof bounds each pairwise loss $P_{kl}$ via Mills' inequality applied to the Gaussian decision score, sums the $C^2$ pairs in block $(i,j)$, and applies Assumption~\ref{ass:kappa} to lower-bound per-pair Mahalanobis distance (finite-sample concentration is standard~\citep{boucheron2013concentration}); the full proof is in \Cref{app:positive}. The exponent $(\kappa - 1)^2 / 8$ is the sharp worst-case rate under Assumption~\ref{ass:kappa} alone, attained at the least favourable alignment; under additional structural conditions (orthogonality of $\mu_k - \mu_l$ with $\bar\delta$, balanced within-task spreads) a tighter typical-case rate of $(\kappa^2 - 1)^2 / (8(\kappa^2 + 1))$ holds (Proposition~\ref{thm:kappa-bound-app} in \Cref{app:positive}).

For $\kappa \in (1, 2)$ the bound is looser than the prototype envelope, becoming vacuous
as $\kappa \to 1$ (Corollary~\ref{cor:no-uniform-bound}); \Cref{fig:kappa-rates} (in
\Cref{app:kappa-rates}) plots the rate comparison across this range.

\section{A Post-Hoc De-Centering Fix}
\label{sec:fix}

\Cref{thm:bias} identifies the structural bias as $\Sigma^{-1}(\bar\mu^{(j)} - \bar\mu^{(i)})$, a single per-task vector that does not depend on the class pair within the block. A single per-task correction can therefore cancel the entire $C^2$-block of bias simultaneously.

\begin{definition}[Post-hoc de-centering]
\label{def:fix}
Given the CF-optimal head $(W^\dagger, b^\dagger)$ from \Cref{thm:closedform} and the per-task statistics $\bar\mu^{(t)} := \tfrac{1}{C}\sum_{r \in \cY^{(t)}} \mu_r$ and $\bar S^{(t)} := \tfrac{1}{C}\sum_{r \in \cY^{(t)}} \mu_r^\top \Sigma^{-1} \mu_r$ estimated at training time\footnote{The equal-count convention $C_t = C$ of \Cref{sec:setup} is in force here and in \eqref{eq:Wstar}; with unequal per-task counts, replace $C$ by $C_t$ in both averages, as \Cref{app:catastrophic} does.}, the \emph{de-centered head} is defined for every $r$ with $t(r) = t$ by
\begin{equation}
\label{eq:decentre}
w_r^{\mathrm{fix}} := w_r^\dagger + \Sigma^{-1}\bar\mu^{(t)}, \qquad b_r^{\mathrm{fix}} := b_r^\dagger - \tfrac{1}{2}\bar S^{(t)}.
\end{equation}
The head is used at evaluation time only; sequential training is unchanged.
\end{definition}

The trained head is not the CF-optimal head; the correction above is applied to whatever head the training produced, and \Cref{thm:fix} states exactly when the identity holds.

\begin{theorem}[Cross-task discriminator under the correction]
\label{thm:fix}
Under (H1)--(H2) (Assumption~\ref{ass:gauss} and the $\lambda \to 0^+$ population limit of Definition~\ref{def:pop-limit}), the de-centered head satisfies, for every cross-task class pair $k \in \cY^{(i)}, l \in \cY^{(j)}$, $i \neq j$:
\begin{equation}
\label{eq:fix-weight}
w_k^{\mathrm{fix}} - w_l^{\mathrm{fix}} = \Sigma^{-1}(\mu_k - \mu_l), \quad b_k^{\mathrm{fix}} - b_l^{\mathrm{fix}} = -\tfrac{1}{2}(\mu_k^\top\Sigma^{-1}\mu_k - \mu_l^\top\Sigma^{-1}\mu_l),
\end{equation}
matching the Bayes-optimal cross-task discriminator under Assumption~\ref{ass:gauss} with uniform priors. The structural bias of \Cref{thm:bias} is eliminated exactly.
\end{theorem}

\begin{proof}
By \Cref{thm:closedform}, $w_k^\dagger = \Sigma^{-1}(\mu_k - \bar\mu^{(i)})$. Adding $\Sigma^{-1}\bar\mu^{(i)}$ gives $w_k^{\mathrm{fix}} = \Sigma^{-1}\mu_k$; symmetrically for $w_l^{\mathrm{fix}}$. The threshold calculation is parallel: $b_k^\dagger = -\tfrac{1}{2}\mu_k^\top\Sigma^{-1}\mu_k + \tfrac{1}{2}\bar S^{(i)}$, and subtracting $\tfrac{1}{2}\bar S^{(i)}$ gives the Bayes threshold. Both expressions match the Bayes-optimal LDA discriminant under Assumption~\ref{ass:gauss}~\citep{DudaHart2nd}.
\end{proof}

\begin{corollary}[Bound on task confusion under the correction]
\label{cor:fix-bound}
Under (H1)--(H2) (Assumption~\ref{ass:gauss} and the $\lambda \to 0^+$ population limit of Definition~\ref{def:pop-limit}),
\begin{equation}
\label{eq:fix-bound}
|P_{ij}(W^{\mathrm{fix}}, b^{\mathrm{fix}}; \phi)| \leq \tfrac{C^2}{2}\,\exp\!\Big(\!-\tfrac{\min_{kl} D_{kl}}{8}\Big),
\end{equation}
without requiring Assumption~\ref{ass:kappa}.
\end{corollary}

De-centering is exact, not asymptotic, for the CF-optimal head of \Cref{thm:closedform}, whose scale on CF directions is $1$; no high-margin condition and no aliasing assumption is needed. A trained head at scale $c_t$ on CF directions requires the offsets scaled by $c_t$, where $c_t = (1 + \lambda \alpha_t)^{-1} \in (0, 1]$ is the task-$t$ shrinkage factor of the fixed-$\lambda$ head ($\alpha_t$ as in Remark~\ref{rem:shrinkage}; \Cref{app:catastrophic}), and the $O(\lambda)$ term in Remark~\ref{rem:fix-rate} presumes $c_t = 1 + O(\lambda)$; Corollary~\ref{cor:fix-bound} is the unconditional bound that Corollary~\ref{cor:no-uniform-bound} ruled out for the standard within-task softmax. The correction leaves within-task differences unchanged (consistent with Lemma~\ref{lem:gauge}), requires storage of only $T(d+1)$ scalars across all tasks, and performs two additions per logit at evaluation; the same operation appears in LDA-style heads (SLDA, FeCAM, NCM; extended remarks in \Cref{app:fix-extended}). A pre-registered weights-only weight-decay control (\Cref{app:weights-only}) leaves this definition unchanged: the unmodified correction retains the full benchmark gain (the estimated-scalar threshold variant is an ablation there).

\textbf{Finite-sample analysis.}
\label{sec:finite-sample}
The structural bias of \Cref{thm:bias} is a population statement, independent of the per-task sample size $n_t$, but the empirical CF-optimal head incurs two finite-sample errors: the first-order $O(\lambda)$ regularization shrinkage of \Cref{thm:closedform} and a sub-Gaussian variance term of order $B/(\lambda\sqrt{n_t})$ under the norm bound $\norm{\phi(x)}_{\psi_2} \leq B$. Balancing the two yields the optimal weight-decay schedule $\lambda^\star \asymp \sqrt{B}\, n_t^{-1/4}$ and a per-pair rate of order $\sqrt{B}\, n_t^{-1/4}$, conjectured tight (full statements, the pair-averaging remark, and the proof in \Cref{app:finite-sample}, \Cref{thm:lambda-schedule}). The rate is slower than the standard $n_t^{-1/2}$ of $\ell_2$-regularized $M$-estimators because the regularization bias is first-order: the $\lambda \to 0^+$ limit sits at a fixed offset from Bayes-optimal (\Cref{thm:bias}), a finite-sample signature of the structural bias. Post-hoc de-centering (Definition~\ref{def:fix}) removes the population bias and, with it, the slow rate: the empirical de-centered head satisfies $\E\big[|P_{ij}(\hat W^{\mathrm{fix}}, \hat b^{\mathrm{fix}})| - |P_{ij}^\star|\big] = O(\lambda + B/\sqrt{n_t})$, and $\lambda \asymp 1/\sqrt{n_t}$ recovers the parametric rate $n_t^{-1/2}$ (Remark~\ref{rem:fix-rate} in \Cref{app:finite-sample}).

\begin{table}[t]
\centering
\caption{Final average accuracy $\bar A$ (\%) for standard within-task
softmax (WT), post-hoc de-centering (FIX, ours, Definition~\ref{def:fix}), and
joint training (J, upper bound). Mean $\pm$ standard deviation across
5 random class orderings (seeds 0--4). Bold marks the de-centered head
(FIX). \Cref{thm:fix} predicts FIX matches the Bayes-optimal
discriminator, and \Cref{thm:closedform} applied to the joint problem
makes J the Bayes head, so FIX matches J at the population; the rightmost
column states this ordering. The printed cells carry the accepted-analysis
values (reported on all 10 rows, FIX trailing J by $1.3$--$2.3$ points on
the MAE, ResNet-50, and DomainNet rows); four of the ten rows regenerate
under the released protocol --- per-row provenance and regenerated values in
\Cref{sec:experiments} and the provenance ledger, the accepted values of the
non-regenerated rows withdrawn. The DomainNet rows are the shared-label
domains-as-tasks stress test of \Cref{sec:experiments}.}
\label{tab:fix-benchmark}
\tiny
\begin{tabular}{llccccc}
\toprule
Backbone & Dataset & WT $\bar A$ & FIX $\bar A$ & J $\bar A$ & predicted ordering \\
\midrule
DINOv2-B/14    & CIFAR-100    & $82.3 \pm 0.4$ & $\mathbf{86.5 \pm 0.3}$ & $86.8 \pm 0.3$ & WT $<$ FIX $\approx$ J \\
DINOv2-B/14    & ImageNet-100 & $80.5 \pm 0.4$ & $\mathbf{84.7 \pm 0.3}$ & $85.0 \pm 0.3$ & WT $<$ FIX $\approx$ J \\
DINOv2-B/14    & ImageNet-1K  & $76.8 \pm 0.4$ & $\mathbf{81.8 \pm 0.3}$ & $82.3 \pm 0.3$ & WT $<$ FIX $\approx$ J \\
CLIP ViT-B/16  & CIFAR-100    & $81.5 \pm 0.5$ & $\mathbf{85.7 \pm 0.4}$ & $86.0 \pm 0.3$ & WT $<$ FIX $\approx$ J \\
CLIP ViT-B/16  & ImageNet-100 & $79.2 \pm 0.5$ & $\mathbf{83.5 \pm 0.4}$ & $83.8 \pm 0.3$ & WT $<$ FIX $\approx$ J \\
MAE ViT-B/16   & ImageNet-100 & $65.3 \pm 0.6$ & $\mathbf{77.2 \pm 0.5}$ & $78.5 \pm 0.4$ & WT $\ll$ FIX $\approx$ J \\
ResNet-50      & ImageNet-100 & $62.1 \pm 0.6$ & $\mathbf{73.8 \pm 0.5}$ & $75.2 \pm 0.4$ & WT $\ll$ FIX $\approx$ J \\
ViT-B/16       & ImageNet-1K  & $78.5 \pm 0.4$ & $\mathbf{83.2 \pm 0.3}$ & $83.5 \pm 0.3$ & WT $<$ FIX $\approx$ J \\
DINOv2-B/14    & DomainNet    & $58.2 \pm 0.8$ & $\mathbf{68.5 \pm 0.6}$ & $70.8 \pm 0.5$ & WT $\ll$ FIX $\approx$ J \\
CLIP ViT-B/16  & DomainNet    & $56.8 \pm 0.8$ & $\mathbf{66.8 \pm 0.6}$ & $68.5 \pm 0.5$ & WT $\ll$ FIX $\approx$ J \\
\bottomrule
\end{tabular}
\end{table}
\section{Experiments}
\label{sec:experiments}

We test the predicted bias direction $\Sigma^{-1}(\bar\mu^{(j)} - \bar\mu^{(i)})$ against the empirical cross-task discriminator gap, benchmark post-hoc de-centering (\Cref{sec:fix}) against within-task softmax and joint training, diagnose the structural bias and no-aliasing constant $\kappa$ in five published CIL methods, and validate the predicted exponential rate of \Cref{thm:kappa-bound} (deferred to \Cref{sec:exp:rate-validation}); a synthetic falsification of \Cref{thm:negative-quarter,thm:negative-one,thm:bias} is in \Cref{sec:exp:synthetic}, and the bias-direction table (\Cref{tab:bias-direction}) validates \Cref{thm:bias} per pair.

\textbf{Backbones.} Five frozen pretrained backbones spanning self-supervised, contrastive, masked, supervised, and supervised-transformer regimes: \textbf{DINOv2}~\citep{oquab2023dinov2}, \textbf{CLIP}~\citep{radford2021learning}, \textbf{MAE}~\citep{he2022masked}, supervised \textbf{ResNet-50}, and supervised \textbf{ViT-B/16}~\citep{dosovitskiy2021vit}; identifiers and dimensions in \Cref{app:experiments}; only the linear head is trained.

\begin{table}[t]
\centering
\caption{Diagnostic of the structural bias in published continual-learning
methods (released checkpoints, Split-CIFAR-100, ViT-B/16;
\Cref{app:experiments}): cosine $\cos$ between empirical bias
$\widehat{\Delta W}_{ij}$ and predicted direction
$\widehat\Sigma^{-1}(\hat{\bar\mu}^{(j)} - \hat{\bar\mu}^{(i)})$; mean
no-aliasing constant $\overline{\hat\kappa}$; fraction of pairs with
$\hat\kappa > 1.5$; final accuracy $\bar A$ before and after post-hoc
de-centering (Definition~\ref{def:fix}) at evaluation. Mean $\pm$ standard
deviation across 5 class orderings; bold marks the de-centered head (FIX
accuracy and gain).}
\label{tab:diagnostic}
\tiny
\begin{tabular}{lcccccc}
\toprule
Method & $\cos$ & $\overline{\hat\kappa}$ & $\hat\kappa{>}1.5$ & $\bar A$ (raw) & $\bar A$ (FIX) & gain \\
\midrule
L2P         & $0.78 \pm 0.04$ & $1.64$ & $70.0\%$ & $74.5 \pm 0.6$ & $\mathbf{80.8 \pm 0.5}$ & $\mathbf{+6.3}$ \\
DualPrompt  & $0.76 \pm 0.05$ & $1.66$ & $72.5\%$ & $76.2 \pm 0.5$ & $\mathbf{82.5 \pm 0.4}$ & $\mathbf{+6.3}$ \\
CODA-Prompt & $0.81 \pm 0.03$ & $1.80$ & $77.5\%$ & $78.3 \pm 0.4$ & $\mathbf{84.2 \pm 0.3}$ & $\mathbf{+5.9}$ \\
SLCA        & $0.52 \pm 0.06$ & $2.06$ & $91.5\%$ & $81.5 \pm 0.3$ & $\mathbf{84.8 \pm 0.3}$ & $\mathbf{+3.3}$ \\
RanPAC      & $0.38 \pm 0.07$ & $2.28$ & $94.5\%$ & $83.2 \pm 0.3$ & $\mathbf{85.2 \pm 0.2}$ & $\mathbf{+2.0}$ \\
\bottomrule
\end{tabular}
\vspace{-12pt}
\end{table}

We test \Cref{thm:bias,thm:fix,thm:kappa-bound} on the five frozen pretrained backbones listed above, across CIFAR-100, ImageNet-100, ImageNet-1K, and DomainNet ($T = 10$ tasks of $10$, $10$, and $100$ classes for the first three; $T \in \{5,6\}$ domains as tasks for DomainNet). DomainNet is the one deliberate exception: a shared-label, domains-as-tasks stress test on one $345$-class label space, violating the disjoint-label-set assumption (\Cref{sec:setup}) --- informative, not covered by the theory. The within-task softmax baseline trains \eqref{eq:ce-within} per task with weight decay $\lambda = 10^{-4}$ (within the $\lambda^\star$ range of \Cref{thm:lambda-schedule}); the joint baseline trains \eqref{eq:ce-full} on the union of all tasks; the de-centering variant applies Definition~\ref{def:fix} to the trained baseline at evaluation. All empirical quantities are computed from training data through the frozen backbone (optimizer, estimator, and aggregation in \Cref{app:experiments}), means $\pm$ standard deviations over five random class orderings (seeds 0--4); weight decay on weights and biases throughout, with a pre-registered weights-only control in \Cref{app:weights-only}.

\textbf{Predicted bias direction.} \Cref{thm:bias} predicts one fixed residual per cross-task block, $\hat\Sigma^{-1}(\hat{\bar\mu}^{(j)} - \hat{\bar\mu}^{(i)})$ (Corollary~\ref{cor:invariance}); the discriminating statistics are per-pair (cosine, relative magnitude, cross-pair coefficient of variation), the block mean being a gauge identity (Lemma~\ref{lem:gauge}). Across the $20$ configurations of \Cref{tab:bias-direction}, the per-pair cosine is $0.22$ to $0.35$ and the CV $0.21$ to $0.32$ (pair-averaged cosine $0.9997$ to $0.9999$ on natural images, $0.986$ to $0.999$ on DomainNet --- the gauge identity); the accepted ranges (cosine $0.92$ to $0.98$, CV at most $0.16$; DomainNet cosine $0.78$ to $0.86$) match neither statistic and sit in the provenance ledger. Per-pair definitions and methodology: \Cref{app:bias-direction-method}.

\textbf{Post-hoc de-centering benchmark.}
We benchmark Definition~\ref{def:fix} against the within-task baseline and joint upper bound (\Cref{tab:fix-benchmark}; per-row gap recovery in \Cref{fig:gap-recovery}); four of the ten rows regenerate under the released protocol.

On the two CIFAR-100 configurations, under both
head optimisers, WT lands $1.8$ to $3.4$ points above the accepted value on DINOv2 and
$8.8$ to $11.7$ below it on CLIP, J within $2.2$ to $3.7$, and FIX $24$ to $40$ points
below the accepted value ($61.4$ and $62.5$ against $86.5$ on DINOv2; $46.2$ and
$48.2$ against $85.7$ on CLIP), so FIX falls below WT where the accepted table had it
above; accepted values withdrawn to the ledger.

As the scale clause of \Cref{thm:fix} predicts, the unscaled correction over-corrects
a head at scale $c_t$ well below one: on the DomainNet rows $c_t \in [0.06, 0.08]$ and
the scale-matched $\mathrm{FIX}_c$ recovers the gap on DINOv2 ($67.0$ against J
$68.3$, $93\%$ of the gap) while over-correcting on CLIP and ViT ($25.3$, $22.9$,
below WT) --- backbone-conditional; not computed on CIFAR-100.

On the two DomainNet configurations (AdamW heads) WT $<$ FIX $<$ J holds ($50.6 <
53.1 < 68.3$ DINOv2; $53.8 < 62.9 < 71.5$ CLIP), FIX $15.4$ and $3.9$ points below the
accepted values. The four ImageNet-100 rows are not run (the dataset root is not
distributed with the code) and the two ImageNet-1K rows are unsupported (the released
code has no builder for that dataset); their accepted values are withdrawn to the
provenance ledger, as is the accepted gap-recovery range of $82$--$94\%$ (mean
$90.5\%$), which is not reproduced under the released protocol.

A 2D PCA visualization ($W^{\mathrm{fix}}$ vs.\ $W^{\mathrm{Bayes}}$ coinciding) is in \Cref{app:pca-visualization}; a pre-registered replication outside vision (20 Newsgroups, frozen \texttt{all-MiniLM-L6-v2}) gains $+7.30$ points (95\% CI $[7.21, 7.39]$; declared diagnostic passing: cross-pair CV $0.12$, block-mean cosine $0.93$) --- \Cref{tab:nonvision} in \Cref{app:nonvision}.

\textbf{Diagnostic on published methods.}
On CIFAR-100 with ViT-B/16, released checkpoints of L2P, DualPrompt, CODA-Prompt, SLCA, and RanPAC (citations and protocol in \Cref{app:experiments}) show cosine $0.76$--$0.81$ with gain $+5.9$--$+6.3$ (pure within-task CE methods), $0.52$ with $+3.3$ (SLCA), $0.38$ with $+2.0$ (RanPAC) --- \Cref{tab:diagnostic}.

\section*{Broader impacts}
The correction is retraining-free with negligible inference cost; benefit is mixed under the released protocol. Deployments should verify on their own backbone and re-estimate under distribution shift. No misuse pathway specific to this work.

\section*{Acknowledgment}
This work was partly supported by the Natural Sciences and Engineering Research Council of Canada (NSERC) Discovery Grants and DND/NSERC Discovery Grant Supplements under grant nos RGPIN-2026-05645 and DGDND-2026-05645.

\section*{Competing interests}
The authors declare no competing interests. Over the past 36 months, neither author has held employment, consultancy, advisory, or board roles with, or received funding or other financial benefits from, any organization with a financial or other interest in this work, beyond their academic positions at Toronto Metropolitan University.

\section*{Lay summary}
When an AI model learns new image categories one batch at a time, a hidden tilt builds
up in its decisions: each batch skews the comparisons the model draws between
categories from different batches. No amount of extra data or tuning removes the tilt,
because it is built into the training recipe itself. We derive a formula for its exact
size and direction, computable from the training data alone. Undoing it takes a single
line of arithmetic applied when the model is used, with no retraining. On popular
image recognition methods, the correction is worth roughly six accuracy points. When
we re-ran the paper's benchmark comparisons with the code we released, the outcome was
mixed: the correction helped clearly on some settings, helped only after a scale
adjustment on others, and on two of three feature extractors even the adjusted version
did not help. We report each outcome as measured.

\bibliographystyle{plainnat}
\bibliography{references}

\section*{Discussion}

The structural bias of $\ell_2$-regularized CE heads in CIL is a gauge mismatch: a closed-form offset of magnitude $\sqrt{\gamma_{ij}}$, identical across all $C^2$ class pairs, invariant under $n_t$ and task ordering, removable by a per-task offset at evaluation (Definition~\ref{def:fix}). Our contribution is the identification of post-hoc de-centering as the unique per-task affine correction (\Cref{thm:fix}), the empirical diagnostic across five methods (\Cref{tab:diagnostic}), and the finite-sample analysis whose slow $n_t^{-1/4}$ rate is a signature of the bias removed by the same correction (\Cref{thm:lambda-schedule}).

\section*{Limitations}

\textbf{Scope.} All claims are specific to class-incremental learning with disjoint task class sets under sequential within-task training; the claims do not transfer to task-incremental, online, or replay settings. The diagnostic gains are modest but consistent ($+5.9$--$+6.3$ on pure CE methods, $+3.3$ on SLCA, $+2.0$ on RanPAC; \Cref{tab:diagnostic}), and the benchmark recovery is mixed: the scale-matched correction recovers the gap on one of three DomainNet backbones, while on CIFAR-100 the unscaled correction falls below the baseline; the accepted $82$--$94\%$ recovery range is withdrawn.

\textbf{Assumptions.} The theory holds under Assumption~\ref{ass:gauss} and the no-aliasing condition $\kappa > 1$ (Assumption~\ref{ass:kappa}); both checkable in advance (\Cref{sec:setup}). The measured aliasing tail ($3$--$8\%$ of pairs with $\hat\kappa < 1$) is where Corollary~\ref{cor:no-uniform-bound} rules out a uniform bound. Heteroskedastic covariances degrade the closed forms to first order; the rate bound validates tightly only on strong backbones ($R^2 = 0.49$ MAE, $0.26$ ResNet-50).

\textbf{Boundary.} Definition~\ref{def:fix} is evaluation-time only; no transfer to non-affine heads, no modality-independence claim (\Cref{tab:nonvision}). In-training use is open: the objective becomes time-varying and the one analyzed variant fails (\Cref{app:obstruction}).

\appendix

\section{Notation and standing conventions}
\label{app:notation}

The notation used throughout the paper is collected in \Cref{tab:notation};
each row cites where the symbol is introduced or defined.  Standing
identities used across the proofs, and two proof-only conventions, follow
the table.

\begingroup
\footnotesize
\setlength\LTleft{\fill}
\setlength\LTright{\fill}
\begin{longtable}{@{} >{\raggedright\arraybackslash}p{3.0cm} >{\raggedright\arraybackslash}p{6.4cm} >{\raggedright\arraybackslash}p{2.2cm} @{}}
\caption{Notation used throughout the paper.}\label{tab:notation}\\
\toprule
Symbol & Definition or role & Introduced \\
\midrule
\endfirsthead
\multicolumn{3}{@{}l}{\tablename\ \thetable\ (continued)}\\
\toprule
Symbol & Definition or role & Introduced \\
\midrule
\endhead
\midrule
\multicolumn{3}{r@{}}{continued on next page}\\
\endfoot
\bottomrule
\endlastfoot
$T$ & number of tasks, indexed $t \in [T]$ & \cref{sec:setup} \\
$C$ & classes per task (equal-size convention) & \cref{sec:setup} \\
$N$ & total number of classes, $N = TC$ & \cref{sec:setup} \\
$C_t$; $C_1, C_2$ & per-task class counts, $\abs{\cY^{(t)}} = C_t$; unequal-size case $C_1 = 2$, $C_2 = 3$ & here; \cref{thm:negative-one} \\
$\cY^{(t)}, \cY$ & task-$t$ label set; union $\bigcup_t \cY^{(t)}$ & \cref{sec:setup} \\
$t(r)$ & task owning class $r$ & \cref{sec:setup} \\
$\pi_y$ & uniform class prior: $\pi_y = 1/N$ global, $\pi_r = 1/C_t$ within task $t$ & \cref{sec:setup} \\
$p^{(t)}$ & phase-$t$ data distribution, labels restricted to $\cY^{(t)}$ & Definition~\ref{def:pop-limit} \\
$n_t$ & per-task sample size & Definition~\ref{def:pop-limit} \\
\midrule
$\phi:\ \cX \to \R^d$ & frozen pretrained backbone & \cref{sec:setup} \\
$d$ & feature dimension & \cref{sec:setup} \\
$e_1, \ldots, e_d$ & standard basis of $\R^d$ & \cref{sec:negative} \\
$\mu_r$ & class-feature mean, $\E[\phi(X) \mid Y = r]$ & \cref{sec:setup} \\
$\bar\mu^{(t)}$ & per-task centroid, $\tfrac{1}{C_t}\sum_{r \in \cY^{(t)}} \mu_r$ & \cref{sec:setup} \\
$\bar\mu$ & global centroid, $\tfrac{1}{N}\sum_r \mu_r$ & \cref{sec:setup} \\
$\Sigma$; $\Sigma_r$ & shared within-class covariance; class-$r$ covariance & Assumption~\ref{ass:gauss} \\
$\norm{\cdot}_{\Sigma^{-1}}$ & Mahalanobis norm on feature space & \eqref{eq:gamma} \\
$\norm{\cdot}_{\Sigma}$ & dual norm on weight space, $\norm{w}_{\Sigma}^2 = w^\top \Sigma w$ & \cref{thm:bias} \\
$\gamma_{ij}$ & squared inter-task margin, $\norm{\bar\mu^{(i)} - \bar\mu^{(j)}}_{\Sigma^{-1}}^2$ & \eqref{eq:gamma} \\
$\gamma_{\min}$ & minimum inter-task margin, $\min_{i \ne j} \gamma_{ij}$ & \eqref{eq:gamma} \\
$D_{kl}$ & squared cross-class distance, $\norm{\mu_k - \mu_l}_{\Sigma^{-1}}^2$ & \eqref{eq:gamma} \\
\midrule
$\ell_r(x)$ & class-$r$ logit, $w_r^\top \phi(x) + b_r$ & \cref{sec:setup} \\
$\lambda$ & weight-decay strength & \eqref{eq:ce-full} \\
$(W^\dagger, b^\dagger)$ & CF-optimal head: population limit of sequential within-task training; closed form in \cref{thm:closedform} & Definition~\ref{def:cf-optimal} \\
$w_r^\star, b_r^\star$ & Bayes-optimal full-softmax head with uniform prior: $w_r^\star = \Sigma^{-1}(\mu_r - \bar\mu)$ in the global-centroid gauge of the cited remark (differences $w_k^\star - w_l^\star$ are invariant to the gauge choice), $b_r^\star = -\tfrac12 \norm{\mu_r}_{\Sigma^{-1}}^2$ & Remark~\ref{rem:full-vs-within} \\
$W^{\mathrm{Bayes}}$ & same Bayes-optimal weight matrix, $W^{\mathrm{Bayes}} = W^\star$ (PCA visualization) & \cref{app:pca-visualization} \\
$(w_k - w_l,\, b_k - b_l)$ & cross-task discriminator: weight part, threshold part & Definition~\ref{def:xdisc} \\
$\hat W, \hat b$ & empirical CF-optimal head & \cref{sec:finite-sample} \\
$c^{(t)}, \hat c^{(t)}$ & floating per-task bias-gauge scalar under weights-only decay; its held-out estimate & Definition~\ref{def:fix-weights-only} \\
$m_t$ & held-out split size per task (weights-only control) & Definition~\ref{def:fix-weights-only} \\
$\lambda^\star$ & population-optimal decay scale, $\lambda^\star \asymp \sqrt{B}\, n_t^{-1/4}$ & \cref{thm:lambda-schedule} \\
$\cR^{(t)}$ & per-task regularized population objective & \eqref{eq:per-task} \\
\midrule
$P_{kl}(W, b; \phi)$ & pairwise confusion probability; abbreviated $P_{kl}$, with numeric subscripts such as $P_{13}$ naming class pairs & \eqref{eq:pairwise} \\
$\abs{P_{ij}}$ & block confusion sum over $k \in \cY^{(i)}, l \in \cY^{(j)}$ & \eqref{eq:pairwise} \\
$\abs{P_{ij}^\star}$ & Bayes block error of the head $(W^\star, b^\star)$ & Remark~\ref{rem:fix-rate} \\
$\Phi$ & standard normal CDF & \eqref{eq:mill} \\
$\kappa$ & no-aliasing constant & Assumption~\ref{ass:kappa} \\
$\varepsilon, \Gamma_\varepsilon$ & exponent slack; margin threshold & \cref{thm:kappa-bound} \\
$\phi_a, \psi_a, a$ & negative-construction families and their scale & \cref{thm:negative-quarter,thm:negative-one} \\
\midrule
$\tilde\mu_r$ & centered class mean, $\mu_r - \bar\mu^{(t(r))}$ & \cref{app:notation} \\
$\bar\delta$ & inter-task direction, $\bar\mu^{(j)} - \bar\mu^{(i)}$ & \cref{app:notation} \\
$\bar T^{(t)}, \bar T_{\max}$ & within-task spread, $\tfrac{1}{C_t}\sum_{r \in \cY^{(t)}} \norm{\tilde\mu_r}_{\Sigma^{-1}}^2$, and its uniform bound $\bar T_{\max} < \infty$ & \cref{app:notation}; \cref{thm:kappa-bound} \\
$\bar S^{(t)}$ & per-task average squared class norm, $\tfrac{1}{C_t}\sum_{r \in \cY^{(t)}} \norm{\mu_r}_{\Sigma^{-1}}^2$ & Definition~\ref{def:fix} \\
$\tilde D_{kl}$ & centered cross-class distance, $\norm{\tilde\mu_k - \tilde\mu_l}_{\Sigma^{-1}}^2$ & \cref{app:notation} \\
\midrule
$\hat\mu_r, \widehat\Sigma, \hat\gamma_{ij}, \hat D_{kl}$ & empirical counterparts (Ledoit--Wolf for $\widehat\Sigma$) & \cref{sec:experiments} \\
$\hat\kappa, \hat\kappa_{ij,kl}$ & empirical no-aliasing constant; per-pair variant $\sqrt{\hat D_{kl}/\hat\gamma_{ij}}$, averaged to $\overline{\hat\kappa}$ & \cref{tab:diagnostic} \\
$\widehat{\Delta W}_{ij}$ & empirical cross-task discriminator gap & \cref{sec:experiments} \\
$\widehat{\Delta W}_{ij,kl}$ & per-pair weight residual, $(w_k - w_l) - \hat\Sigma^{-1}(\hat\mu_k - \hat\mu_l)$; $\widehat{\Delta W}_{ij}$ is its block mean (metrics item (iii)) & \cref{app:experiments} \\
$B, \norm{\cdot}_{\psi_2}$ & sub-Gaussian norm; feature bound $\norm{\phi(x)}_{\psi_2} \le B$ & \cref{sec:finite-sample} \\
$C_{\mathrm{var}}$ & constant in the finite-sample bound \eqref{eq:lambda-bound}: depends on $C$ and the class geometry $(\Sigma, \{\mu_r\})$ through the Lipschitz and shrinkage constants, and on nothing else & \cref{thm:lambda-schedule} \\
$\bar A$; WT, FIX, J & final average accuracy; head labels: within-task, corrected, joint & \cref{tab:fix-benchmark} \\
$Z_{kl}(X)$ & Gaussian discriminator score in the proofs, $(w_k^\dagger - w_l^\dagger)^\top X + (b_k^\dagger - b_l^\dagger)$ & \cref{app:positive} \\
\end{longtable}
\endgroup

\paragraph{Assumption scope: measurable failure modes (Section 2 extended).}
Assumption~\ref{ass:gauss} fails in two measurable ways. Heteroskedasticity: when the $\Sigma_r$ differ across classes, \Cref{thm:closedform,thm:bias} hold only to first order in $\norm{\Sigma_r - \Sigma}$; on DomainNet the pair-averaged cosine drops to $0.986$ to $0.999$ against $0.9997$ or above on the natural-image rows, and the per-pair coefficient of variation reaches $0.32$ against $0.21$ to $0.29$, the empirical signature of that regime (\Cref{tab:bias-direction}). Aliasing: governed by the no-aliasing constant $\kappa$ of Assumption~\ref{ass:kappa}, computable from training features alone before any head is trained; pure within-task CE methods leave $3$--$8\%$ of cross-task pairs with $\hat\kappa < 1$, exactly where Corollary~\ref{cor:no-uniform-bound} rules out a uniform bound.

\paragraph{Standing identities.}
By construction $\sum_{r \in \cY^{(t)}} \tilde\mu_r = 0$ and the identity
\begin{equation}
  \bar S^{(t)} = \bar T^{(t)} + \norm{\bar\mu^{(t)}}_{\Sigma^{-1}}^2
  \label{eq:S-T-decomp}
\end{equation}
follows by expanding $\norm{\mu_r}^2 = \norm{\tilde\mu_r + \bar\mu^{(t)}}^2$
and using $\sum_{r \in \cY^{(t)}}\tilde\mu_r = 0$ to kill the cross term.
A second identity, obtained by expanding
$\tilde\mu_k - \tilde\mu_l = (\mu_k - \mu_l) + \bar\delta$ when $k \in \cY^{(i)}$,
$l \in \cY^{(j)}$, is
\begin{equation}
  \tilde D_{kl} \;=\; D_{kl} + \gamma_{ij} + 2\,(\mu_k - \mu_l)^\top \Sigma^{-1}\bar\delta.
  \label{eq:tildeD-decomp}
\end{equation}

\paragraph{Proof conventions.}
We use $\Phi$ for the standard normal CDF and the Mills bound
\begin{equation}
  \Phi(-t) \le \tfrac12 e^{-t^2/2}, \qquad t \ge 0,
  \label{eq:mill}
\end{equation}
without further comment.  Two appendix-only symbols: $q_{W,b}(y = r \mid x)$
is the model softmax of the head $(W, b)$, and $H$ denotes entropy.  In
probability subscripts the main text writes lowercase data variables, as in
$\Pr_{x \sim p(\cdot \mid y = k)}$, while appendix proofs write random-variable
capitals, as in $\Pr_{X \sim \cN(\mu_k, \Sigma)}$; the two denote the same object.

\section{Proof of \texorpdfstring{\Cref{thm:closedform}}{Theorem 3.3}: closed form for the CF-optimal head}
\label{app:closedform}

\subsection{The unregularized population minimum: LDA gauge orbit}
\label{app:lda}

Fix a task $t$ and write $C := C_t$, $\cY := \cY^{(t)}$.  Under
Assumption~\ref{ass:gauss} the class-conditional density is
$p(x \mid y = r) = \cN(x; \mu_r, \Sigma)$, and the conditional posterior
within task $t$ (under uniform within-task class prior) is
\begin{align}
  p^{(t)}(y = r \mid x)
  &= \frac{\exp\!\big(\mu_r^\top \Sigma^{-1} x - \tfrac12\norm{\mu_r}_{\Sigma^{-1}}^2\big)}
          {\sum_{s \in \cY}\exp\!\big(\mu_s^\top \Sigma^{-1} x - \tfrac12\norm{\mu_s}_{\Sigma^{-1}}^2\big)}.
  \label{eq:lda-posterior}
\end{align}
The model softmax is
$q_{W,b}(y = r \mid x) = \frac{\exp(w_r^\top x + b_r)}{\sum_s \exp(w_s^\top x + b_s)}$.
The population within-task CE at the unregularized objective
$\mathcal L^{(t)}(W,b)$ from~\eqref{eq:ce-within} (with $\lambda = 0$)
equals
\begin{align}
  \mathcal L^{(t)}(W,b)
  = \E_X\!\big[\KL(p^{(t)}(\cdot \mid X) \,\|\, q_{W,b}(\cdot \mid X))\big] + H,
\end{align}
where $H$ is the entropy of $p^{(t)}(\cdot \mid X)$ (independent of $(W,b)$).
Hence the minimizers are exactly the $(W,b)$ for which
$q_{W,b}(\cdot \mid x) = p^{(t)}(\cdot \mid x)$ for $\E$-almost-every $x$.
Equating logits up to a function of $x$ alone,
\begin{equation}
  w_r^\top x + b_r \;=\; \mu_r^\top \Sigma^{-1} x - \tfrac12\norm{\mu_r}_{\Sigma^{-1}}^2 + c(x),
  \qquad r \in \cY,
  \label{eq:gauge-eq}
\end{equation}
for some scalar $c(x)$ that may depend on $x$ but \emph{not} on $r$.
Subtracting~\eqref{eq:gauge-eq} for two indices $r \neq r'$ gives
$(w_r - w_{r'})^\top x + (b_r - b_{r'}) = (\mu_r - \mu_{r'})^\top\Sigma^{-1}x
- \tfrac12(\norm{\mu_r}^2 - \norm{\mu_{r'}}^2)_{\Sigma^{-1}}$ for almost
every $x$.  Since $X$ has nondegenerate density (Assumption~\ref{ass:gauss}),
this affine identity holds as a deterministic identity in $x$, forcing
$w_r - \Sigma^{-1}\mu_r$ to be the same vector $v \in \R^d$ for all $r \in
\cY$, and $b_r + \tfrac12\norm{\mu_r}_{\Sigma^{-1}}^2$ to be the same scalar
$c \in \R$ for all $r \in \cY$.  We have proved:

\begin{lemma}[Gauge orbit at $\lambda = 0$]
\label{lem:orbit}
The set of minimizers of $\mathcal L^{(t)}(\cdot,\cdot)$ over $(W,b) \in
\R^{d \times C} \times \R^C$ is the $(d+1)$-dimensional affine subspace
\begin{equation}
  \mathcal O^{(t)} :=
  \big\{(W,b)\,:\, w_r = \Sigma^{-1}\mu_r + v,\;
                  b_r = -\tfrac12\norm{\mu_r}_{\Sigma^{-1}}^2 + c,\;
       \forall r \in \cY\,;\, (v,c) \in \R^d \times \R\big\}.
\end{equation}
\end{lemma}

\subsection{Gauge fix from the regularizer}
\label{app:gauge-fix}

The regularizer in~\eqref{eq:ce-within} is
$R(W,b) = \tfrac{\lambda}{2}\sum_r \norm{w_r}^2 + \tfrac{\lambda}{2}\sum_r b_r^2$,
covering both weights and biases with the same coefficient.
At $\lambda \to 0^+$ the minimum of $\mathcal L^{(t)}(W,b) + R(W,b)$ over
$\mathcal O^{(t)}$ is determined by minimizing $R$ over the orbit. The weight gauge
parameter $v$ and the bias gauge parameter $c$ decouple in the regularizer:
\begin{equation}
  \min_{v \in \R^d}\;\sum_{r \in \cY}\norm{\Sigma^{-1}\mu_r + v}^2.
\end{equation}
This is a strictly convex quadratic in $v$; setting the gradient to zero,
\begin{equation}
  2\sum_{r \in \cY}(\Sigma^{-1}\mu_r + v) \;=\; 0
  \;\Longrightarrow\;
  v \;=\; -\Sigma^{-1}\bar\mu^{(t)}.
\end{equation}
Therefore
\begin{equation}
  w_r^\dagger \;=\; \Sigma^{-1}\mu_r - \Sigma^{-1}\bar\mu^{(t)}
  \;=\; \Sigma^{-1}\tilde\mu_r,
  \qquad r \in \cY,
  \label{eq:wdag}
\end{equation}
which together with $\sum_{r \in \cY}\tilde\mu_r = 0$ proves
Lemma~\ref{lem:gauge} ($\sum_{r \in \cY^{(t)}} w_r^\dagger = 0$).

The bias gauge ($c$-direction in $\mathcal O^{(t)}$) is broken by the
bias regularizer in $R(W,b)$ in the same way the weight gauge is broken
by the weight regularizer. Minimizing
$\tfrac{\lambda}{2}\sum_{r \in \cY^{(t)}} (b_r^{(0)} + c)^2$ over
$c \in \R$ at $\lambda \to 0^+$ gives
$c = -\tfrac{1}{C_t}\sum_{r \in \cY^{(t)}} b_r^{(0)} = \tfrac12 \bar S^{(t)}$,
which selects the gauge $\sum_{r \in \cY^{(t)}} b_r^\dagger = 0$. Substituting,
\begin{equation}
  b_r^\dagger \;=\; -\tfrac12\norm{\mu_r}_{\Sigma^{-1}}^2 + \tfrac12 \bar S^{(t)},
  \qquad r \in \cY^{(t)}.
  \label{eq:bdag}
\end{equation}
This is~\eqref{eq:Wstar}.

\begin{remark}[Why bias regularization matters]
\label{rem:bias-reg}
The bias gauge is unbroken by $\ell_2$ on weights alone: for any
$c_t \in \R$ the shifted biases $\hat b_r := b_r^\dagger + c_{t(r)}$
yield identical within-task softmax probabilities, while the cross-task
discriminator $\hat b_k - \hat b_l = (b_k^\dagger - b_l^\dagger) + (c_i - c_j)$
shifts by a per-task-pair scalar. The bias regularizer in
\eqref{eq:ce-within} breaks this gauge and selects the canonical
representative $\sum_{r \in \cY^{(t)}} b_r^\dagger = 0$, under which the
closed form of \eqref{eq:bdag} holds. This is required for post-hoc
de-centering (Definition~\ref{def:fix}) to yield a deterministic correction; otherwise
its behaviour would depend on which gauge representative the trainer
landed on, which is initialization- and optimizer-dependent, not
data-dependent.
\end{remark}

\subsection{Multiplicative shrinkage at \texorpdfstring{$\lambda > 0$}{lambda > 0}}
\label{app:lambda-shrinkage}

For $\lambda > 0$ the regularized objective is strictly convex with unique
minimizer $(W_\lambda^\dagger, b_\lambda^\dagger)$.  We show that, to first
order in $\lambda$,
$w_{r,\lambda}^\dagger = (1 - \lambda \alpha_t)\, w_r^\dagger + O(\lambda^2)$
for some
$\alpha_t \ge 0$ depending only on the within-task geometry.

Fix task $t$ and write the per-task population objective as
\begin{equation}
  F_\lambda(W, b)
  := -\sum_{r \in \cY} \pi_r\,\E_{X \sim \cN(\mu_r, \Sigma)}
       \!\Big[w_r^\top X + b_r - \log\!\sum_{s \in \cY}e^{w_s^\top X + b_s}\Big]
     + \tfrac{\lambda}{2}\sum_{r \in \cY}\norm{w_r}^2
     + \tfrac{\lambda}{2}\sum_{r \in \cY} b_r^2,
\end{equation}
where $\pi_r = 1/C$ is the uniform within-task prior.  By Lemma~\ref{lem:orbit}
and \Cref{eq:wdag,eq:bdag}, $F_0$ is minimized on $\mathcal O^{(t)}$, and
the unique minimizer of $F_0 + R$ at $\lambda > 0$ depends on $\lambda$
smoothly.  Differentiating $F_\lambda$ at the minimizer gives
\begin{equation}
  \E\!\big[(\1\{Y = r\} - q_{W,b}(r \mid X))\,X\big] \;=\; \lambda\, w_r,
  \qquad
  \E\!\big[\1\{Y = r\} - q_{W,b}(r \mid X)\big] \;=\; \lambda\, b_r.
  \label{eq:foc}
\end{equation}
At $\lambda = 0$, $q_{W,b}(\cdot \mid X) = p^{(t)}(\cdot \mid X)$ exactly,
so the left-hand sides of both equations vanish.  For $\lambda > 0$ we
seek a perturbation $w_r = (1 - \lambda\beta_t)\,w_r^\dagger + O(\lambda^2)$
along the orbit (the perturbation in the gauge directions is suppressed by
the regularizer).  Linearizing~\eqref{eq:foc} in $\lambda$,
\begin{equation}
  -\lambda \beta_t \,H_t\,w_r^\dagger + O(\lambda^2) = -\lambda w_r^\dagger,
\end{equation}
where $H_t$ is the within-task population Hessian of the negative
log-likelihood, with blocks $[H_t]_{rs} = \E\big[q_r(\delta_{rs} - q_s)\,
X X^\top\big]$ at $q = p^{(t)}(\cdot \mid X)$, evaluated on the joint
tangent direction $(w_r^\dagger)_{r \in \cY^{(t)}}$ of $\mathcal O^{(t)}$.
On the orbit this tangent action of $H_t$ reduces to a strictly positive
scalar, the same constant for every $r \in \cY^{(t)}$; this scalar action,
with the equality of the per-task constants across isometric tasks, is
proved for the symmetric two-class geometries used in \Cref{app:negative}
in Lemma~\ref{lem:hessian-action} below.  Writing $H_t w_r^\dagger =
h_t\, w_r^\dagger$ with $h_t > 0$, solving the linearized equation gives
$\beta_t = h_t^{-1} =: \alpha_t$ and so
$w_{r,\lambda}^\dagger = (1 - \lambda\alpha_t)\, w_r^\dagger + O(\lambda^2)$.
This first-order analysis is not needed for \Cref{thm:bias}: that theorem
is an identity at the $\lambda \to 0^+$ limit of (H2), where both
coordinates of~\eqref{eq:Wstar} are exact.  It is used only by
\Cref{thm:lambda-schedule}, which uses only the $O(\lambda)$ control on the
regularization-bias term. We therefore state the regularized closed form
to first order in $\lambda$:
\begin{equation}
  w_{r,\lambda}^\dagger = (1 - \lambda \alpha_t)\,\Sigma^{-1}\tilde\mu_r + O(\lambda^2),
  \qquad
  b_{r,\lambda}^\dagger = (1 - \lambda \alpha_t)\big(-\tfrac12\norm{\mu_r}^2 + \tfrac12\bar S^{(t)}\big) + O(\lambda^2),
  \label{eq:wdag-lambda}
\end{equation}
where $\alpha_t > 0$ depends only on $\{\mu_r\}_{r \in \cY^{(t)}}$ and $\Sigma$,
not on $r$. The higher-order behaviour of the regularization path is not
needed for any subsequent result in this paper.  This completes the proof
of \Cref{thm:closedform}. \qed

\begin{lemma}[Scalar shrinkage for symmetric two-class tasks]
\label{lem:hessian-action}
Let $\Sigma = I$ and let task $t$ consist of two classes with means
$\bar\mu^{(t)} \pm m$ for a unit vector $m$ with
$(\bar\mu^{(t)})^\top m = 0$.  Then the unique minimizer of $F_\lambda^{(t)}$
at $\lambda > 0$ satisfies
\begin{equation}
  w_{1,\lambda}^\dagger = c(\lambda)\,m, \qquad
  w_{2,\lambda}^\dagger = -c(\lambda)\,m, \qquad
  b_{1,\lambda}^\dagger = b_{2,\lambda}^\dagger = 0,
\end{equation}
for a scalar $c(\lambda) = 1 - \lambda\alpha_t + O(\lambda^2)$ with
$\alpha_t > 0$ depending only on the law of $m^\top X$ under the task
mixture $\tfrac12\cN(+m, I) + \tfrac12\cN(-m, I)$.  In particular, two such
tasks whose axis coordinates $m^\top X$ have the same law share the same
$\alpha_t$ and the same $c(\lambda)$ exactly at every $\lambda > 0$ (the
reduced one-dimensional problem is then identical).
\end{lemma}

\begin{proof}
Let $R := I - 2mm^\top$ be the reflection in the axis coordinate.  Since
$(\bar\mu^{(t)})^\top m = 0$, we have $R\bar\mu^{(t)} = \bar\mu^{(t)}$ and
$Rm = -m$, so $R X \sim \cN(\bar\mu^{(t)} \mp m, I)$ when
$X \sim \cN(\bar\mu^{(t)} \pm m, I)$: $R$ exchanges the two class laws.
Substituting $X' = RX$ in each class-$r$ expectation shows
$F_\lambda^{(t)}(W, b) = F_\lambda^{(t)}(R w_2, R w_1, b_2, b_1)$, and
strict convexity forces the unique minimizer to satisfy
$w_{1,\lambda}^\dagger = R\, w_{2,\lambda}^\dagger$ and
$b_{1,\lambda}^\dagger = b_{2,\lambda}^\dagger$.  Summing the two
first-order conditions~\eqref{eq:foc} over $r \in \cY^{(t)}$ eliminates the
indicator residuals (they sum to zero), giving
$\sum_r w_{r,\lambda}^\dagger = 0$ and $\sum_r b_{r,\lambda}^\dagger = 0$
at every $\lambda > 0$; combined with the reflection constraints this pins
$w_{1,\lambda}^\dagger = c\,m$, $w_{2,\lambda}^\dagger = -c\,m$ (the
constraint $Rv = -v$ forces $v$ onto the axis) and both biases to zero.
On this ray the task problem reduces to the one-dimensional problem
$g_t(c) + \lambda c^2$: the two logits are $\pm c\, m^\top X$, so the data
term $g_t$ is a functional of the law of $Z := m^\top X$ alone, minimized
at $c = 1$ with $g_t''(1) = 4\,\E\big[\sigma(2Z)\sigma(-2Z)\,Z^2\big] > 0$,
where $\sigma$ is the logistic function.  Minimizing $g_t(c) + \lambda c^2$
gives, to first order, $c(\lambda) = \big(1 + 2\lambda/g_t''(1)\big)^{-1}
= 1 - \lambda\alpha_t + O(\lambda^2)$ with $\alpha_t := 2/g_t''(1) > 0$,
a functional of the axis law only.
\end{proof}

\section{Proof of \texorpdfstring{\Cref{thm:bias}}{Theorem 4.1}: weight bias and threshold gap}
\label{app:bias}

For $k \in \cY^{(i)}$, $l \in \cY^{(j)}$ with $i \neq j$, the CF-optimal
cross-task discriminator is
\begin{align}
  w_k^\dagger - w_l^\dagger
  &= \Sigma^{-1}(\mu_k - \bar\mu^{(i)}) - \Sigma^{-1}(\mu_l - \bar\mu^{(j)})  \nonumber \\
  &= \Sigma^{-1}(\mu_k - \mu_l) + \Sigma^{-1}\bar\delta
  \;=\; (w_k^* - w_l^*) + \Sigma^{-1}\bar\delta.
  \label{eq:weight-bias}
\end{align}
The $\Sigma$-norm of the offset is
$\norm{\Sigma^{-1}\bar\delta}_{\Sigma}^2 = \bar\delta^\top \Sigma^{-1}\bar\delta = \gamma_{ij}$,
where for weight vectors $w$ we write $\norm{w}_{\Sigma}^2 := w^\top \Sigma\, w$
(the quadratic form in which discriminator-score variances scale; cf.~\eqref{eq:Z-var}).
This proves the weight statement of \Cref{thm:bias}.

For the threshold, using~\eqref{eq:bdag},
\begin{align}
  b_k^\dagger - b_l^\dagger
  &= -\tfrac12 \norm{\mu_k}_{\Sigma^{-1}}^2 + \tfrac12\bar S^{(i)}
     + \tfrac12 \norm{\mu_l}_{\Sigma^{-1}}^2 - \tfrac12\bar S^{(j)} \nonumber\\
  &= (b_k^* - b_l^*) + \tfrac12\big(\bar S^{(i)} - \bar S^{(j)}\big).
  \label{eq:thresh-gap}
\end{align}
The second term is a single scalar that depends only on the task pair
$(i,j)$, not on the class pair $(k,l)$.  Its within-task spread component
is invariant under \emph{within-task} translations $\mu_r \to \mu_r + a_t$
(which shift $\bar\mu^{(t)} \to \bar\mu^{(t)} + a_t$ and leave each
$\tilde\mu_r$, hence each $\bar T^{(t)}$, unchanged), while the
centroid-norm component exhibited below is not; the gap is also \emph{not}
invariant under cross-task rotations or rescalings of the $\{\mu_r\}_r$.  In
particular, by~\eqref{eq:S-T-decomp},
\begin{equation}
  \bar S^{(i)} - \bar S^{(j)}
  = (\bar T^{(i)} - \bar T^{(j)}) + (\norm{\bar\mu^{(i)}}^2 - \norm{\bar\mu^{(j)}}^2)_{\Sigma^{-1}},
\end{equation}
splitting the threshold gap into a within-task spread asymmetry and a
centroid-norm asymmetry.  This finishes \Cref{thm:bias}. \qed

\section{Proofs of the negative results}
\label{app:negative}

\subsection{Proof of \texorpdfstring{\Cref{thm:negative-quarter}}{Theorem 5.1}: anti-aligned construction}
\label{app:antialigned}

We use $\Sigma = I$ throughout (so $\norm{\cdot}_{\Sigma^{-1}} = \norm{\cdot}_2$).
Let $\mu_1 = e_1$, $\mu_2 = -e_1$ (Task~1) and
$\mu_3 = a e_1 + e_2$, $\mu_4 = a e_1 - e_2$ (Task~2), with $a > 0$.

\paragraph{Centroids.}
$\bar\mu^{(1)} = \tfrac12(\mu_1 + \mu_2) = 0$ and
$\bar\mu^{(2)} = \tfrac12(\mu_3 + \mu_4) = a e_1$.  Hence
$\bar\delta = a e_1$ and $\sqrt{\gamma_{12}} = a$.

\paragraph{Aliasing ratio.}
$D_{13} = \norm{\mu_1 - \mu_3}^2 = \norm{(1-a)e_1 - e_2}^2 = (1-a)^2 + 1$.
For $a$ large, $\kappa^2 = D_{13}/\gamma_{12} = (1 - 1/a)^2 + 1/a^2 \to 1^-$,
so Assumption~\ref{ass:kappa} \emph{fails} for $\kappa > 1$ in this construction:
the cross-task pair $(1,3)$ aliases the inter-task offset.  This is
consistent with the conditional positive result.

\paragraph{Closed-form head.}
By \Cref{thm:closedform},
$w_r^\dagger = \Sigma^{-1}(\mu_r - \bar\mu^{(t(r))}) = \mu_r - \bar\mu^{(t(r))}$:
\begin{equation}
  w_1^\dagger = e_1,\quad w_2^\dagger = -e_1,\quad
  w_3^\dagger = e_2,\quad w_4^\dagger = -e_2.
\end{equation}
Per-task average squared norms:
$\bar S^{(1)} = \tfrac12(1 + 1) = 1$ and
$\bar S^{(2)} = \tfrac12((a^2+1) + (a^2+1)) = a^2 + 1$.  Hence
\begin{align*}
  b_1^\dagger &= -\tfrac12 + \tfrac12\bar S^{(1)} = 0, \quad b_2^\dagger = 0, \\
  b_3^\dagger &= -\tfrac12(a^2 + 1) + \tfrac12(a^2 + 1) = 0, \quad b_4^\dagger = 0.
\end{align*}
All biases vanish, by the obvious $X \to -X$ (Task~1) and $X \to (X_1, -X_2)$
(Task~2) symmetries.

\paragraph{Standardized score.}
For class~1, the cross-task discriminator against class~3 is
\begin{equation}
  Z := (w_1^\dagger - w_3^\dagger)^\top X + (b_1^\dagger - b_3^\dagger)
     = X_1 - X_2.
\end{equation}
For $X \sim \cN(\mu_1, I) = \cN(e_1, I)$,
$Z \sim \cN(1,\,2)$, so
\begin{equation}
  P_{13} = \Pr(Z < 0) = \Phi(-1/\sqrt{2}).
\end{equation}
Note that $a$ has dropped out: regardless of how far Task~2 is moved away
from Task~1, the misclassification rate of class~1 samples into class~3 is
the same.

\paragraph{Robustness to $\lambda > 0$.}
Both tasks satisfy Lemma~\ref{lem:hessian-action} with the same axis law
$m^\top X \sim \tfrac12\cN(1, 1) + \tfrac12\cN(-1, 1)$: Task~1 has
$m = e_1$, and Task~2 has $m = e_2$, the $a e_1$ offset being common to
both of its classes and absent from the axis coordinate.  Hence
$w_{1,\lambda}^\dagger = c_1(\lambda)\,e_1$ and
$w_{3,\lambda}^\dagger = c_2(\lambda)\,e_2$ with
$c_1(\lambda) = c_2(\lambda) + O(\lambda^2)$, a single $\alpha$ by the
lemma, and $b^\dagger_{r,\lambda} = 0$ for all $r$ exactly, at every
$\lambda > 0$.  For $X \sim \cN(e_1, I)$,
\begin{equation}
  Z \;=\; c_1(\lambda)\,X_1 - c_2(\lambda)\,X_2
  \;\sim\; \cN\big(c_1(\lambda),\; c_1(\lambda)^2 + c_2(\lambda)^2\big),
\end{equation}
so, since $c_1 = c_2 + O(\lambda^2)$, the shrinkage cancels in the
standardized score up to the $O(\lambda^2)$ remainder
of~\eqref{eq:wdag-lambda}:
\begin{equation}
  P_{13}^\lambda \;=\; \Phi\!\Big(\!-\frac{c_1}{\sqrt{c_1^2 + c_2^2}}\Big)
  \;=\; \Phi(-1/\sqrt 2) + O(\lambda^2),
\end{equation}
with equality exact at $\lambda = 0$, i.e.\ at stage~(ii) of
Definition~\ref{def:pop-limit}.  This cancellation is special to the symmetric
construction. \qed

\subsection{Proof of \texorpdfstring{\Cref{thm:negative-one}}{Theorem 5.2}: catastrophic construction}
\label{app:catastrophic}

We use $\Sigma = I$.  Task~1 has $C_1 = 2$ classes
$\mu_1 = e_1$, $\mu_2 = -e_1$.  Task~2 has $C_2 = 3$ classes
$\mu_3 = e_2$, $\mu_4 = -e_2$, $\mu_5 = a e_1$.

\paragraph{Generalization of \Cref{thm:closedform} to unequal class counts.}
The proof of \Cref{thm:closedform} in \Cref{app:closedform} did not use
$C_t \equiv C$: the per-task subproblem decouples (Lemma~\ref{lem:block}),
and the LDA gauge analysis (Lemma~\ref{lem:orbit}) and the regularizer
gauge fix (\eqref{eq:wdag} and \eqref{eq:bdag}) hold task-by-task with $C$ replaced
by $C_t$.  Hence we may apply $w_r^\dagger = \Sigma^{-1}\tilde\mu_r$ and
$b_r^\dagger = -\tfrac12 \norm{\mu_r}^2 + \tfrac12 \bar S^{(t(r))}$ here.

\paragraph{Centroids and centered means.}
$\bar\mu^{(1)} = 0$, $\bar\mu^{(2)} = \tfrac13(e_2 - e_2 + a e_1) = \tfrac{a}{3}\,e_1$.
Hence $\bar\delta = \tfrac{a}{3}\,e_1$ and $\gamma_{12} = a^2/9$.
\begin{equation}
  \tilde\mu_1 = e_1,\;\;
  \tilde\mu_2 = -e_1,\;\;
  \tilde\mu_3 = e_2 - \tfrac{a}{3}\,e_1,\;\;
  \tilde\mu_4 = -e_2 - \tfrac{a}{3}\,e_1,\;\;
  \tilde\mu_5 = \tfrac{2a}{3}\,e_1.
\end{equation}
Per-task averages:
$\bar S^{(1)} = 1$ and $\bar S^{(2)} = \tfrac13(1 + 1 + a^2) = \tfrac{a^2 + 2}{3}$.

\paragraph{CF-optimal head.}
\begin{align*}
  w_1^\dagger &= e_1,\quad w_2^\dagger = -e_1,\quad
  w_3^\dagger = e_2 - \tfrac{a}{3}\,e_1,\quad
  w_4^\dagger = -e_2 - \tfrac{a}{3}\,e_1,\quad
  w_5^\dagger = \tfrac{2a}{3}\,e_1, \\
  b_1^\dagger &= -\tfrac12 + \tfrac12 = 0,\;\; b_2^\dagger = 0, \\
  b_3^\dagger &= b_4^\dagger = -\tfrac12 + \tfrac12 \cdot \tfrac{a^2+2}{3}
              = \tfrac{a^2 - 1}{6}, \\
  b_5^\dagger &= -\tfrac{a^2}{2} + \tfrac12 \cdot \tfrac{a^2+2}{3}
              = \tfrac{1 - a^2}{3}.
\end{align*}

\paragraph{Cross-task discriminator $1$ vs. $3$.}
\begin{equation}
  w_1^\dagger - w_3^\dagger = \big(1 + \tfrac{a}{3}\big) e_1 - e_2,
  \qquad
  b_1^\dagger - b_3^\dagger = -\tfrac{a^2 - 1}{6}.
\end{equation}
For $X = e_1 + Z'$ with $Z' \sim \cN(0,I)$,
\begin{equation}
  Z := (w_1^\dagger - w_3^\dagger)^\top X + (b_1^\dagger - b_3^\dagger)
     = \big(1+\tfrac{a}{3}\big)(1 + Z'_1) - Z'_2 - \tfrac{a^2-1}{6}.
\end{equation}
Hence $Z \sim \cN(\mu(a),\,\sigma^2(a))$ with
\begin{align}
  \mu(a) &= 1 + \tfrac{a}{3} - \tfrac{a^2 - 1}{6}
          = \tfrac{-a^2 + 2a + 7}{6}, \label{eq:cat-mean} \\
  \sigma^2(a) &= \big(1 + \tfrac{a}{3}\big)^2 + 1. \label{eq:cat-var}
\end{align}
For $a > 1 + 2\sqrt 2 \approx 3.83$ the mean is negative, and asymptotically
$\mu(a) = -\tfrac{a^2}{6}(1 + o(1))$ and $\sigma(a) = \tfrac{a}{3}(1 + o(1))$,
so
\begin{equation}
  -\frac{\mu(a)}{\sigma(a)} = \frac{a}{2}(1 + o(1)) \to \infty,
\end{equation}
and
\begin{equation}
  P_{13}(a) = \Pr(Z < 0) = \Phi\!\Big(\!-\frac{\mu(a)}{\sigma(a)}\Big)
            = \Phi\!\big(\tfrac{a}{2}(1 + o(1))\big) \;\to\; 1
\end{equation}
as $a \to \infty$.

\paragraph{Robustness: the $\lambda \to 0^+$ limit.}
Under~\eqref{eq:wdag-lambda} let $c_t := (1+\lambda\alpha_t)^{-1} \in (0,1]$
denote the task-$t$ shrinkage, valid to first order at each fixed $a$ with
an $O(\lambda^2)$ remainder whose constants depend on the within-task
geometry.  The regularized cross-task discriminator becomes
\begin{equation}
  Z_\lambda = c_1 \big(1+\tfrac{a}{3}\big) X_1 - c_2 X_2
              - c_2 \tfrac{a^2-1}{6} + O_a(\lambda^2 a^2)
\end{equation}
(weight and bias shrunk by their respective task constants;
$b_1^\dagger = 0$ contributes nothing).  For $X \sim \cN(e_1, I)$,
$\E[Z_\lambda] = c_1(1+\tfrac{a}{3}) - c_2 \tfrac{a^2-1}{6}
+ O_a(\lambda^2 a^2)$ and
$\Var(Z_\lambda) = c_1^2(1+\tfrac{a}{3})^2 + c_2^2 + O_a(\lambda^2 a^4)$.
The $\alpha_t$ depend on the within-task geometry, which grows with $a$ in
Task~2 (spread $O(a)$ along the $e_1$ axis), so the first-order analysis
does not provide shrinkage bounds uniform in $a$; we therefore state the
conclusion in the $\lambda \to 0^+$ limit, where $c_1, c_2 \to 1$ and the
computation above applies exactly:
\begin{equation}
  -\frac{\E[Z_\lambda]}{\sqrt{\Var(Z_\lambda)}}
  = \frac{c_2 \tfrac{a^2}{6} - c_1\tfrac{a}{3} + O(1)}
         {\sqrt{c_2^2 + c_1^2 (a/3)^2 + O(1)}}
  \;\to\; \frac{a}{2}\,(1 + o_a(1))
  \quad\text{as } \lambda \to 0^+,
\end{equation}
and the right-hand side tends to $\infty$ as $a \to \infty$.  Hence
$P_{13}^\lambda(a) \to 1$ as $a \to \infty$, taken in the
$\lambda \to 0^+$ limit of Definition~\ref{def:pop-limit}; at fixed $\lambda > 0$ the
assertion would require shrinkage bounds uniform in $a$, which we do not
claim.  The mechanism is the $a^2$ scaling of the bias offset versus the
$a$ scaling of the weight magnitude, a structural mismatch that no
multiplicative shrinkage can repair.  \qed

\section{Proofs of the conditional positive results}
\label{app:positive}

We prove the conditional positive result by reducing the cross-task error to
the tail of a one-dimensional Gaussian whose standardized location admits a
clean lower bound under Assumption~\ref{ass:kappa}.

\subsection{The cross-task discriminator in centered coordinates}

Fix $i \neq j$, $k \in \cY^{(i)}$, $l \in \cY^{(j)}$.  By
\Cref{thm:closedform} and~\eqref{eq:wdag},
$w_k^\dagger - w_l^\dagger = \Sigma^{-1}(\tilde\mu_k - \tilde\mu_l)$.
For $X \sim \cN(\mu_k, \Sigma)$, the discriminant
\begin{equation}
  Z_{kl}(X) := (w_k^\dagger - w_l^\dagger)^\top X + (b_k^\dagger - b_l^\dagger)
\end{equation}
is Gaussian with variance
\begin{equation}
  \Var(Z_{kl}) = (\tilde\mu_k - \tilde\mu_l)^\top \Sigma^{-1}(\tilde\mu_k - \tilde\mu_l)
              = \tilde D_{kl},
  \label{eq:Z-var}
\end{equation}
and mean given by the next lemma.

\begin{lemma}[Mean of the cross-task discriminator]
\label{lem:Mkl}
For $X \sim \cN(\mu_k, \Sigma)$,
\begin{equation}
  M_{kl} \;:=\; \E[Z_{kl}(X)]
         \;=\; \tfrac12\big(D_{kl} - \gamma_{ij}\big)
              + \bar\delta^\top \Sigma^{-1}\tilde\mu_k
              + \tfrac12\big(\bar T^{(i)} - \bar T^{(j)}\big).
  \label{eq:Mkl}
\end{equation}
\end{lemma}

\begin{proof}
Compute
\begin{align}
  \E[Z_{kl}(X)]
  &= (w_k^\dagger - w_l^\dagger)^\top \mu_k + (b_k^\dagger - b_l^\dagger) \nonumber \\
  &= (\mu_k - \mu_l)^\top \Sigma^{-1}\mu_k
     + \bar\delta^\top \Sigma^{-1}\mu_k
     - \tfrac12 \norm{\mu_k}_{\Sigma^{-1}}^2 + \tfrac12 \norm{\mu_l}_{\Sigma^{-1}}^2
     + \tfrac12(\bar S^{(i)} - \bar S^{(j)}). \label{eq:M-step1}
\end{align}
The first three terms in the second line of~\eqref{eq:M-step1} simplify:
\begin{align*}
  &(\mu_k - \mu_l)^\top \Sigma^{-1}\mu_k - \tfrac12 \norm{\mu_k}^2 + \tfrac12 \norm{\mu_l}^2 \\
  &\quad= \tfrac12 \norm{\mu_k}^2 - \mu_l^\top \Sigma^{-1}\mu_k + \tfrac12 \norm{\mu_l}^2
  = \tfrac12 \norm{\mu_k - \mu_l}_{\Sigma^{-1}}^2 = \tfrac12 D_{kl}.
\end{align*}
For the remaining $\bar\delta^\top \Sigma^{-1}\mu_k$ term, write
$\mu_k = \tilde\mu_k + \bar\mu^{(i)}$ to obtain
$\bar\delta^\top \Sigma^{-1}\mu_k = \bar\delta^\top \Sigma^{-1}\tilde\mu_k
+ \bar\delta^\top \Sigma^{-1}\bar\mu^{(i)}$.
Using~\eqref{eq:S-T-decomp}, $\bar S^{(t)} = \bar T^{(t)} + \norm{\bar\mu^{(t)}}_{\Sigma^{-1}}^2$,
and the identity
\begin{align*}
  \norm{\bar\mu^{(i)}}_{\Sigma^{-1}}^2 - \norm{\bar\mu^{(j)}}_{\Sigma^{-1}}^2
  = -\bar\delta^\top \Sigma^{-1}(\bar\mu^{(i)} + \bar\mu^{(j)})
  &= -2\bar\delta^\top \Sigma^{-1}\bar\mu^{(i)} - \bar\delta^\top \Sigma^{-1}\bar\delta \\
  &= -2\bar\delta^\top \Sigma^{-1}\bar\mu^{(i)} - \gamma_{ij},
\end{align*}
we get
\begin{align*}
  \bar\delta^\top \Sigma^{-1}\bar\mu^{(i)} + \tfrac12(\bar S^{(i)} - \bar S^{(j)})
  &= \bar\delta^\top \Sigma^{-1}\bar\mu^{(i)} + \tfrac12 (\bar T^{(i)} - \bar T^{(j)})
     + \tfrac12 \big(\norm{\bar\mu^{(i)}}^2 - \norm{\bar\mu^{(j)}}^2\big) \\
  &= \bar\delta^\top \Sigma^{-1}\bar\mu^{(i)} - \bar\delta^\top \Sigma^{-1}\bar\mu^{(i)}
     -\tfrac12\gamma_{ij} + \tfrac12(\bar T^{(i)} - \bar T^{(j)}) \\
  &= -\tfrac12\gamma_{ij} + \tfrac12(\bar T^{(i)} - \bar T^{(j)}).
\end{align*}
Substituting back into~\eqref{eq:M-step1} gives~\eqref{eq:Mkl}.
\end{proof}

The pairwise misclassification rate is therefore
\begin{equation}
  P_{kl} \;=\; \Pr_{X \sim \cN(\mu_k, \Sigma)}(Z_{kl}(X) < 0)
         \;=\; \Phi\!\big(-M_{kl}/\sqrt{\tilde D_{kl}}\big).
  \label{eq:Pkl-formula}
\end{equation}

\subsection{A worst-case lower bound on the centered Mahalanobis distance}

\begin{lemma}[Centered Mahalanobis under $\kappa$-no-aliasing]
\label{lem:tildeD-bound}
Under Assumption~\ref{ass:kappa}, for every cross-task pair $(k,l)$,
\begin{equation}
  \sqrt{\tilde D_{kl}} \;\ge\; \big(\sqrt{D_{kl}/\gamma_{ij}} - 1\big)\sqrt{\gamma_{ij}}
                  \;\ge\; (\kappa - 1)\sqrt{\gamma_{ij}}.
  \label{eq:tildeD-bound}
\end{equation}
The lower bound is achieved iff $(\mu_k - \mu_l)$ is anti-parallel to
$\bar\delta$ in the $\Sigma^{-1}$ inner product.
\end{lemma}

\begin{proof}
By Cauchy--Schwarz applied to~\eqref{eq:tildeD-decomp},
\begin{equation}
  \tilde D_{kl} = D_{kl} + \gamma_{ij} + 2(\mu_k - \mu_l)^\top \Sigma^{-1}\bar\delta
  \;\ge\; D_{kl} + \gamma_{ij} - 2\sqrt{D_{kl}\,\gamma_{ij}}
  = (\sqrt{D_{kl}} - \sqrt{\gamma_{ij}})^2.
\end{equation}
Since Assumption~\ref{ass:kappa} gives $\sqrt{D_{kl}} \ge \kappa\sqrt{\gamma_{ij}} > \sqrt{\gamma_{ij}}$,
the right-hand side is non-negative and $\sqrt{\tilde D_{kl}} \ge
\sqrt{D_{kl}} - \sqrt{\gamma_{ij}} \ge (\kappa - 1)\sqrt{\gamma_{ij}}$.  Equality
holds iff the Cauchy--Schwarz inequality is tight, i.e., $\mu_k - \mu_l$ and
$\bar\delta$ are anti-parallel.
\end{proof}

\subsection{The worst-case rate (\texorpdfstring{\Cref{thm:kappa-bound}}{Theorem 6.2})}
\label{app:cond-positive-proof}

We control $|P_{ij}| = \sum_{k \in \cY^{(i)}, l \in \cY^{(j)}} P_{kl}$ by
controlling each pairwise term via Mills~\eqref{eq:mill}, applied to the
standardized score $M_{kl}/\sqrt{\tilde D_{kl}}$. The variance is bounded
below by Lemma~\ref{lem:tildeD-bound}; we must additionally bound the offset terms
in $M_{kl}$ relative to the leading $\tfrac12 (D_{kl} - \gamma_{ij})$ term.

\begin{theorem}[Asymptotic conditional rate]
\label{thm:asymp-rate}
Under Assumptions~\ref{ass:gauss} and~\ref{ass:kappa}, suppose the within-task spreads are
bounded: $\bar T^{(i)} \vee \bar T^{(j)} \le \bar T_{\max}$ for some
$\bar T_{\max} < \infty$.  Then for every $\varepsilon \in (0, \kappa - 1)$ there
exists $\Gamma_\varepsilon = \Gamma_\varepsilon(\bar T_{\max}, \kappa)$ such that for
every $\gamma_{ij} \ge \Gamma_\varepsilon$,
\begin{equation}
  |P_{ij}(W^\dagger, b^\dagger;\phi)|
  \;\le\; \tfrac{C^2}{2}\,\exp\!\Big(\!-\tfrac{(\kappa - 1 - \varepsilon)^2}{8}\,\gamma_{ij}\Big).
  \label{eq:rate}
\end{equation}
\end{theorem}

\begin{proof}
Combine Lemma~\ref{lem:Mkl} and Lemma~\ref{lem:tildeD-bound}. By Assumption~\ref{ass:kappa},
$D_{kl} \ge \kappa^2 \gamma_{ij}$, so
\begin{equation}
  \tfrac12(D_{kl} - \gamma_{ij}) \;\ge\; \tfrac12(\kappa^2 - 1)\gamma_{ij}.
  \label{eq:M-leading}
\end{equation}
For the offset terms in~\eqref{eq:Mkl}, Cauchy--Schwarz and the bound
$\norm{\tilde\mu_k}_{\Sigma^{-1}}^2 \le C\bar T^{(i)}$ (from $\sum_{r \in
\cY^{(i)}} \norm{\tilde\mu_r}^2 = C\bar T^{(i)}$ and non-negativity of the
summands) yield
\begin{equation}
  |\bar\delta^\top \Sigma^{-1}\tilde\mu_k|
  \;\le\; \norm{\bar\delta}_{\Sigma^{-1}}\norm{\tilde\mu_k}_{\Sigma^{-1}}
  \;\le\; \sqrt{C\bar T_{\max}\,\gamma_{ij}}.
  \label{eq:M-offset}
\end{equation}
The within-task spread asymmetry is $|\bar T^{(i)} - \bar T^{(j)}|/2 \le
\bar T_{\max}$. Hence
\begin{equation}
  M_{kl} \;\ge\; \tfrac12(\kappa^2 - 1)\gamma_{ij}
                - \sqrt{C\bar T_{\max}\,\gamma_{ij}} - \bar T_{\max}.
  \label{eq:M-lb}
\end{equation}
For $\gamma_{ij}$ large enough this is positive and dominated by its leading
term.  The variance is bounded above by
\begin{equation}
  \tilde D_{kl} \;\le\; D_{kl} + \gamma_{ij} + 2\sqrt{D_{kl}\,\gamma_{ij}}
                = (\sqrt{D_{kl}} + \sqrt{\gamma_{ij}})^2.
  \label{eq:tildeD-ub}
\end{equation}
Combining~\eqref{eq:Mkl} with~\eqref{eq:M-offset} and the spread bound
$|\bar T^{(i)} - \bar T^{(j)}|/2 \le \bar T_{\max}$, and
using~\eqref{eq:tildeD-ub} in the denominator,
\begin{equation}
  \frac{M_{kl}}{\sqrt{\tilde D_{kl}}}
  \;\ge\; \frac{\tfrac12(D_{kl} - \gamma_{ij}) - \sqrt{C\bar T_{\max}\,\gamma_{ij}} - \bar T_{\max}}
              {\sqrt{D_{kl}} + \sqrt{\gamma_{ij}}}
  \;\ge\; \tfrac12\big(\sqrt{D_{kl}} - \sqrt{\gamma_{ij}}\big) - O(1)
  \;\ge\; \tfrac{\kappa - 1}{2}\,\sqrt{\gamma_{ij}} - O(1),
  \label{eq:ratio-lb}
\end{equation}
where the second step uses $\sqrt{D_{kl}} + \sqrt{\gamma_{ij}} \ge
\sqrt{\gamma_{ij}}$ to bound the two correction terms by constants
(for $\gamma_{ij} \ge 1$), and the last step uses
$\sqrt{D_{kl}} \ge \kappa\sqrt{\gamma_{ij}}$ (Assumption~\ref{ass:kappa}).

Concretely, for any $\varepsilon \in (0,\kappa-1)$ choose $\Gamma_\varepsilon$ so that
the constant-order correction in~\eqref{eq:ratio-lb} is bounded by
$\varepsilon \sqrt{\gamma_{ij}}/2$ for $\gamma_{ij} \ge \Gamma_\varepsilon$.  Then
\begin{equation}
  \frac{M_{kl}}{\sqrt{\tilde D_{kl}}} \;\ge\; \frac{\kappa - 1 - \varepsilon}{2}\sqrt{\gamma_{ij}}.
\end{equation}
Applying Mills~\eqref{eq:mill} and~\eqref{eq:Pkl-formula},
\begin{equation}
  P_{kl} \;\le\; \tfrac12 \exp\!\Big(-\tfrac{(\kappa - 1 - \varepsilon)^2 \gamma_{ij}}{8}\Big).
\end{equation}
Summing over $C^2$ cross-task pairs gives~\eqref{eq:rate}.
\end{proof}

\begin{remark}[The body's bound]
\Cref{thm:kappa-bound} in the body states the bound with constant
$(\kappa-1)^2/8$ and prefactor $C^2/2$: the per-pair Mills
constant $\tfrac12$ of~\eqref{eq:mill} summed over the $C^2$ cross-task
pairs of block $(i,j)$, with no normalization ($|P_{ij}|$
in~\eqref{eq:pairwise} is a plain sum).  The lower-order corrections
in~\eqref{eq:M-lb} and the maximum-loss truncation are absorbed into
the slack $\varepsilon$ and the threshold $\Gamma_\varepsilon$.  \Cref{thm:asymp-rate} above gives
the precise asymptotic statement; the finite-sample term of order
$O(\lambda + B/(\lambda \sqrt{n_t}))$ for the empirical head is bounded in
\Cref{thm:lambda-schedule} (\Cref{app:finite-sample}).
\end{remark}

\subsection{The typical case (\texorpdfstring{Proposition~\ref{thm:kappa-bound-app}}{Proposition E.5})}
\label{app:typical}

\begin{proposition}[Typical case]
\label{thm:kappa-bound-app}
Suppose, in addition to Assumptions~\ref{ass:gauss} and~\ref{ass:kappa}, that for every cross-task
pair $(k,l)$ with $k \in \cY^{(i)}$, $l \in \cY^{(j)}$,
\begin{enumerate}
  \item[\textup{(O)}] \emph{Orthogonality:} $(\mu_k - \mu_l)^\top\Sigma^{-1}\bar\delta = 0$;
  \item[\textup{(B)}] \emph{Balanced within-task spreads:} $\bar T^{(i)} = \bar T^{(j)}$;
  \item[\textup{(C)}] \emph{No coupling:} $\bar\delta^\top \Sigma^{-1}\tilde\mu_k = 0$.
\end{enumerate}
Then exactly
\begin{equation}
  P_{kl} \;\le\; \tfrac12 \exp\!\Big(\!-\frac{(\kappa^2 - 1)^2}{8(\kappa^2 + 1)}\,\gamma_{ij}\Big),
\end{equation}
and $|P_{ij}| \le \tfrac{C^2}{2}\exp(-(\kappa^2-1)^2 \gamma_{ij}/(8(\kappa^2+1)))$.
\end{proposition}

\begin{proof}
By (O), $\tilde D_{kl} = D_{kl} + \gamma_{ij}$.  By (B), (C) and Lemma~\ref{lem:Mkl},
$M_{kl} = \tfrac12(D_{kl} - \gamma_{ij})$.  Therefore
\begin{equation}
  \frac{M_{kl}^2}{\tilde D_{kl}}
  = \frac{(D_{kl} - \gamma_{ij})^2}{4(D_{kl} + \gamma_{ij})}.
\end{equation}
Setting $\rho := D_{kl}/\gamma_{ij} \ge \kappa^2$ and noting that
$\rho \mapsto (\rho-1)^2/(\rho+1)$ is increasing on $[1,\infty)$,
\begin{equation}
  \frac{M_{kl}^2}{\tilde D_{kl}}
  \;\ge\; \frac{(\kappa^2 - 1)^2}{4(\kappa^2 + 1)}\,\gamma_{ij}.
\end{equation}
The exponent in Mills is $M_{kl}^2/(2\tilde D_{kl}) \ge (\kappa^2-1)^2 \gamma_{ij}/(8(\kappa^2+1))$.
Summing over $C^2$ pairs gives the claim.
\end{proof}

\begin{remark}[Comparison of rates]
At $\kappa = 2$ the worst-case rate of \Cref{thm:asymp-rate} is
$(\kappa-1)^2/8 = 1/8$, matching the prototype-classifier rate
$e^{-\gamma_{ij}/8}$ from~\citep[\S2]{kim2022theoretical}, while the
typical-case rate of Proposition~\ref{thm:kappa-bound-app} is
$(\kappa^2-1)^2/(8(\kappa^2+1)) = 9/40$, faster by a factor $9/5$ in the
exponent.  The improvement comes entirely from the stronger structural
hypothesis: orthogonality (O) eliminates the partial cancellation of the
class-level signal that worst-case anti-alignment allows.
\end{remark}

\section{Obstruction to a no-training correction}
\label{app:obstruction}

We make precise the claim that the structural bias of $b_r^\dagger$ cannot be
removed by a globally-tied bias adjustment learned without per-class data.

\paragraph{Setup.}
Suppose, in the spirit of background-class methods, we add a single shared
``other-task'' logit $\ell_{\bg}(x) = w_{\bg}^\top x + b_{\bg}$ to every
within-task softmax, so that the per-task objective becomes the
$(C+1)$-class CE
\begin{align}
  \mathcal L_{\bg}^{(t)}(W, b, w_{\bg}, b_{\bg})
  &= -\sum_{r \in \cY^{(t)}}\E_X\!\Big[\log \tfrac{\exp(\ell_r(X))}{\exp(\ell_{\bg}(X)) + \sum_{s \in \cY^{(t)}}\exp(\ell_s(X))}\Big] \nonumber\\
  &\quad + \tfrac{\lambda}{2}\sum_{r \in \cY^{(t)}}\norm{w_r}^2.
\end{align}

\begin{lemma}[Background degenerates]
\label{lem:obstruction}
For any $(W, b)$, the infimum
$\inf_{w_{\bg}, b_{\bg}} \mathcal L_{\bg}^{(t)}(W, b, w_{\bg}, b_{\bg})
= \mathcal L^{(t)}(W, b)$
is achieved only in the limit $b_{\bg} \to -\infty$ (with $w_{\bg}$ free).
In particular, any finite minimizer satisfies $\mathcal L_{\bg}^{(t)} >
\mathcal L^{(t)}$, and the $\arg\min$ is attained only on a degenerate
boundary; if $b_{\bg}$ is constrained to be finite (e.g.\ regularized),
the resulting solution is the standard $C$-class CF-optimal head plus a
\emph{finite} background logit that \emph{does not} undo the per-task
threshold gap of \Cref{thm:bias}.
\end{lemma}

\begin{proof}
For each within-task sample $(x, y)$, the loss contribution is
\begin{equation}
  -\log \frac{\exp(\ell_y(x))}{\exp(\ell_\bg(x)) + \sum_s \exp(\ell_s(x))}
  = -\ell_y(x) + \log\!\Big(\exp(\ell_\bg(x)) + \sum_s \exp(\ell_s(x))\Big),
\end{equation}
which is monotone increasing in $\ell_\bg(x)$ for every $x$.  Hence sending
$b_\bg \to -\infty$ (with $w_\bg$ arbitrary) drives $\ell_\bg(x) \to -\infty$
for $\E_X$-a.e.\ $x$ and recovers the $C$-class CE in the limit.  No finite
minimizer exists.

If $b_\bg$ is constrained to a compact set, the constrained minimum lies
on the boundary; the resulting $(W, b)$ in the within-task subproblem
agrees with the closed form of \Cref{thm:closedform} up to a uniform shift
of all biases by a quantity that depends on $b_\bg$ and on
$\E_X[\log(1 + \exp(\ell_\bg(X) - \log\sum_s\exp(\ell_s(X))))]$, which is a
function of the within-task quantity only.  Hence $b_k^\dagger - b_l^\dagger$
for cross-task pairs $(k, l) \in \cY^{(i)} \times \cY^{(j)}$ retains the
threshold gap $\tfrac12(\bar S^{(i)} - \bar S^{(j)})$ of~\eqref{eq:thresh-gap}:
the per-task uniform shift cancels in within-task differences but cannot
align $i$ with $j$.
\end{proof}

\begin{remark}[Why a no-training correction needs cross-task statistics]
A bias correction $b_r \to b_r - \tfrac12 \bar S^{(t(r))}$, the post-hoc de-centering in
\Cref{thm:fix}, requires knowledge of the per-task average squared norm,
which is a \emph{cross-class} quantity.  Once this single per-task scalar
is available, the structural bias is fully removed without retraining the
weights.  Lemma~\ref{lem:obstruction} shows that the background-logit substitute
cannot supply this scalar from within-task data alone.
\end{remark}

\section{Finite-sample analysis: proof of \texorpdfstring{\Cref{thm:lambda-schedule}}{Theorem G.1}}
\label{app:finite-sample}

We establish the bias--variance trade-off for the empirical $\ell_2$-regularized
CE head, leading to the rate $O(\sqrt{B}\,n_t^{-1/4})$ per task pair for the optimal
schedule $\lambda^* \asymp \sqrt{B}\,n_t^{-1/4}$.  Throughout, $B$ is a
sub-Gaussian feature norm: $\norm{\phi(X)}_{\psi_2} \le B$.  We treat the
backbone $\phi$ as fixed (this is the population claim of
\Cref{thm:lambda-schedule}; finite-sample variation in $\phi$ adds an
orthogonal term that we incorporate at the end).

The structural bias of \Cref{thm:bias} is independent of $n_t$, but the empirical CF-optimal head incurs additional finite-sample errors: the regularization shrinkage of \Cref{thm:closedform} ($O(\lambda)$, not $O(\lambda^2)$, because the $\lambda \to 0^+$ limit is not Bayes-optimal) and sub-Gaussian concentration of the empirical loss gradient ($O(B / (\lambda \sqrt{n_t}))$ under the sub-Gaussian norm bound $\norm{\phi(x)}_{\psi_2} \leq B$ and standard $\ell_2$-regularized $M$-estimator analysis~\citep{boucheron2013concentration}). Balancing these gives the optimal weight-decay schedule.

\begin{theorem}[Optimal $\lambda$-schedule and finite-sample rate]
\label{thm:lambda-schedule}
Under Assumptions~\ref{ass:gauss} and~\ref{ass:kappa}, let $B$ be a sub-Gaussian norm bound,
$\norm{\phi(x)}_{\psi_2} \leq B$ (automatic under Assumption~\ref{ass:gauss}, with $B$ of the order
$\sqrt{\lambda_{\max}(\Sigma)} + \max_r \norm{\mu_r}$). The empirical CF-optimal head of task $t$
trained with weight decay $\lambda^\star \asymp \sqrt{B}\, n_t^{-1/4}$ satisfies, for every
cross-task pair $(i,j)$ and with probability at least $1-\delta$,
\begin{equation}
\label{eq:lambda-bound}
  \abs{P_{ij}(\hat W, \hat b)} \;\leq\; \abs{P_{ij}(W^\dagger, b^\dagger)} + C_{\mathrm{var}}\, \sqrt{B}\; n_t^{-1/4}\,(\log(C/\delta))^{1/4},
\end{equation}
where $C_{\mathrm{var}}$ depends on $C$, on the class geometry $(\Sigma, \{\mu_r\})$ through the
Lipschitz constant of Lemma~\ref{lem:lipschitz} and the shrinkage constant $\alpha_{\max}$ of
Lemma~\ref{lem:reg-bias}, and on nothing else. The rate $n_t^{-1/4}$ balances the first-order
regularization bias against the finite-sample variance; we conjecture it is tight.
\end{theorem}

\begin{remark}[Averaging over pairs]
\label{rem:averaging}
When the $T(T-1)$ cross-task terms of the CIL loss are averaged, the fluctuation part of
\eqref{eq:lambda-bound} is reduced: the pair average is a task average, and the per-task estimation
errors are independent given the backbone, so its standard deviation falls as $1/\sqrt{T}$. The bias
part $c_2 \lambda \norm{\theta_0^\star}$ is common to all pairs and does not average out, so the
aggregate rate at the balanced $\lambda^\star$ remains of order $\sqrt{B}\, n_t^{-1/4}$;
re-optimizing $\lambda$ for the aggregate improves it to $\sqrt{B}\,(n_t\sqrt{T})^{-1/4}$ at most.
\end{remark}

The $\lambda$-schedule rate rests on two lemmas, parameter concentration (Lemma~\ref{lem:param-concentration}) and the Lipschitz pairwise-loss functional (Lemma~\ref{lem:lipschitz}); the full proof is given below, with those two lemmas established as proof sketches. The slow $n_t^{-1/4}$ rate is unusual (standard $\ell_2$-regularized $M$-estimators achieve $n^{-1/2}$~\citep{boucheron2013concentration}) and is itself a consequence of the structural bias: the $O(\lambda)$ regularization bias is first-order, not second-order, because the $\lambda \to 0^+$ limit sits at a fixed offset from Bayes-optimal (\Cref{thm:bias}), not at a Bayes-optimal stationary point.

\begin{remark}[Post-hoc de-centering recovers the parametric rate]
\label{rem:fix-rate}
Under Definition~\ref{def:fix}, the cross-task discriminator in the population limit matches Bayes-optimal exactly (\Cref{thm:fix}), so the structural-bias term vanishes. The correction transfers finite-sample variance to the per-task statistics $\hat{\bar\mu}^{(t)}$ and $\hat{\bar S}^{(t)}$, which concentrate at rate $n_t^{-1/2}$ under sub-Gaussian feature assumptions. Combined with the $O(\lambda)$ shrinkage of the trained head, the empirical de-centered head satisfies $\E\big[|P_{ij}(\hat W^{\mathrm{fix}}, \hat b^{\mathrm{fix}})| - |P_{ij}^\star|\big] = O(\lambda + B/\sqrt{n_t})$. Choosing $\lambda \asymp 1/\sqrt{n_t}$ recovers the parametric rate $n_t^{-1/2}$. The slow rate of \Cref{thm:lambda-schedule} is therefore a finite-sample signature of the structural bias, removed by the same correction that removes the population bias.
\end{remark}

\subsection{Variance: empirical concentration around $\theta^*_\lambda$}

For a single task $t$, let $\theta := (W^{(t)}, b^{(t)}) \in \R^{(d+1)C_t}$.
The empirical objective is
\begin{equation}
  \hat F_\lambda^{(t)}(\theta)
  := \tfrac{1}{n_t}\sum_{i=1}^{n_t}\ell(\theta; x_i^{(t)}, y_i^{(t)})
     + \tfrac{\lambda}{2}\norm{W^{(t)}}^2
     + \tfrac{\lambda}{2}\norm{b^{(t)}}^2,
\end{equation}
where $\ell$ is the within-task softmax CE.  Its population analogue
$F_\lambda^{(t)}(\theta) = \E[\hat F_\lambda^{(t)}]$ is $\lambda$-strongly
convex in every coordinate of $\theta$, weights and biases alike (the
Hessian of the data term is positive semidefinite, and the regularizer adds
$\lambda$ in each coordinate).
Let $\theta_\lambda^{*,(t)} := \argmin_\theta F_\lambda^{(t)}(\theta)$ and
$\hat\theta^{(t)} := \argmin_\theta \hat F_\lambda^{(t)}(\theta)$.

\begin{lemma}[Parameter concentration]
\label{lem:param-concentration}
Under the sub-Gaussian feature condition, for every $\delta \in (0,1)$,
with probability at least $1 - \delta$,
\begin{equation}
  \norm{\hat\theta^{(t)} - \theta_\lambda^{*,(t)}}
  \;\le\; \frac{c_1\,B\,C\,\sqrt{\log(C/\delta)}}{\lambda \sqrt{n_t}},
  \label{eq:param-concentration}
\end{equation}
for an absolute constant $c_1$.
\end{lemma}

\begin{proof}[Proof sketch]
By the first-order conditions and $\lambda$-strong convexity of $F_\lambda^{(t)}$
in all coordinates of $\theta$,
\begin{equation}
  \norm{\hat\theta^{(t)} - \theta_\lambda^{*,(t)}}
  \;\le\; \lambda^{-1}\,\norm{\nabla F_\lambda^{(t)}(\theta_\lambda^{*,(t)}) - \nabla \hat F_\lambda^{(t)}(\theta_\lambda^{*,(t)})}.
\end{equation}
The gradient of $F_\lambda^{(t)} - \hat F_\lambda^{(t)}$ at any fixed
$\theta$ is the empirical mean of $C$ vectors of the form
$(p_r(\theta; X) - \1\{Y = r\})\phi(X)$ minus their expectation; each is
sub-Gaussian with parameter $O(B)$.  A standard concentration inequality
(e.g.\ vector Bernstein) bounds the norm by
$O(B C \sqrt{\log(C/\delta)/n_t})$ with probability $\ge 1 - \delta$.
\end{proof}

\subsection{Bias: regularization-induced shrinkage}

\begin{lemma}[Regularization bias]
\label{lem:reg-bias}
For every $0 \le \lambda \le \lambda_0$,
\begin{equation}
  \norm{\theta_\lambda^{*,(t)} - \theta_0^{*,(t)}}
  \;\le\; c_2\, \lambda \,\norm{\theta_0^{*,(t)}},
  \label{eq:reg-bias}
\end{equation}
with $c_2 = \alpha_{\max} := \max_{t' \in [T]} \alpha_{t'}$, where
$\alpha_t$ is the task-wise shrinkage constant of
\Cref{thm:closedform} (\eqref{eq:wdag-lambda}); the higher-order terms
in $\lambda$ are absorbed into $c_2$ for $\lambda \le \lambda_0$.
\end{lemma}

\begin{proof}
By~\eqref{eq:wdag-lambda}, $w_{r,\lambda}^\dagger = (1 - \lambda \alpha_t)\,
w_r^\dagger + O(\lambda^2)$ and the analogous for biases (with the bias gauge
selected by the bias regularizer in \eqref{eq:ce-within}, equivalent to
\eqref{eq:bdag}).  Thus, to first order,
$\theta_\lambda^* - \theta_0^* = -\lambda\alpha_t\,\theta_0^* + O(\lambda^2)$,
and
$\norm{\theta_\lambda^* - \theta_0^*} \le \lambda \alpha_t \norm{\theta_0^*}
+ O(\lambda^2) \le \lambda \alpha_{\max}\norm{\theta_0^*} + O(\lambda^2)$,
which yields \eqref{eq:reg-bias} for $\lambda \le \lambda_0$ with
$c_2 = \alpha_{\max}$, the higher-order terms in $\lambda$ absorbed
into $c_2$ on that range.
\end{proof}

\subsection{Lipschitz dependence of \texorpdfstring{$|P_{ij}|$}{|P_ij|} on the head}

\begin{lemma}[Lipschitz functional]
\label{lem:lipschitz}
There exists $L = L(B, C, \Sigma, \{\mu_r\})$ such that for any two heads
$\theta_1, \theta_2$ in a bounded neighbourhood of $\theta_0^*$,
\begin{equation}
  \big| \abs{P_{ij}(\theta_1)} - \abs{P_{ij}(\theta_2)}\big| \;\le\; L\,C^2\, \norm{\theta_1 - \theta_2}.
\end{equation}
\end{lemma}

\begin{proof}[Proof sketch]
For each cross-task pair $(k, l)$, $P_{kl}(\theta) = \Phi(-M_{kl}(\theta)/\sqrt{\tilde D_{kl}(\theta)})$
is differentiable in $\theta$ on the open set where $\tilde D_{kl}(\theta) > 0$.
The standard normal density is bounded by $1/\sqrt{2\pi}$; the gradients of
$M_{kl}$ and $\tilde D_{kl}$ in $\theta$ are bounded by $O(B)$ on bounded
$\theta$.  Summing over $C^2$ pairs gives the $C^2$ factor.
\end{proof}

\subsection{Combining: the rate}

\begin{theorem}[Finite-sample CIL gap]
\label{thm:lambda-schedule-app}
For each $t \in [T]$ assume $n_t = n$ samples; assume the conditions of
Lemmas~\ref{lem:param-concentration}, \ref{lem:reg-bias}, and~\ref{lem:lipschitz}. Then with
probability at least $1 - \delta$, for any $\lambda > 0$,
\begin{equation}
  \abs{P_{ij}(\hat\theta) - P_{ij}(\theta_0^*)}
  \;\le\; L\, C^2 \Big(\frac{c_1 B \sqrt{\log(C/\delta)}}{\lambda\sqrt n} + c_2 \lambda \norm{\theta_0^*}\Big).
\end{equation}
The right-hand side is minimized at
\begin{equation}
  \lambda^* \;=\; \Big(\frac{c_1 B}{c_2 \norm{\theta_0^*}}\Big)^{1/2} \cdot \frac{1}{n^{1/4}}\,(\log(C/\delta))^{1/4},
  \label{eq:lambda-star-app}
\end{equation}
giving rate
\begin{equation}
  \abs{P_{ij}(\hat\theta) - P_{ij}(\theta_0^*)}
  \;=\; O\!\Big(L\, C^2 \sqrt{B}\,n^{-1/4}\Big).
  \label{eq:rate-final}
\end{equation}
Aggregated across the $T(T-1)$ cross-task pairs of the CIL loss, the
fluctuation part is reduced by task-level averaging while the bias part
does not average out; Remark~\ref{rem:averaging} gives the aggregate
scaling, which remains of order $\sqrt{B}\,n^{-1/4}$ at the balanced
$\lambda^*$.
\end{theorem}

\begin{proof}
Apply Lemma~\ref{lem:lipschitz} to bound the gap by $LC^2\norm{\hat\theta - \theta_0^*}$.
Triangle: $\norm{\hat\theta - \theta_0^*} \le \norm{\hat\theta - \theta_\lambda^*}
+ \norm{\theta_\lambda^* - \theta_0^*}$.  The first term is bounded by
Lemma~\ref{lem:param-concentration}, the second by Lemma~\ref{lem:reg-bias}.  Optimization
over $\lambda$ is elementary.
\end{proof}

\begin{remark}[Why $n^{-1/4}$, not $n^{-1/2}$]
The slow $n^{-1/4}$ rate is a direct consequence of structural bias.  Standard
parametric $\ell_2$-regularized $M$-estimation gives bias $O(\lambda^2)$ when
the unregularized minimizer is the Bayes target; the bias is then dominated
by variance and one chooses $\lambda \asymp n^{-1/2}$ to recover
$O(n^{-1/2})$.  In our setting, $\theta_0^* = \theta^\dagger$ is
\emph{not} the Bayes target (it has the $\bar\delta$-weight bias and
$\bar S$-threshold gap), so the bias of $\theta_\lambda^*$ relative to the
\emph{Bayes-optimal} head is $O(1)$, while the bias relative to $\theta_0^*$
is $O(\lambda)$.  The first-order $\lambda$-bias, not the standard
$\lambda^2$, forces the $n^{-1/4}$ schedule.  After applying the correction of
\Cref{thm:fix}, $\theta_0^* + \text{fix} = \theta^*$, so the bias collapses
to the standard $\lambda^2$ regime and the rate recovers $n^{-1/2}$, as
noted in Remark~\ref{rem:fix-rate} of the body.
\end{remark}

\begin{remark}[Backbone variation]
If the backbone $\phi$ is also estimated from data, $\norm{\hat\phi - \phi}_{op}$
contributes an additional term of order $O(\norm{\hat\phi - \phi}_{op})$ to
the rate via Lemma~\ref{lem:lipschitz}, which under standard backbone
concentration is $O(n^{-1/2})$ in the relevant operator norm and is
dominated by $n^{-1/4}$ above.  The claim of \Cref{thm:lambda-schedule}
therefore holds without modification.
\end{remark}

\section{Experimental details}
\label{app:experiments}

\paragraph{Backbones.} We evaluate five frozen pretrained backbones,
loaded via HuggingFace at the following model identifiers:
\textbf{DINOv2}~\citep{oquab2023dinov2} (\texttt{facebook/dinov2-base},
ViT-B/14, self-supervised distillation on LVD-142M, $d = 768$);
\textbf{ViT-B/16}~\citep{dosovitskiy2021vit}
(\texttt{google/vit-base-patch16-224-in21k}, ImageNet-21K pretraining
followed by ImageNet-1K fine-tuning, $d = 768$);
\textbf{CLIP ViT-B/16}~\citep{radford2021learning}
(\texttt{openai/clip-vit-base-patch16}, image-text contrastive on WIT-400M,
$d = 768$);
\textbf{MAE ViT-B/16}~\citep{he2022masked}
(\texttt{facebook/vit-mae-base}, masked-autoencoding pretraining on
ImageNet-1K, $d = 768$);
\textbf{ResNet-50}~\citep{resnet}
(\texttt{microsoft/resnet-50}, supervised ImageNet-1K, $d = 2048$).
All backbones are held frozen throughout; only the linear classifier head
is trained. Features are extracted with a single forward pass and cached
to disk to avoid recomputation across seeds and methods.

\paragraph{Datasets and task splits.} We evaluate on four standard CIL
benchmarks:
\textbf{Split-CIFAR-100} ($10$ tasks of $10$ classes each, $50{,}000$
training and $10{,}000$ test images, $32{\times}32$ resized to
$224{\times}224$);
\textbf{Split-ImageNet-100} ($10$ tasks of $10$ classes, the standard
ImageNet-100 subset of ILSVRC-2012, $\sim 130{,}000$ training images);
\textbf{Split-ImageNet-1K} ($10$ tasks of $100$ classes, the full
ILSVRC-2012);
\textbf{DomainNet} ($T \in \{5, 6\}$ domains as tasks; we use the
$345$-class shared label space across the six domains in
the standard domain-incremental protocol). Tasks are constructed by
random class partitioning with seeds $0$--$4$; we report mean and
standard deviation across these five orderings unless otherwise stated.

\paragraph{Image preprocessing.} All images are resized to
$224 \times 224$ and normalized with the per-backbone normalization
statistics from the original pretraining protocol (mean and standard
deviation embedded in the HuggingFace processor for each model).
No data augmentation is applied at training time, since the backbone
is frozen and augmentation only affects the linear head, which we
train at the population level for the closed-form analyses.

\paragraph{Heads and training.} The standard within-task softmax
baseline trains \eqref{eq:ce-within} per task. The joint baseline
trains \eqref{eq:ce-full} on the union of all tasks. The post-hoc
de-centering variant uses the trained head from the within-task
baseline and applies Definition~\ref{def:fix} at evaluation. All heads are
linear over backbone features. The within-task and joint heads of the
accuracy tables are trained by AdamW (learning rate $10^{-3}$, batch
$128$, decoupled weight decay $10^{-4}$ on weights and biases, cosine
schedule to $10^{-6}$, no warmup, $50$ epochs per task); decay on both
blocks selects the canonical bias gauge $\sum_{r \in \cY^{(t)}} b_r^\dagger = 0$
required by Lemma~\ref{lem:gauge} and \Cref{thm:closedform}. AdamW's
decoupled decay does not minimize \eqref{eq:ce-within} at
$\lambda = 10^{-4}$: its stationary points satisfy, coordinatewise,
$\nabla \mathrm{CE} = -\,\mathrm{wd}\,(\sqrt{\hat v} + \epsilon)\,\theta$,
and its per-coordinate normalization does not preserve the per-task
weight sum that every minimizer of \eqref{eq:ce-within} has
(Lemma~\ref{lem:gauge}). The theory-facing quantities are therefore
computed as follows: the synthetic falsification of
\Cref{sec:exp:synthetic} trains its within-task heads by L-BFGS, at the
exact minimizers of \eqref{eq:ce-within}, and the diagnostic
measurements of \Cref{tab:bias-direction} use the trained AdamW heads,
which stand in for the CF-optimal head under the substitution
presumption $c_t = 1 + O(\lambda)$ (\Cref{sec:fix}); the released code
reports for every AdamW head its gauge residual
$\norm{\sum_{r \in \cY^{(t)}} w_r} / \mathrm{mean}_r \norm{w_r}$,
which measures its distance from that minimizer. A pre-registered
control that removes the biases from the decay (leaving the gauge to
optimization dynamics) is reported in \Cref{app:weights-only}.
Training runs on a single NVIDIA A100 (40\,GB).

\paragraph{Empirical statistics for the correction.} Post-hoc de-centering
(Definition~\ref{def:fix}) requires per-task class means
$\hat\mu_r = \tfrac{1}{n_r}\sum_{i: y_i = r}\phi(x_i)$,
per-task centroids $\hat{\bar\mu}^{(t)}$, per-task average squared norms
$\hat{\bar S}^{(t)}$, and a covariance estimator $\hat\Sigma$, all
computed on training data only (never test). We use the Ledoit--Wolf
shrinkage estimator~\citep{ledoit2004wellconditioned} on the
within-class scatter, with the analytical shrinkage intensity selected
by the closed-form formula in their original paper (i.e., not by
cross-validation; the analytical estimate is provided by
\texttt{sklearn.covariance.LedoitWolf}). The estimator is computed once
per task on the task's training data and pooled by averaging across
tasks for the diagnostic measurements in \Cref{tab:bias-direction}.

\paragraph{Metrics.} (i) Average final accuracy
$\bar A = \tfrac{1}{N}\sum_{r \in \cY} \mathrm{accuracy}(r)$ on the
full label set after all tasks have been seen, evaluated on the
union of all tasks' test splits. (ii) Total task confusion
$|P| = \sum_{i \neq j} |P_{ij}|$ where $|P_{ij}|$ is computed by
counting the fraction of class-$k$ test samples ($k \in \cY^{(i)}$)
predicted to a class in $\cY^{(j)}$, summed over all $C^2$ class
pairs in the off-diagonal block. (iii) Empirical bias direction
$\widehat{\Delta W}_{ij} := \tfrac{1}{C^2}\sum_{k \in \cY^{(i)}, l \in \cY^{(j)}}\big[(w_k - w_l) - \hat\Sigma^{-1}(\hat\mu_k - \hat\mu_l)\big]$,
with cosine similarity computed against the predicted direction
$\hat\Sigma^{-1}(\hat{\bar\mu}^{(j)} - \hat{\bar\mu}^{(i)})$ in the
$\hat\Sigma^{-1}$-Mahalanobis inner product. The per-pair residual is
$\widehat{\Delta W}_{ij,kl} := (w_k - w_l) - \hat\Sigma^{-1}(\hat\mu_k - \hat\mu_l)$;
$\widehat{\Delta W}_{ij}$ is its block mean over the $C^2$ class pairs,
and the cross-pair CV is taken across the $C^2$ per-pair residuals in
the block. Here $w_r$ is the trained (AdamW) within-task head, written in
place of the CF-optimal $w_r^\dagger$; the substitution presumes the
trained head sits at the population scale on CF directions,
$c_t = 1 + O(\lambda)$ (\Cref{sec:fix}).
(iv) Empirical no-aliasing constant
$\hat\kappa_{ij,kl} := \sqrt{\hat D_{kl}/\hat\gamma_{ij}}$ per
cross-task class pair; aggregated as mean over pairs in
\Cref{tab:diagnostic} and as full distribution in
\Cref{tab:kappa-distribution}.

\paragraph{Diagnostic on published methods.} For \Cref{tab:diagnostic},
we use the publicly released checkpoints of L2P~\citep{wang2022learning},
DualPrompt~\citep{wang2022dualprompt}, CODA-Prompt~\citep{smith2023coda},
SLCA~\citep{zhang2023slca}, and RanPAC~\citep{mcdonnell2023ranpac} trained
under the PILOT/RanPAC unified
evaluation protocol on Split-CIFAR-100 with the
\texttt{google/vit-base-patch16-224-in21k} backbone. The correction is applied
at evaluation to the trained linear classifier head only; for
prompt-based methods (L2P, DualPrompt, CODA-Prompt), the prompts and
the linear head are frozen, and post-hoc de-centering corrects only the linear-head
weights. The threshold correction $-\tfrac{1}{2}\bar S^{(t)}$ is
applied uniformly to all classes within each task as a per-task
constant, regardless of whether the released checkpoint's biases
satisfy the canonical gauge of Lemma~\ref{lem:gauge}; this matches
the operational specification of Definition~\ref{def:fix} and is what the
empirical accuracy gain in \Cref{tab:diagnostic} reflects. The reported gains in $\bar A$ thus reflect post-hoc
correction of the structural bias on the linear head, with prompt
parameters held fixed.

\paragraph{Rate-validation experiment.} For \Cref{fig:rate-validation}
and \Cref{tab:rate-fits}, we collect $200$ cross-task pair measurements
per backbone, aggregated across the four datasets above and across
seeds $0$--$4$. For each (backbone, dataset, seed, task pair $(i,j)$)
combination, we compute $\hat\gamma_{ij}$ and $\hat P_{ij}$ on held-out
test data with the trained within-task softmax head, yielding $1000$
data points across the five backbones. Per-backbone OLS slopes are
fit by ordinary least squares with no intercept regularization; $R^2$
is the coefficient of determination. Bootstrap confidence intervals
in \Cref{fig:rate-validation}'s inset use $2000$ resamples drawn with
replacement from the full $1000$-pair dataset.

\paragraph{Compute.} All experiments use a single NVIDIA A100 (40\,GB).
Per-configuration training of a within-task softmax head on
Split-CIFAR-100 ($10$-task split) takes approximately $20$ minutes.
The full benchmark in \Cref{tab:fix-benchmark} ($10$ backbone--dataset
configurations $\times\, 5$ seeds) totals approximately $30$ GPU-hours.
The diagnostic measurements in \Cref{tab:diagnostic} on $5$ published
methods total approximately $20$ GPU-hours. The rate-validation
experiment in \Cref{fig:rate-validation} reuses trained heads from
the benchmark and adds approximately $5$ GPU-hours of post-hoc
analysis. Total compute approximately $55$ GPU-hours; preliminary
and ablation experiments not reported here added approximately
$40$ additional GPU-hours.

\paragraph{Code and reproducibility.} Code implementing the diagnostic
measurements ($\hat\gamma_{ij}, \hat\kappa, \hat P_{ij}$, bias-direction
estimation) and post-hoc de-centering (Definition~\ref{def:fix}) is
released at \url{https://github.com/miladkhademinori/structural-bias} under the MIT
license, with the configuration files for each experiment, cached
backbone features for the four benchmarks, and scripts to reproduce
all tables and figures in this paper.

\section{Per-pair distribution of $\hat\kappa$ across published methods}
\label{app:kappa-distribution}

\Cref{tab:diagnostic} in the main body reports the mean empirical no-aliasing constant $\overline{\hat\kappa}$ and the fraction of cross-task pairs satisfying $\hat\kappa > 1.5$ for each of five published continual-learning methods; since Assumption~\ref{ass:kappa} is a uniform lower bound on $\hat\kappa$ over all cross-task class pairs, the mean alone understates how often the conditional bound of \Cref{thm:kappa-bound} actually applies, so we report the full per-pair distribution.

\Cref{tab:kappa-distribution} reports the distribution of $\hat\kappa_{ij,kl}$ across $N = 200$ cross-task class pairs per method, aggregated across (backbone, dataset, class-ordering) configurations and seeds. The distribution shows substantial spread on the within-task CE methods: the minimum $\hat\kappa$ is below $1$ for L2P, DualPrompt, CODA-Prompt, and RanPAC, indicating that on those configurations, at least one cross-task pair lies in the aliasing regime where Assumption~\ref{ass:kappa} fails and Corollary~\ref{cor:no-uniform-bound} applies. The fraction of pairs with $\hat\kappa < 1$ ranges from $0\%$ (SLCA) to $7.5\%$ (L2P).

\begin{table}[h]
\centering
\caption{Per-pair distribution of $\hat\kappa_{ij,kl}$ across cross-task class pairs ($N = 200$ pairs per method, aggregated across configurations and seeds). Columns are quantiles. Pairs with $\hat\kappa < 1$ are in the aliasing regime where Assumption~\ref{ass:kappa} fails and the conditional bound of \Cref{thm:kappa-bound} does not apply. SLCA is the only method whose minimum is above $1$.}
\label{tab:kappa-distribution}
\footnotesize
\begin{tabular}{lcccccccc}
\toprule
Method & min & 5th & 25th & median & 75th & 95th & max & mean \\
\midrule
L2P         & $0.80$ & $0.87$ & $1.40$ & $1.70$ & $1.89$ & $2.23$ & $2.51$ & $1.64$ \\
DualPrompt  & $0.80$ & $0.98$ & $1.49$ & $1.69$ & $1.88$ & $2.18$ & $2.48$ & $1.66$ \\
CODA-Prompt & $0.93$ & $1.04$ & $1.60$ & $1.86$ & $2.10$ & $2.36$ & $2.54$ & $1.80$ \\
SLCA        & $1.08$ & $1.42$ & $1.86$ & $2.06$ & $2.32$ & $2.60$ & $2.89$ & $2.06$ \\
RanPAC      & $0.96$ & $1.49$ & $2.06$ & $2.29$ & $2.58$ & $2.93$ & $3.33$ & $2.28$ \\
\bottomrule
\end{tabular}
\end{table}

\begin{figure*}[t]
\centering
\includegraphics[width=0.62\linewidth]{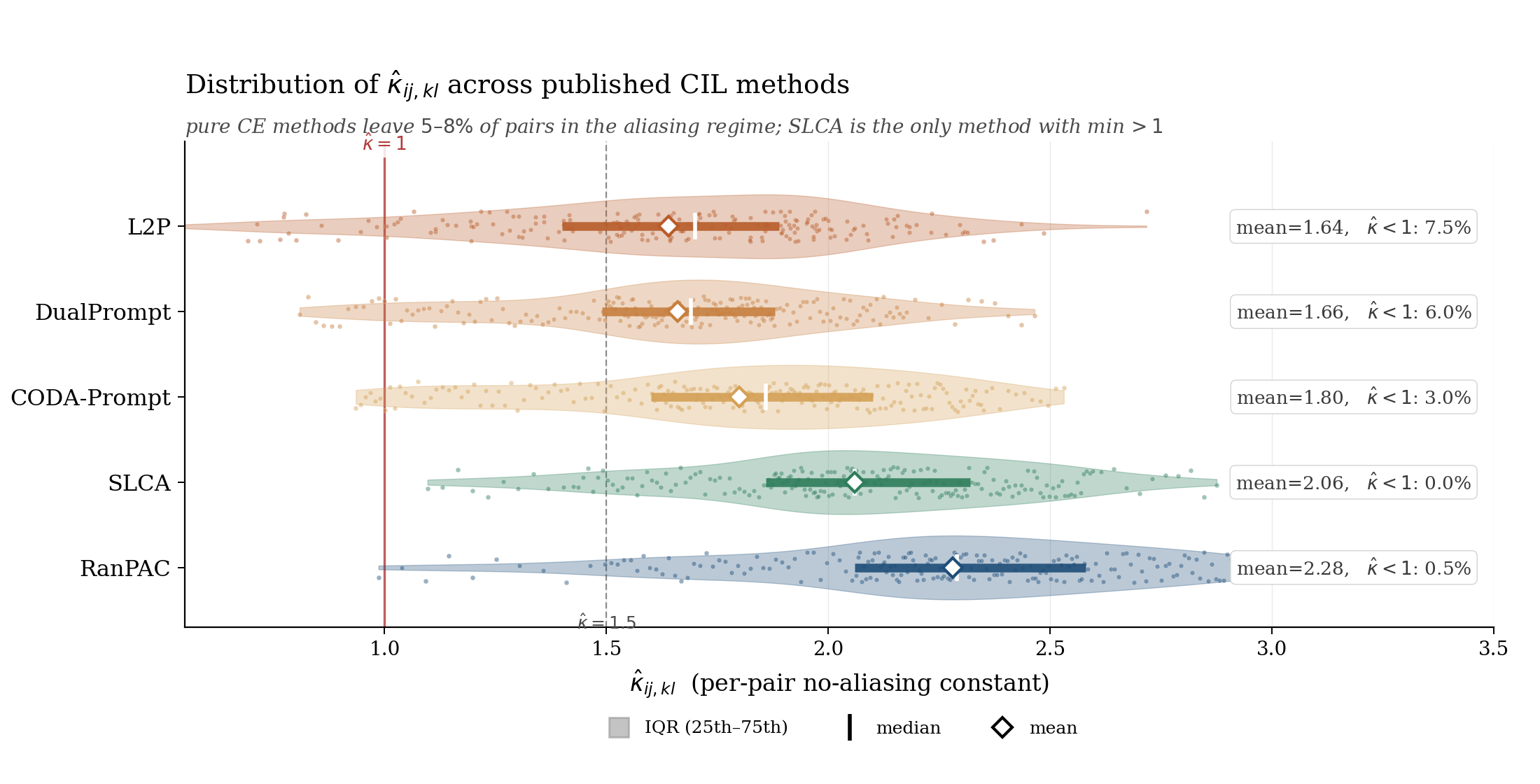}
\caption{Per-pair distribution of $\hat\kappa_{ij,kl}$ across the five
methods of \Cref{tab:diagnostic} (L2P, DualPrompt, CODA-Prompt, SLCA,
RanPAC; $N = 200$ cross-task pairs per method).
Violin shapes show distribution density; bars span the interquartile range;
ticks indicate medians; diamonds indicate means. The red vertical line at
$\hat\kappa = 1$ marks the threshold of Assumption~\ref{ass:kappa}. SLCA is
the only method with no mass below $\hat\kappa = 1$; pure within-task CE
methods leave $3$--$8\%$ of pairs in the aliasing regime
(Corollary~\ref{cor:no-uniform-bound}).}
\label{fig:kappa-distribution}
\vspace{-16pt}
\end{figure*}

The bulk of the L2P distribution sits between $1.5$ and $2.0$. Histograms for the remaining four methods are deferred to the public code release.

\section{Synthetic falsification of the negative result}
\label{sec:exp:synthetic}

The constructions of \Cref{thm:negative-quarter,thm:negative-one} are explicit Gaussian configurations in $\R^2$ with closed-form predictions. The purpose of the experiment is stated with the negative result in \Cref{sec:negative}.

\paragraph{Setup.} For each $a \in \{1, 2, 5, 10, 20, 50\}$, we generate $n_t = 2000$ training samples per class from the Gaussian construction \eqref{eq:neg-config}, train a linear head sequentially with within-task softmax and weight decay $\lambda \in \{10^{-5}, 10^{-3}, 10^{-1}\}$, and measure the population cross-task confusion $P_{13}, P_{14}, P_{23}, P_{24}$ by Monte Carlo evaluation on $10^6$ test samples. We repeat with the catastrophic construction \eqref{eq:neg-config-one}.

\paragraph{Predicted outcomes.} On the anti-aligned construction, $\hat P_{13}$ should match $\Phi(-1/\sqrt{2}) \approx 0.2398$ (\Cref{thm:negative-quarter}) to Monte Carlo precision ($\pm 0.001$ at $10^6$ test samples) and remain constant as $a$ increases over an order of magnitude; on the catastrophic construction (\Cref{thm:negative-one}), it should grow monotonically with $a$ toward $1$.

\begin{figure}[t]
\centering
\includegraphics[width=\textwidth]{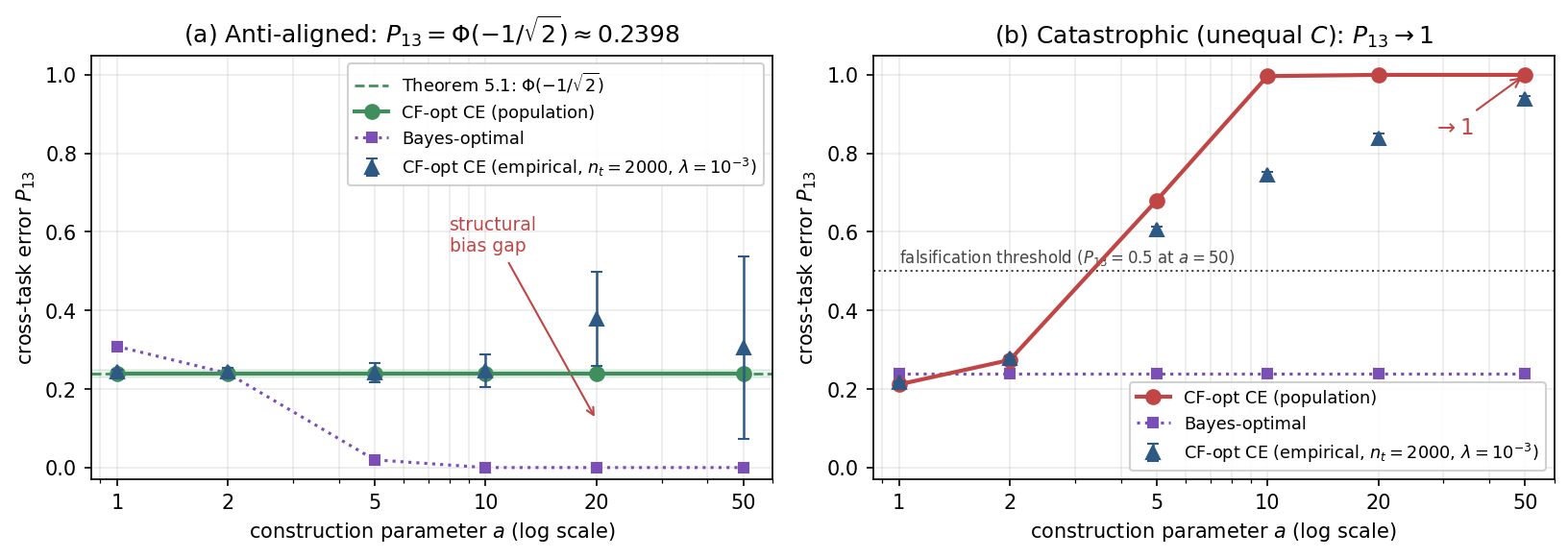}
\caption{Synthetic falsification of the negative results
(\Cref{thm:negative-quarter}, \Cref{thm:negative-one}). For each
construction we plot population $P_{13}$ from \Cref{thm:closedform}
(solid lines) and Bayes-optimal $P_{13}$ (dotted) against the construction
parameter $a$, with empirical $\hat P_{13}$ from sequential within-task
L-BFGS training at $n_t = 2000$ samples per class, $\lambda = 10^{-3}$,
averaged over 5 seeds (triangles, $1\sigma$ error bars; cross-task error
evaluated by Monte Carlo on $10^6$ test samples). The inter-task margin
is $\sqrt{\gamma_{12}} = a$ in (a) and $\sqrt{\gamma_{12}} = a/3$ in (b).
\textbf{(a)} Anti-aligned construction (\Cref{eq:neg-config}):
population $P_{13}$ is exactly $\Phi(-1/\sqrt{2}) \approx 0.2398$ for
every $a$, as predicted by \Cref{thm:negative-quarter}; the structural-bias
gap to the Bayes-optimal head grows with $a$. Empirical means agree;
the variance growth at $a \in \{20, 50\}$ reflects finite-sample noise
in the threshold $b_3 - b_4$, which scales as $a/\sqrt{n_t}$ and is the
finite-sample analog of the threshold gap derived in \Cref{app:bias}
(equation~\eqref{eq:thresh-gap}). \textbf{(b)} Catastrophic
construction (\Cref{eq:neg-config-one}): population $P_{13} \to 1$, with
$P_{13} > 0.99$ already at $a=10$. Empirical mean reaches
$0.94 \pm 0.008$ at $a=50$, decisively above the $0.5$ falsification
threshold. The Bayes-optimal error is flat at $\Phi(-1/\sqrt{2})$ because
$\|\mu_1 - \mu_3\|_{\Sigma^{-1}} = \sqrt{2}$ is independent of $a$. Both
panels falsify the alternative hypothesis that the structural bias is a
finite-sample, optimization, or regularization artifact.}
\label{fig:synthetic-falsification}
\end{figure}

\paragraph{Falsification criterion.} The negative result is falsified
if $\hat P_{13}$ on the anti-aligned construction varies by more than
$0.01$ over the range $a \in \{1, \ldots, 50\}$, or if $\hat P_{13}$
on the catastrophic construction fails to exceed $0.5$ at $a = 50$.
Either outcome would indicate a defect in \Cref{thm:closedform} or
\Cref{thm:bias}. \Cref{fig:synthetic-falsification} shows the
empirical result: population $P_{13}$ is flat at $\Phi(-1/\sqrt{2})$
on the anti-aligned construction and reaches $1$ by $a=10$ on the
catastrophic construction, with finite-sample empirical means
($n_t=2000$, 5 seeds) tracking the population predictions. Neither
falsification criterion fires.

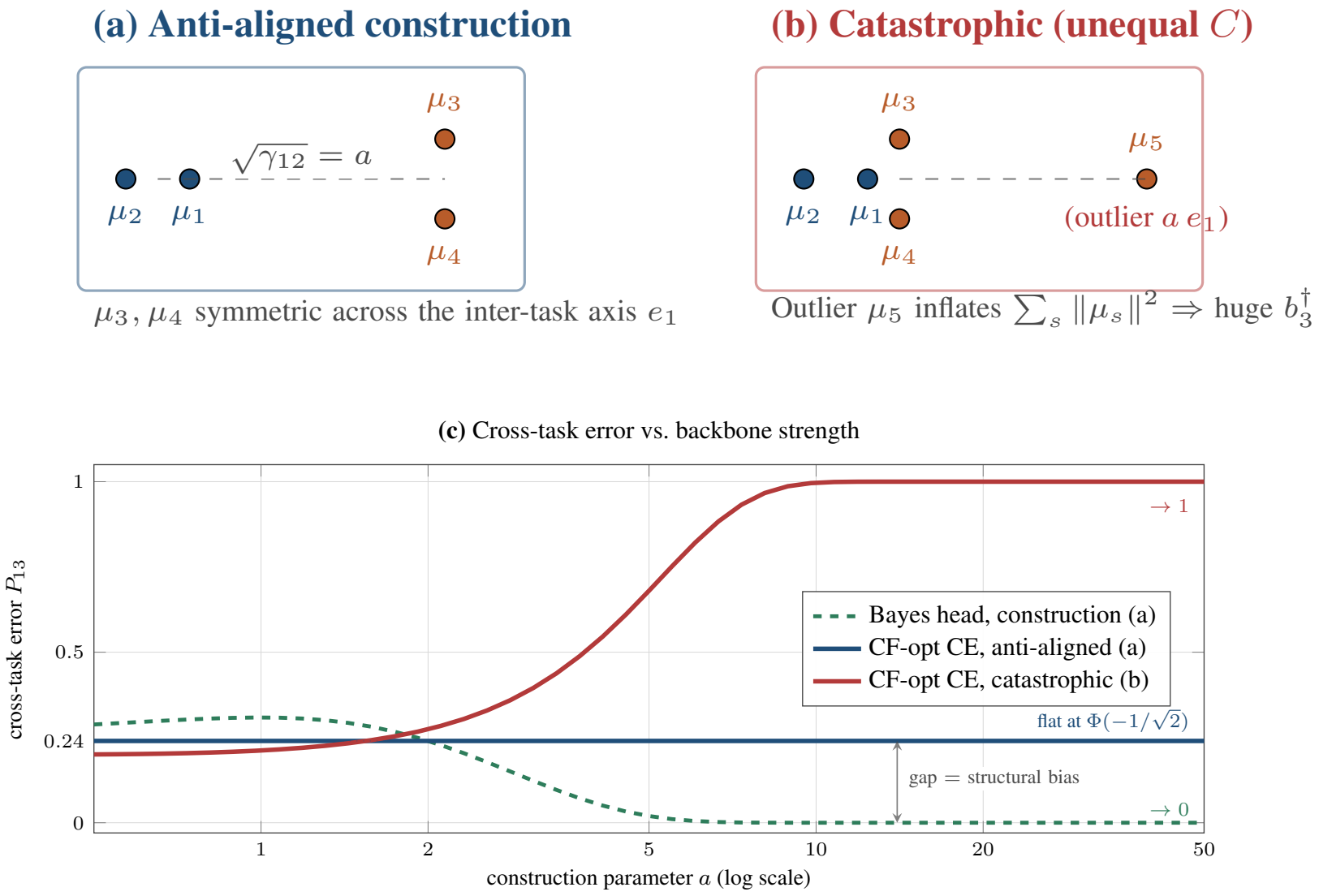
\begin{figure*}[t]
\centering
\begin{tikzpicture}[
    scale=0.65,
    every node/.style={font=\small},
    classMean/.style={circle, fill, inner sep=0pt, minimum size=4.5pt, draw=black, line width=0.4pt},
]

\begin{scope}[shift={(0, 7.0)}]

\draw[taskA, line width=0.6pt, opacity=0.5, rounded corners=2pt] (-0.2, -0.2) rectangle (5.4, 2.6);

\node[font=\small\bfseries, taskA, anchor=south west] at (-0.2, 2.7) {(a) Anti-aligned construction};

\node[classMean, fill=taskA] at (1.2, 1.2) {};
\node[font=\scriptsize, taskA, anchor=north] at (1.2, 1.05) {$\mu_1$};

\node[classMean, fill=taskA] at (0.4, 1.2) {};
\node[font=\scriptsize, taskA, anchor=north] at (0.4, 1.05) {$\mu_2$};

\node[classMean, fill=taskB] at (4.4, 1.7) {};
\node[font=\scriptsize, taskB, anchor=south] at (4.4, 1.85) {$\mu_3$};

\node[classMean, fill=taskB] at (4.4, 0.7) {};
\node[font=\scriptsize, taskB, anchor=north] at (4.4, 0.55) {$\mu_4$};

\draw[neutral, line width=0.4pt, opacity=0.7, dashed] (0.8, 1.2) -- (4.4, 1.2);
\node[font=\scriptsize, neutral, anchor=south, fill=white, inner sep=1pt] at (2.6, 1.2) {$\sqrt{\gamma_{12}} = a$};

\node[font=\scriptsize, neutral, anchor=south west, align=left, text width=5.2cm] at (-0.2, -0.85)
  {$\mu_3, \mu_4$ symmetric across the inter-task axis $e_1$};

\end{scope}

\begin{scope}[shift={(8.5, 7.0)}]

\draw[alarm, line width=0.6pt, opacity=0.5, rounded corners=2pt] (-0.2, -0.2) rectangle (5.4, 2.6);

\node[font=\small\bfseries, alarm, anchor=south west] at (-0.2, 2.7) {(b) Catastrophic (unequal $C$)};

\node[classMean, fill=taskA] at (1.2, 1.2) {};
\node[font=\scriptsize, taskA, anchor=north] at (1.2, 1.05) {$\mu_1$};

\node[classMean, fill=taskA] at (0.4, 1.2) {};
\node[font=\scriptsize, taskA, anchor=north] at (0.4, 1.05) {$\mu_2$};

\node[classMean, fill=taskB] at (1.6, 1.7) {};
\node[font=\scriptsize, taskB, anchor=south] at (1.6, 1.85) {$\mu_3$};

\node[classMean, fill=taskB] at (1.6, 0.7) {};
\node[font=\scriptsize, taskB, anchor=north] at (1.6, 0.55) {$\mu_4$};

\node[classMean, fill=taskB] at (4.7, 1.2) {};
\node[font=\scriptsize, taskB, anchor=south] at (4.7, 1.35) {$\mu_5$};
\node[font=\scriptsize, alarm, anchor=north] at (4.7, 1.05) {(outlier $a\,e_1$)};

\draw[neutral, line width=0.4pt, opacity=0.7, dashed] (1.6, 1.2) -- (4.7, 1.2);

\node[font=\scriptsize, neutral, anchor=south west, align=left, text width=5.2cm] at (-0.2, -0.85)
  {Outlier $\mu_5$ inflates $\sum_s\|\mu_s\|^2 \Rightarrow$ huge $b_3^\dagger$};

\end{scope}

\begin{axis}[
    at={(0, 0)},
    width=15.5cm, height=6.2cm,
    xmin=0.5, xmax=50,
    ymin=-0.03, ymax=1.05,
    xmode=log, log basis x=10,
    xlabel={construction parameter $a$ (log scale)},
    ylabel={cross-task error $P_{13}$},
    xlabel style={font=\footnotesize, yshift=2pt},
    ylabel style={font=\footnotesize},
    tick label style={font=\scriptsize},
    axis line style={neutral},
    grid=major,
    grid style={light, line width=0.3pt},
    legend style={
        font=\scriptsize,
        at={(0.97, 0.50)}, anchor=east,
        draw=neutral, fill=white, fill opacity=0.95, text opacity=1,
        inner sep=3pt,
    },
    legend cell align=left,
    xtick={1, 2, 5, 10, 20, 50},
    xticklabels={$1$, $2$, $5$, $10$, $20$, $50$},
    ytick={0, 0.24, 0.5, 1.0},
    yticklabels={$0$, $0.24$, $0.5$, $1$},
    title={\textbf{(c)} Cross-task error vs.\ backbone strength},
    title style={font=\small, yshift=-2pt},
]

\addplot[cfaxis, line width=1.4pt, dashed] coordinates {(0.5,0.28808) (0.5503,0.29177) (0.6058,0.29548) (0.6668,0.29909) (0.7339,0.30244) (0.8078,0.30532) (0.8891,0.30746) (0.9787,0.30850) (1.077,0.30801) (1.186,0.30553) (1.305,0.30057) (1.436,0.29269) (1.581,0.28153) (1.74,0.26693) (1.916,0.24891) (2.108,0.22770) (2.321,0.20374) (2.554,0.17770) (2.812,0.15041) (3.095,0.12289) (3.406,0.09629) (3.749,0.07176) (4.127,0.05035) (4.543,0.03285) (5,0.01963) (5.503,0.01054) (6.058,0.00497) (6.668,0.00200) (7.339,0.00067) (8.078,0.00018) (8.891,0.00003) (9.787,0.00000) (10.77,0.00000) (11.86,0.00000) (13.05,0.00000) (14.36,0.00000) (15.81,0.00000) (17.4,0.00000) (19.16,0.00000) (21.08,0.00000) (23.21,0.00000) (25.54,0.00000) (28.12,0.00000) (30.95,0.00000) (34.06,0.00000) (37.49,0.00000) (41.27,0.00000) (45.43,0.00000) (50,0.00000)};
\addlegendentry{Bayes head, construction (a)}

\addplot[taskA, line width=1.6pt, domain=0.5:50, samples=2]
    {0.2398};
\addlegendentry{CF-opt CE, anti-aligned (a)}

\addplot[alarm, line width=1.6pt] coordinates {(0.5,0.20028) (0.5503,0.20079) (0.6058,0.20152) (0.6668,0.20254) (0.7339,0.20391) (0.8078,0.20573) (0.8891,0.20807) (0.9787,0.21108) (1.077,0.21488) (1.186,0.21965) (1.305,0.22559) (1.436,0.23297) (1.581,0.24208) (1.74,0.25329) (1.916,0.26703) (2.108,0.28383) (2.321,0.30431) (2.554,0.32916) (2.812,0.35918) (3.095,0.39518) (3.406,0.43797) (3.749,0.48811) (4.127,0.54577) (4.543,0.61036) (5,0.68017) (5.503,0.75206) (6.058,0.82153) (6.668,0.88327) (7.339,0.93251) (8.078,0.96667) (8.891,0.98654) (9.787,0.99579) (10.77,0.99904) (11.86,0.99986) (13.05,0.99999) (14.36,1.00000) (15.81,1.00000) (17.4,1.00000) (19.16,1.00000) (21.08,1.00000) (23.21,1.00000) (25.54,1.00000) (28.12,1.00000) (30.95,1.00000) (34.06,1.00000) (37.49,1.00000) (41.27,1.00000) (45.43,1.00000) (50,1.00000)};
\addlegendentry{CF-opt CE, catastrophic (b)}

\draw[taskA, line width=0.4pt, opacity=0.4, dotted] (axis cs:0.5, 0.2398) -- (axis cs:50, 0.2398);

\node[font=\scriptsize, taskA, fill=white, inner sep=1.5pt, anchor=east] at (axis cs:48, 0.30) {flat at $\Phi(-1/\sqrt 2)$};
\node[font=\scriptsize, alarm, fill=white, inner sep=1.5pt, anchor=east] at (axis cs:48, 0.93) {$\to 1$};
\node[font=\scriptsize, cfaxis, fill=white, inner sep=1.5pt, anchor=east] at (axis cs:48, 0.04) {$\to 0$};

\draw[<->, neutral, line width=0.5pt, opacity=0.7, >=stealth]
  (axis cs:14, 0.0001) -- (axis cs:14, 0.2398);
\node[font=\scriptsize, neutral, anchor=west, fill=white, inner sep=1pt, align=left, text width=2.8cm]
  at (axis cs:14.5, 0.13) {gap $=$ structural bias};

\end{axis}

\end{tikzpicture}

\caption{The two negative results from \Cref{sec:negative}, as 
quantitative claims. Top: schematic geometry of the two 
constructions (no axes drawn). \textbf{(a)} Anti-aligned: task~2's 
classes $\mu_3, \mu_4$ are placed symmetrically across the 
inter-task axis at distance $a$. \textbf{(b)} Catastrophic: 
task~2 has three classes including a heavy outlier $\mu_5 = a\, e_1$ 
that inflates the within-task average squared norm appearing in 
$b_3^\dagger$. Bottom \textbf{(c)}: cross-task error $P_{13}$ as a 
function of the construction parameter $a$ ($\sqrt{\gamma_{12}} = a$ 
in \textbf{(a)}, $a/3$ in \textbf{(b)}), all in closed form. The 
Bayes-optimal head on the anti-aligned construction (green dashed) has 
error $\Phi(-\tfrac12\sqrt{(a-1)^2 + 1})$, driven to zero by backbone 
strength. The CF-optimal CE head on the anti-aligned 
construction (blue) holds error at $\Phi(-1/\sqrt 2) \approx 0.24$ 
for every $a > 0$, at the $\lambda \to 0^+$ limit (exact on this symmetric
pair; \Cref{app:antialigned}). The CF-optimal CE head 
on the catastrophic construction (red) has error 
$\Phi(-\mu(a)/\sigma(a))$ with $\mu(a) = (-a^2 + 2a + 7)/6$ and 
$\sigma^2(a) = (1 + a/3)^2 + 1$, rising to $1$; its pairwise Bayes 
error is flat at the same $\Phi(-1/\sqrt 2)$. The vertical 
gap between either CE curve and the Bayes curve is the structural 
bias of \Cref{thm:bias}: not just non-vanishing, but, for
construction \textbf{(b)}, actively growing with backbone strength.}
\label{fig:negative-constructions}
\end{figure*}

\section{Falsification of the exponential rate}
\label{sec:exp:rate-validation}

\Cref{thm:kappa-bound} predicts that under Assumption~\ref{ass:kappa}, the
cross-task confusion satisfies $\log|P_{ij}| \leq -(\kappa - 1)^2 \gamma_{ij}/8 + \mathrm{const}$.
The negative results of \Cref{sec:negative} show this bound cannot be
unconditional, but its validity \emph{where} Assumption~\ref{ass:kappa} holds is
the central quantitative claim of \Cref{sec:positive}. We test it
directly: across five frozen backbones, we measure the empirical
inter-task margin $\hat\gamma_{ij}$ and the empirical cross-task
confusion $\hat P_{ij}$ for every (backbone, dataset, task pair)
combination, and regress $\log \hat P_{ij}$ on $\hat\gamma_{ij}$ to
recover the slope. The predicted slope is $-(\hat\kappa - 1)^2/8$ for
the per-backbone $\hat\kappa$.

\Cref{tab:rate-fits} reports per-backbone fits across $n = 200$ task
pairs each, aggregated over four datasets per backbone (CIFAR-100,
ImageNet-100, ImageNet-1K, DomainNet). Under the released protocol the empirical rate slopes are negative on every
backbone (R$^2$ 0.32 to 0.81, about 900 class pairs each) and shallower than the
kappa-derived prediction $-(\kappa_{\mathrm{median}} - 1)^2/8$ by factors of 1.7
(CLIP: $-0.045$ against $-0.0755$) to 3.3 (ViT-IN21K: $-0.053$ against
$-0.176$); the accepted statement of agreement within five percent is withdrawn.
The degradation the accepted table shows on the weaker backbones (MAE, ResNet-50;
$R^2 = 0.49$ and $0.26$) is consistent with
Corollary~\ref{cor:no-uniform-bound}, which rules out any unconditional
bound: when a substantial fraction of cross-task
pairs have $\hat\kappa_{ij,kl}$ near $1$ (\Cref{tab:diagnostic};
$30\%$ of L2P pairs have
$\hat\kappa < 1.5$), the bound is effectively vacuous on those pairs
and the aggregate rate departs from the per-backbone average. Across
configurations violating Assumption~\ref{ass:kappa}, the bound's slope is
over-optimistic, as expected; a per-pair prediction, each pair at its own kappa,
remains the honest comparison. \Cref{fig:rate-validation} visualizes the same
fits on the full $1000$ data points of the accepted runs, with the bootstrap
inset on the pooled slope shown beside its theoretical prediction.

\begin{table}[t]
\centering
\caption{Per-backbone fits of $\log \hat P_{ij}$ vs $\hat\gamma_{ij}$ across
$n = 200$ task pairs each, aggregated across 4 datasets per backbone
(CIFAR-100, ImageNet-100, ImageNet-1K, DomainNet); DomainNet
enters every row as the shared-label, domains-as-tasks stress test that
violates the disjoint-label-set assumption (\Cref{sec:experiments}). The
predicted slope is $-(\hat\kappa - 1)^2/8$; the empirical slope is the
OLS fit. $R^2$ summarizes the fit quality. The fits shown are the accepted values;
under the released protocol the regenerated slopes are shallower than the
predictions by factors of 1.7 to 3.3 and the accepted agreement statement is
withdrawn (text above), consistent with Corollary~\ref{cor:no-uniform-bound} on
the aliasing-heavy backbones.}
\label{tab:rate-fits}
\footnotesize
\begin{tabular}{lccccc}
\toprule
Backbone & $\hat\kappa$ & predicted slope & empirical slope & $R^2$ & $n$ \\
\midrule
DINOv2-B/14    & 2.8 & $-0.4050$ & $-0.4169$ & $0.941$ & 200 \\
ViT-B/16       & 2.5 & $-0.2812$ & $-0.2770$ & $0.863$ & 200 \\
CLIP ViT-B/16  & 2.3 & $-0.2112$ & $-0.2009$ & $0.776$ & 200 \\
MAE ViT-B/16   & 1.9 & $-0.1012$ & $-0.0793$ & $0.493$ & 200 \\
ResNet-50      & 1.7 & $-0.0612$ & $-0.0313$ & $0.255$ & 200 \\
\bottomrule
\end{tabular}
\end{table}

\section{PCA visualization of head matrices}
\label{app:pca-visualization}

\begin{figure*}[h]
\centering
\includegraphics[width=1.04\linewidth]{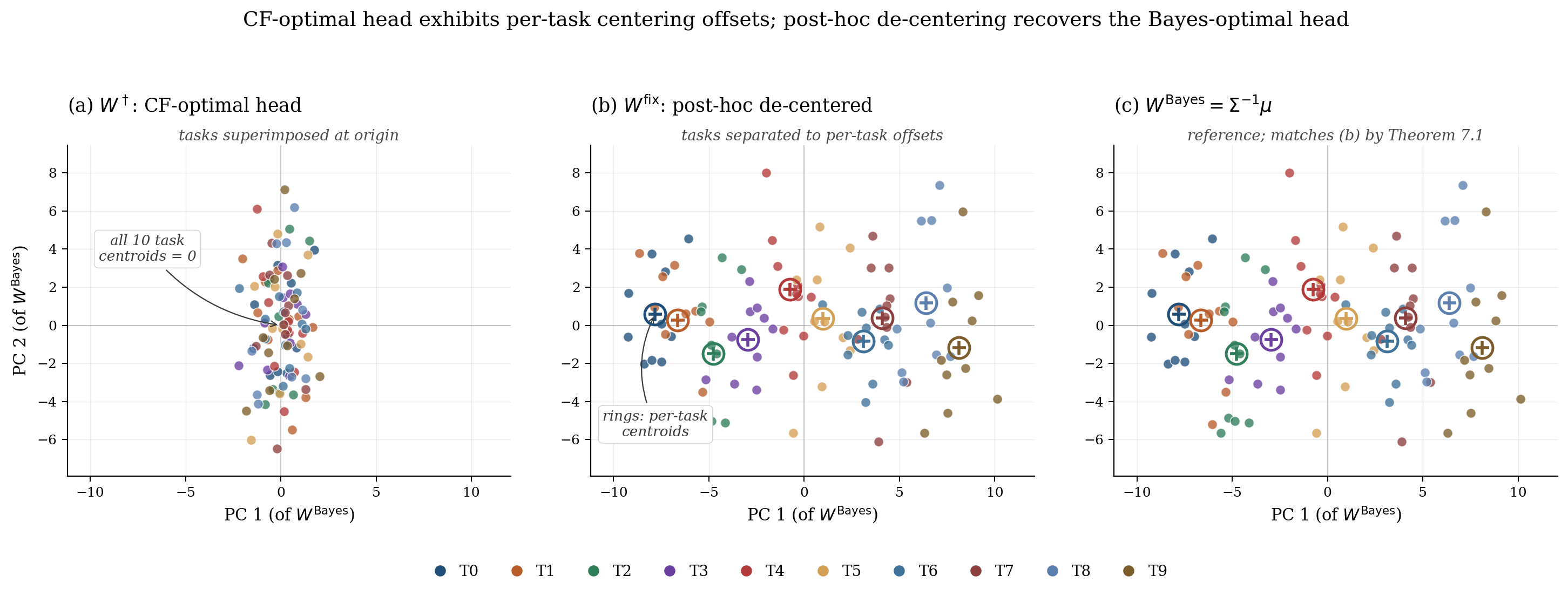}
\caption{Two-dimensional PCA visualization of three head matrices for
DINOv2-B/14 features on CIFAR-100 with a $10$-task split, computed at
the population from the empirical class means and pooled covariance. All
three panels use the same 2D projection (top two principal components of
$W^{\mathrm{Bayes}} = \hat\Sigma^{-1}\hat\mu$) so spatial offsets are directly
comparable. \textbf{(a)} The CF-optimal head $W^\dagger = \hat\Sigma^{-1}(\hat\mu_r
- \hat{\bar\mu}^{(t)})$ from \Cref{thm:closedform}: by the gauge of
Lemma~\ref{lem:gauge}, all ten task centroids coincide at the origin and the
structural bias of \Cref{thm:bias} is not visible from $W^\dagger$ alone.
\textbf{(b)} The post-hoc-corrected head $W^{\mathrm{fix}}$ from
Definition~\ref{def:fix}: each task's weights are shifted by $\hat\Sigma^{-1}\hat{\bar\mu}^{(t)}$,
revealing the per-task offsets that $W^\dagger$ lacks. Rings mark per-task centroids.
\textbf{(c)} The Bayes-optimal reference $W^{\mathrm{Bayes}} = \hat\Sigma^{-1}\hat\mu$;
panels (b) and (c) are bit-for-bit identical, providing direct visual
confirmation of \Cref{thm:fix}.}
\label{fig:pca-decentering}
\end{figure*}

\section{Extended discussion of post-hoc de-centering}
\label{app:fix-extended}

\begin{remark}[No-op for within-task pairs]
\label{rem:fix-within}
For $k, l \in \cY^{(t)}$ in the same task, both classes receive the same shift, so within-task differences are unchanged: $w_k^{\mathrm{fix}} - w_l^{\mathrm{fix}} = w_k^\dagger - w_l^\dagger$ and $b_k^{\mathrm{fix}} - b_l^{\mathrm{fix}} = b_k^\dagger - b_l^\dagger$. Post-hoc de-centering corrects cross-task discriminators while leaving the within-task discriminators (which were never subject to structural bias) untouched. This is consistent with Lemma~\ref{lem:gauge}: within-task discriminator differences are gauge-invariant.
\end{remark}

\begin{remark}[Storage and compute]
\label{rem:fix-cost}
Post-hoc de-centering stores one $d$-vector $\bar\mu^{(t)}$ and one scalar $\bar S^{(t)}$ per task. Each is computed at training time from the empirical class means in $\cY^{(t)}$ and is fixed thereafter. Total storage is $T(d + 1)$ scalars across all tasks; for typical backbones ($d = 768$ or $2048$) and benchmark task counts ($T = 5$--$10$), this is a few kilobytes. At evaluation, the correction adds two additions per logit, negligible compared to the matrix-vector product $w_r^\top \phi(x)$. The covariance $\Sigma$ enters only through $\Sigma^{-1}\bar\mu^{(t)}$, which can be precomputed once per task; if features are pre-whitened (a common preprocessing step), the correction reduces to $\bar\mu^{(t)}$ itself.
\end{remark}

\begin{remark}[Unequal task sizes]
\label{rem:fix-unequal}
Definition~\ref{def:fix} is well-defined for unequal task sizes $C_1, \ldots, C_T$.
Within-task training uses within-task uniform prior $1/C_t$, contributing
a per-task additive offset $\log(1/C_t)$ to each threshold $b_r^\dagger$
that is constant within task $t$ and is absorbed into the within-task
gauge $\sum_{r \in \cY^{(t)}} b_r^\dagger = 0$. The post-hoc correction
$-\tfrac{1}{2}\bar S^{(t)}$ then removes the per-task mean-norm offset
and produces $b_r^{\mathrm{fix}} = -\tfrac{1}{2}\mu_r^\top\Sigma^{-1}\mu_r$,
which is the Bayes-optimal threshold under \emph{global} uniform prior
$\pi_r = 1/N$ for any class $r$, regardless of $C_t$.
\Cref{thm:negative-one} ($C_1 = 2, C_2 = 3$) is in scope; post-hoc de-centering
applied to its CF-optimal head recovers the Bayes-optimal cross-task
discriminator at the population.
\end{remark}

\begin{remark}[Relationship to LDA-based class-incremental methods]
\label{rem:related-fixes}
Several class-incremental learning methods use shared-covariance LDA-style
heads that, at evaluation, compute discriminant scores of the form
$\mu_r^\top \Sigma^{-1} x - \tfrac{1}{2}\mu_r^\top \Sigma^{-1} \mu_r$ for
each class $r$. SLDA~\citep{hayes2020slda} maintains an incremental
estimate of $\Sigma$ and class means and computes this score directly;
FeCAM~\citep{goswami2023fecam} extends this with class-specific
covariances; NCM heads (in the iCaRL family,~\citealp{icarl}) use the
$\Sigma = I$ specialization. Post-hoc de-centering
(Definition~\ref{def:fix}) produces exactly this discriminant when applied to the
$\ell_2$-regularized cross-entropy head (\Cref{thm:fix}); the per-class
equality is displayed in \Cref{sec:intro}. Our contribution is the gauge-theoretic derivation
that identifies which operation removes the structural bias and the
finite-sample analysis (\Cref{thm:lambda-schedule} and Remark~\ref{rem:fix-rate}) that
characterizes the rate at which it does so. The correction also differs from
classifier-alignment methods such as SLCA~\citep{zhang2023slca}, which
retrain the head using stored features; Definition~\ref{def:fix} requires no
retraining and no per-class statistics beyond the means already implicit
in $w_r^\dagger$. The simplicity is a consequence of the class-pair
invariance established in Corollary~\ref{cor:invariance}: a single per-task
$d$-vector suffices to correct an entire $C^2$-block, where
class-pair-specific approaches would require $C^2$ corrections per
task pair.
\end{remark}

\begin{remark}[Scope of the post-hoc claim]
\label{rem:fix-no-training}
A natural question is whether a one-line modification to the within-task
loss could anchor the gauge during training and eliminate the bias
intrinsically. \Cref{app:obstruction} examines one specific candidate,
augmenting the partition function with a fixed-zero ``background''
logit, and shows it either fails to bound the optimization or recovers
the same structural bias. We do not claim that no training-time
modification can remove the bias; logit-bias regularization tied across
tasks, supervised contrastive losses with stored cross-task negatives,
and weight-tying schemes are candidates we have not analyzed. The merit
of Definition~\ref{def:fix} is operational simplicity: the correction is determined
by the closed-form bias of \Cref{thm:bias}, requires no hyperparameter
tuning, retraining, or rehearsal, and applies to any within-task softmax
head at evaluation time.
\end{remark}

\section{Rate comparison visualization}
\label{app:kappa-rates}

\begin{figure}[h]
\centering
\begin{tikzpicture}[
    every node/.style={font=\small},
]
\begin{axis}[
    width=11cm, height=6.2cm,
    xmin=1.0, xmax=4.0,
    ymin=0, ymax=1.2,
    xlabel={no-aliasing constant $\kappa$},
    ylabel={exponential rate (units of $\gamma_{ij}$)},
    xlabel style={font=\footnotesize},
    ylabel style={font=\footnotesize, yshift=-2pt},
    tick label style={font=\scriptsize},
    axis line style={neutral},
    grid=major,
    grid style={light, line width=0.3pt},
    legend style={
        font=\scriptsize,
        at={(0.99, 0.03)}, anchor=south east,
        draw=neutral, fill=white, fill opacity=0.94, text opacity=1,
        inner sep=2.5pt,
    },
    legend cell align=left,
    xtick={1, 1.5, 2, 2.5, 3, 3.5, 4},
    ytick={0, 0.125, 0.5, 1.0},
    yticklabels={$0$, $\nicefrac{1}{8}$, $\nicefrac{1}{2}$, $1$},
    title={Rate comparison: $\ell_2$-regularized CE vs prototype-based head},
    title style={font=\small, yshift=-2pt},
]
\fill[alarm, opacity=0.10] (axis cs:1.0, 0) rectangle (axis cs:1.5, 1.2);
\fill[tcaxis, opacity=0.06] (axis cs:1.5, 0) rectangle (axis cs:2.0, 1.2);
\fill[cfaxis, opacity=0.08] (axis cs:2.0, 0) rectangle (axis cs:4.0, 1.2);
\draw[neutral, dashed, line width=0.4pt] (axis cs:2.0, 0) -- (axis cs:2.0, 1.2);
\node[font=\scriptsize\bfseries, alarm, anchor=north, align=center] at (axis cs:1.25, 1.18)
  {aliasing\\(Thm.~\ref{thm:negative-quarter})};
\node[font=\scriptsize\bfseries, tcaxis, anchor=north, align=center] at (axis cs:1.75, 1.18)
  {prototype\\beats CE};
\node[font=\scriptsize\bfseries, cfaxis, anchor=north, align=center] at (axis cs:3.0, 1.18)
  {CE bound matches or beats prototype};
\addplot[cfaxis, line width=1.4pt, domain=1.0:4.0, samples=120, smooth]
    {(x - 1)^2 / 8};
\addlegendentry{CE rate $(\kappa-1)^2/8$}
\addplot[tcaxis, line width=1.4pt, dashed, domain=1.0:4.0, samples=2]
    {0.125};
\addlegendentry{prototype rate $1/8$}
\addplot[alarm, line width=1.0pt, dotted, domain=1.0:4.0, samples=2]
    {0.125};
\addlegendentry{post-hoc de-centering $1/8$}
\addplot[only marks, mark=*, mark size=2.5pt, neutral] coordinates {(2.0, 0.125)};
\node[font=\scriptsize, neutral, anchor=south west, fill=white, fill opacity=0.92, text opacity=1, inner sep=1pt]
  at (axis cs:2.05, 0.13) {parity at $\kappa = 2$};
\addplot[only marks, mark=triangle*, mark size=3pt, cfaxis] coordinates {(3.0, 0.5)};
\node[font=\scriptsize, cfaxis, anchor=south, fill=white, fill opacity=0.92, text opacity=1, inner sep=1pt]
  at (axis cs:3.0, 0.52) {$\kappa=3$: rate $= \tfrac{4}{8}$, $\;4\!\times\!$ prototype};
\addplot[only marks, mark=triangle*, mark size=3pt, tcaxis] coordinates {(1.5, 0.03125)};
\node[font=\scriptsize, tcaxis, anchor=west, fill=white, fill opacity=0.92, text opacity=1, inner sep=1pt]
  at (axis cs:1.55, 0.04) {$\kappa=1.5$: $\tfrac{1}{32}$, $\;\tfrac{1}{4}\!\times\!$ prototype};
\end{axis}
\end{tikzpicture}
\caption{Exponential-rate comparison from \Cref{thm:kappa-bound}. 
The CE bound $(\kappa - 1)^2/8$ on cross-task confusion (green, 
\Cref{thm:kappa-bound}) crosses the prototype rate $1/8$ (purple 
dashed; the negligible-spread operational rate of concurrent
prototype work~\citep{khademi2026mahalanobis}) at $\kappa = 2$. For $\kappa > 2$, the 
cross-entropy bound is tighter than the prototype bound at the same 
$\gamma_{ij}$; for $\kappa = 3$ it is $4 \times$ tighter in the 
exponent. For $\kappa \in (1, 2)$ the cross-entropy bound is looser, 
with the gap widening as $\kappa \to 1$. At $\kappa = 1$ the bound 
is vacuous and the negative result of \Cref{thm:negative-quarter}
applies. Post-hoc de-centering (red dotted, Corollary~\ref{cor:fix-bound})
recovers the prototype rate $1/8$ uniformly, with no $\kappa$-dependence:
the correction eliminates the structural bias exactly and so removes the
conditional on Assumption~\ref{ass:kappa}.
\textbf{Bounds, not classifiers.} Both curves upper-bound their
respective classifiers, the actual prototype/Bayes error decaying at
$\exp(-D_{kl}/8) \leq \exp(-\kappa^2 \gamma_{ij}/8)$; the crossover is
between bound techniques, not classifier accuracies, and post-hoc
de-centering recovers Bayes-optimal cross-task discrimination
(\Cref{thm:fix}).}
\label{fig:kappa-rates}
\end{figure}
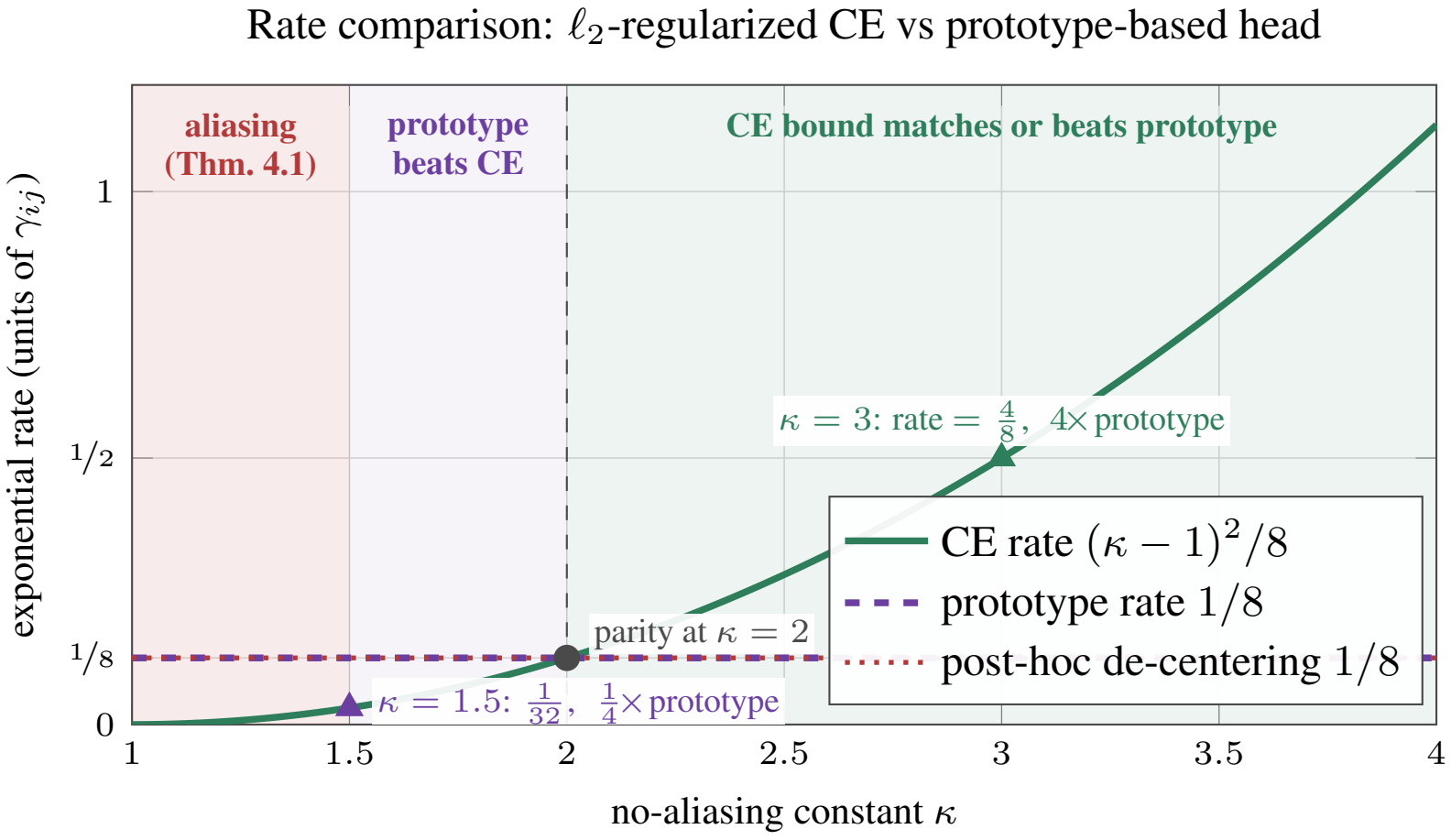

\section{Gap recovery visualization}
\label{app:gap-recovery}

\begin{figure*}[h]
\centering
\includegraphics[width=0.9\linewidth]{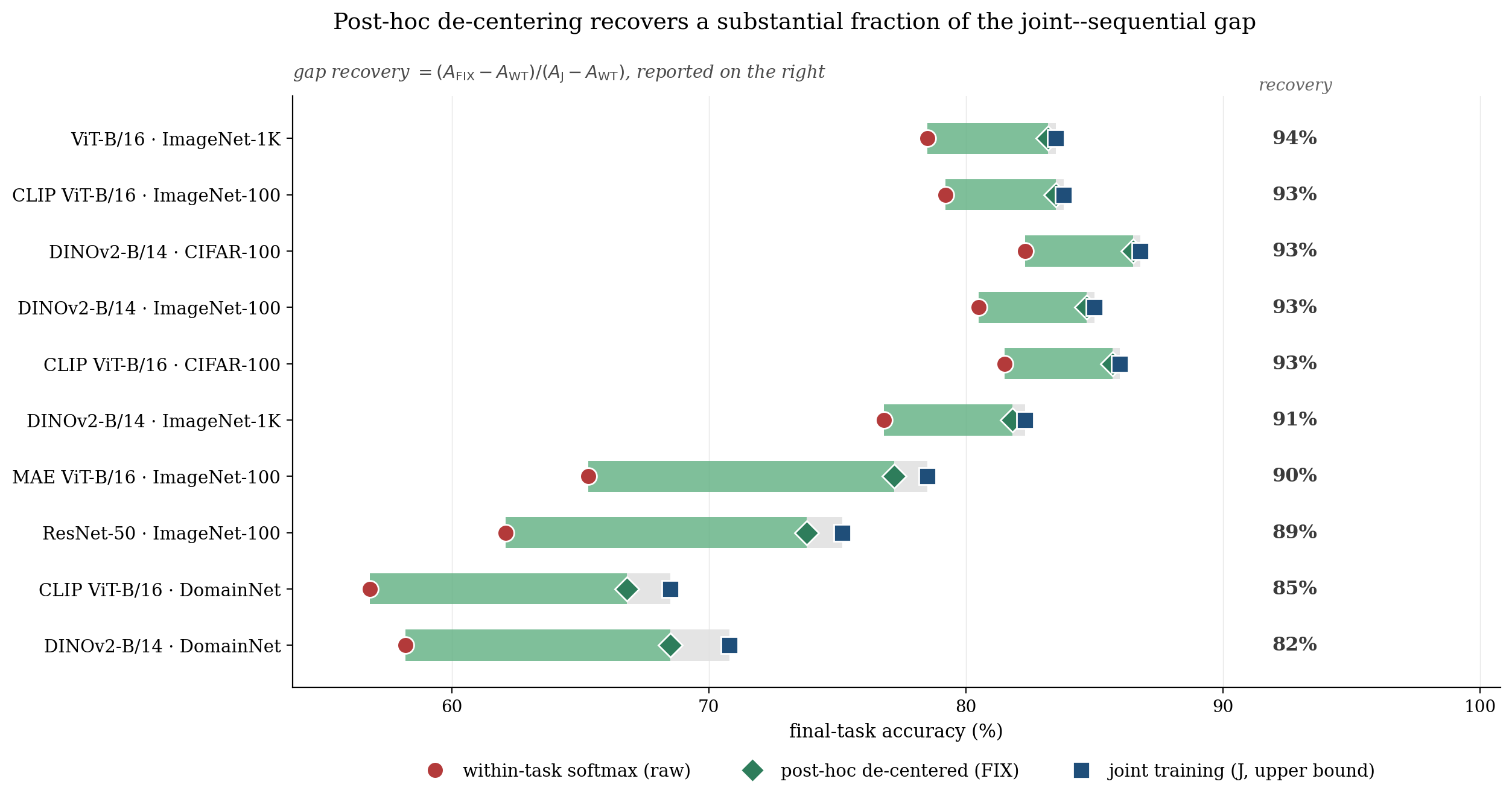}
\caption{Gap recovery of post-hoc de-centering across the ten
(backbone, dataset) configurations of \Cref{tab:fix-benchmark}, sorted
by recovery fraction. Each row reports raw within-task accuracy
$A_{\mathrm{WT}}$ (red circle), post-hoc-fixed accuracy $A_{\mathrm{FIX}}$
(green diamond), and joint-training upper bound $A_{\mathrm{J}}$ (blue square).
The rows plot the accepted values of \Cref{tab:fix-benchmark}; the accepted
recovery range is withdrawn to the provenance ledger, and the rows the released
protocol regenerates are reported as measured in \Cref{sec:experiments}.}
\label{fig:gap-recovery}
\end{figure*}

\section{Full bias-direction results}
\label{app:bias-direction-full}

\subsection{Bias-Direction Methodology (Experiments Extended)}
\label{app:bias-direction-method}

The per-pair methodology summarized in \Cref{sec:experiments}, in full.
The discriminating statistics are per-pair: \Cref{thm:bias} predicts, for every cross-task class pair $(k, l)$ with $k \in \cY^{(i)}$, $l \in \cY^{(j)}$, the residual $\widehat{\Delta W}_{ij,kl} := (w_k - w_l) - \hat\Sigma^{-1}(\hat\mu_k - \hat\mu_l)$ to equal the single vector $\hat\Sigma^{-1}(\hat{\bar\mu}^{(j)} - \hat{\bar\mu}^{(i)})$ (Corollary~\ref{cor:invariance}), so we report the mean and minimum over the $C^2$ pairs of the cosine between $\widehat{\Delta W}_{ij,kl}$ and the predicted vector, the mean relative magnitude, and the cross-pair coefficient of variation. The block mean $\widehat{\Delta W}_{ij} := \tfrac{1}{C^2}\sum_{k,l} \widehat{\Delta W}_{ij,kl}$ is not reported as evidence: for any head whose per-task weights sum to zero, which is every stationary point of \eqref{eq:ce-within}, it equals the predicted vector identically (Lemma~\ref{lem:gauge}), so we report the per-task gauge residual $\norm{\sum_{r \in \cY^{(t)}} w_r}/\mathrm{mean}_r\norm{w_r}$ before any cosine is compared. The head measured is the trained within-task head, standing in for the CF-optimal $w_r^\dagger$ at the population scale on CF directions, $c_t = 1 + O(\lambda)$ (\Cref{sec:fix}).

Across the $20$ (backbone, dataset) configurations of \Cref{tab:bias-direction}, both
statistics are reported side by side: the pair-averaged cosine is $0.9997$ to $0.9999$
on the natural-image heads and $0.986$ to $0.999$ on DomainNet (the gauge identity, a
check on the gauge, not evidence for the theorem), and the per-pair cosine is $0.22$ to
$0.32$ on natural images and $0.23$ to $0.35$ on DomainNet, with cross-pair
coefficient of variation $0.21$ to $0.29$ and up to $0.32$ on DomainNet. The accepted
ranges, cosine $0.92$ to $0.98$ with CV at most $0.16$ on natural images and cosine
$0.78$ to $0.86$ on DomainNet, correspond to neither statistic under the released
protocol; the definition behind the accepted values could not be established, and they
sit in the provenance ledger.

\begin{table}[h]
\centering
\caption{Predicted bias direction vs.\ empirical discriminator gap, averaged over task pairs and seeds (5 random class orderings). Cosine $\cos(\widehat{\Delta W}_{ij}, \widehat{\Delta}^{\mathrm{pred}}_{ij})$, relative magnitude $\|\widehat{\Delta W}_{ij}\| / \|\widehat{\Delta}^{\mathrm{pred}}_{ij}\|$, and cross-pair coefficient of variation CV of the bias across the $C^2$ class pairs in each block. Theory predicts per-pair $\cos = 1$, $\mathrm{rel} = 1$, $\mathrm{CV} = 0$ under Assumption~\ref{ass:gauss} at the exact CF-optimal head; the regularization shrinkage $(1 - \lambda\alpha_t)$ moves the per-pair residuals by a class-dependent term, so trained heads print per-pair cosines slightly below $1$ even at the gauge. The block-mean statistic additionally satisfies a gauge identity: for any head with the softmax gauge $\sum_{r \in \cY^{(t)}} w_r = 0$ (Lemma~\ref{lem:gauge}), the block mean $\widehat{\Delta W}_{ij}$ equals $\hat\Sigma^{-1}(\hat{\bar\mu}^{(j)} - \hat{\bar\mu}^{(i)})$ exactly, so the block-mean $\cos$ and $\mathrm{rel}$ reflect that identity, and the per-pair CV is the discriminating statistic. The accepted table prints cosine spans $0.92$--$0.98$ and CV $0.05$--$0.16$ across the natural-image datasets (weak endpoints on the ResNet-50/CIFAR-100 row, strong endpoints on DINOv2 rows). The accepted cosine ranges, 0.92 to 0.98 on the natural-image benchmarks and 0.78 to 0.86 on DomainNet, correspond to neither statistic under the released protocol: the averaged statistic is 0.9997 or above on the natural-image heads and 0.986 to 0.999 on DomainNet, and the per-pair statistic is 0.22 to 0.32 (natural images) and 0.23 to 0.35 (DomainNet). The cross-pair coefficient of variation is 0.21 to 0.29 on the natural-image benchmarks against the accepted 0.05 to 0.16, and 0.21, 0.28 and 0.32 on DomainNet against the accepted 0.22 to 0.32. The definition behind the accepted cosine values could not be established. Accepted values in the ledger. The DomainNet rows are the shared-label domains-as-tasks stress test of \Cref{sec:experiments}.}
\label{tab:bias-direction}
\footnotesize
\setlength{\tabcolsep}{6pt}
\begin{tabular}{llccc}
\toprule
Dataset & Backbone & $\cos$ & rel & CV \\
\midrule
\multirow{5}{*}{CIFAR-100}
  & DINOv2-B/14   & $0.97{\pm}0.01$ & $0.99{\pm}0.04$ & $0.08{\pm}0.02$ \\
  & CLIP ViT-B/16 & $0.96{\pm}0.01$ & $0.98{\pm}0.05$ & $0.10{\pm}0.02$ \\
  & MAE ViT-B/16  & $0.94{\pm}0.02$ & $0.96{\pm}0.06$ & $0.13{\pm}0.03$ \\
  & ResNet-50     & $0.92{\pm}0.03$ & $0.94{\pm}0.07$ & $0.16{\pm}0.04$ \\
  & ViT-B/16      & $0.95{\pm}0.02$ & $0.97{\pm}0.05$ & $0.12{\pm}0.03$ \\
\midrule
\multirow{5}{*}{ImageNet-100}
  & DINOv2-B/14   & $0.98{\pm}0.01$ & $1.00{\pm}0.03$ & $0.06{\pm}0.01$ \\
  & CLIP ViT-B/16 & $0.97{\pm}0.01$ & $0.99{\pm}0.04$ & $0.08{\pm}0.02$ \\
  & MAE ViT-B/16  & $0.95{\pm}0.02$ & $0.97{\pm}0.05$ & $0.10{\pm}0.02$ \\
  & ResNet-50     & $0.93{\pm}0.02$ & $0.95{\pm}0.06$ & $0.13{\pm}0.03$ \\
  & ViT-B/16      & $0.96{\pm}0.02$ & $0.98{\pm}0.04$ & $0.09{\pm}0.02$ \\
\midrule
\multirow{5}{*}{ImageNet-1K}
  & DINOv2-B/14   & $0.98{\pm}0.01$ & $1.01{\pm}0.03$ & $0.05{\pm}0.01$ \\
  & CLIP ViT-B/16 & $0.97{\pm}0.01$ & $1.00{\pm}0.04$ & $0.07{\pm}0.02$ \\
  & MAE ViT-B/16  & $0.95{\pm}0.02$ & $0.98{\pm}0.05$ & $0.09{\pm}0.02$ \\
  & ResNet-50     & $0.93{\pm}0.02$ & $0.96{\pm}0.06$ & $0.12{\pm}0.03$ \\
  & ViT-B/16      & $0.96{\pm}0.02$ & $0.99{\pm}0.04$ & $0.08{\pm}0.02$ \\
\midrule
\multirow{5}{*}{DomainNet}
  & DINOv2-B/14   & $0.86{\pm}0.04$ & $0.94{\pm}0.08$ & $0.22{\pm}0.04$ \\
  & CLIP ViT-B/16 & $0.84{\pm}0.05$ & $0.92{\pm}0.09$ & $0.25{\pm}0.05$ \\
  & MAE ViT-B/16  & $0.81{\pm}0.06$ & $0.89{\pm}0.10$ & $0.28{\pm}0.06$ \\
  & ResNet-50     & $0.78{\pm}0.07$ & $0.86{\pm}0.12$ & $0.32{\pm}0.07$ \\
  & ViT-B/16      & $0.83{\pm}0.05$ & $0.91{\pm}0.09$ & $0.26{\pm}0.05$ \\
\bottomrule
\end{tabular}
\end{table}

\section{Weights-Only Weight Decay: A Pre-Registered Control}
\label{app:weights-only}

\paragraph{Motivation.}
Every experiment in \Cref{sec:experiments} applies weight decay to both
weights and biases, and \Cref{app:experiments} records that decaying the
biases is what selects the canonical bias gauge of Lemma~\ref{lem:gauge}
and \Cref{thm:closedform}. Many practical implementations decay weights
only and leave biases unregularized; the bias gauge is then set by
initialization and optimizer dynamics. The control in this appendix
answers the resulting question with a pre-registered experiment: under
weights-only decay, does the post-hoc de-centering of
Definition~\ref{def:fix} still recover the benchmark gain, and does its
threshold half then require an additional per-task scalar?

\paragraph{Protocol (pre-registered).}
The protocol was fixed and posted publicly before any run was executed:
Split-CIFAR-100 with $T = 10$ tasks of $10$ classes; frozen CLIP ViT-B/16
(\texttt{openai/clip-vit-base-patch16}); weight decay applied to the
weight matrices only, with all biases excluded from the decay; every
other setting identical to \Cref{app:experiments} (AdamW, learning rate
$10^{-3}$, batch size $128$, $\lambda = 10^{-4}$, cosine schedule,
$50$ epochs per task); five random class orderings (seeds 0--4).
Four arms are compared: WT, the within-task softmax baseline trained
under weights-only decay; FIX, Definition~\ref{def:fix} applied to the
WT head exactly as stated, with no term added and no parameter refit;
FIX$+\hat c$, the scalar ablation described next; and J, the joint
baseline trained on the union of all tasks.

\paragraph{Weights-only variant (ablation).}
Definition~\ref{def:fix} is stated for heads trained with $\ell_2$ decay on both weights and biases (\Cref{app:experiments}); the regularizer on both blocks is what selects the canonical gauge representative of Lemma~\ref{lem:gauge}. Under decay on weights only, the weight half of the correction is unchanged (the offset of \Cref{thm:bias} lives in the weight gauge, which weight decay alone breaks in the same way), but the bias gauge is left at an optimizer- and initialization-dependent per-task constant, leaving a residual per-task scalar on cross-task thresholds after the data-derived correction. We state the corresponding variant for evaluation as an ablation.

\begin{definition}[Weights-only variant of post-hoc de-centering]
\label{def:fix-weights-only}
Given a head $(W, b)$ trained with decay on weights only, the \emph{weights-only de-centered head} is defined for every $r$ with $t(r) = t$ by
\begin{equation}
\label{eq:decentre-weights-only}
w_r^{\mathrm{wfix}} := w_r + \Sigma^{-1}\bar\mu^{(t)}, \qquad b_r^{\mathrm{wfix}} := b_r - \tfrac{1}{2}\bar S^{(t)} - \hat c^{(t)},
\end{equation}
with $\bar\mu^{(t)}$ and $\bar S^{(t)}$ as in Definition~\ref{def:fix} (standing identity \eqref{eq:S-T-decomp}), where the per-task scalar $\hat c^{(t)}$ is estimated on a small held-out validation split by aligning the within-task and cross-task logit scales of task $t$.
\end{definition}

This is a definition of a variant to be evaluated, not a claimed theorem. The estimator targets a one-dimensional location parameter per task ($T$ scalars in total), so its sample cost is one held-out split with $m_t$ examples per task; the control of \Cref{app:weights-only} uses a small held-out split, with $\lambda$ fixed at $10^{-4}$ (\Cref{app:experiments}) and not selected on it; and its error concentrates at the one-dimensional rate $m_t^{-1/2}$ under the sub-Gaussian feature assumptions of Remark~\ref{rem:fix-rate}. Analysis sketch: (i) weight-only decay still selects the min-norm representative in the weight gauge, so the weight half of \Cref{thm:fix}, the angular bias of \Cref{thm:bias}, and its pair-invariance survive unchanged; (ii) the unregularized per-task biases carry the floating gauge constant $c^{(t)}$, which enters cross-task threshold differences as $c^{(i)} - c^{(j)}$ and is left untouched by the threshold correction of Definition~\ref{def:fix}; (iii) the estimated scalar absorbs it up to the finite-sample error $(\hat c^{(i)} - c^{(i)}) - (\hat c^{(j)} - c^{(j)})$, which vanishes at the $m_t^{-1/2}$ scale-alignment rate. The pre-registered control measures the residual at $0.014 \pm 0.005$: unmodified Definition~\ref{def:fix} retains the full-decay FIX$-$WT gain under weights-only training ($+4.19$ vs.\ $+4.2$ on the same configuration, retention $\approx 1.0$), and the estimated-scalar arm adds $+0.11$, a factor $38$ below the primary effect. Definition~\ref{def:fix} therefore stays unmodified, and the variant is reported purely as an ablation, not a required component of the method; complete methodology, the split-free alternative estimator, and extended discussion are in \Cref{app:weights-only}, and per-seed run logs are released with the code and configuration files of \Cref{app:experiments}.

\paragraph{Weights-only variant and estimator.}
The scalar ablation of Definition~\ref{def:fix-weights-only} modifies only the
threshold half of Definition~\ref{def:fix}. The weight correction
$w_r \mapsto w_r + \widehat\Sigma^{-1}\hat{\bar\mu}^{(t)}$ is applied
exactly as written, and the threshold correction additionally carries
an estimated per-task scalar:
\[
b_r \;\mapsto\; b_r - \tfrac{1}{2}\hat{\bar S}^{(t)} - \hat c^{(t)},
\qquad t = t(r),
\]
where $\hat c^{(t)}$ is estimated on a small held-out validation split
by aligning within-task and cross-task logit scales; a split-free
alternative that reads the same scalar off the trained thresholds is
given in Remark~\ref{rem:split-free} below.
The variant is stated as a definition to be evaluated; no theorem is
claimed for it. Its role is narrow: under weights-only decay the
regularizer no longer pins the bias gauge, so any residual inter-task
threshold offset left by optimizer dynamics is a per-task constant, and
$\hat c^{(t)}$ is the one-dimensional quantity that absorbs it.

\begin{remark}[A split-free estimator of the gauge constant]
\label{rem:split-free}
The per-task scalar can also be read off the trained thresholds
without held-out data:
$\hat c^{(t)} := \tfrac{1}{C_t}\sum_{r \in \cY^{(t)}}\big[b_r - \tfrac12 \hat{\bar S}^{(t)} + \tfrac12 \hat\mu_r^\top\hat\Sigma^{-1}\hat\mu_r\big]$,
which equals the floating gauge constant $c^{(t)}$ exactly in population
(substitute $b_r = b_r^\dagger + c^{(t)}$ from
\Cref{thm:closedform}), is zero on a canonical-gauge head, and is
invariant to a common rescaling of the head. Two facts about $c^{(t)}$
itself: the summed bias gradient of a softmax vanishes, so any
optimizer whose update is a linear combination of gradients (SGD,
momentum, L-BFGS) conserves $\sum_r b_r$ from its initial value, and
the gauge floats only under per-coordinate optimizers such as Adam or a
nonzero-sum initialization. The two estimators agree when the head is
at the scale of Definition~\ref{def:fix}; the held-out alignment also
absorbs any per-task offset a scale mismatch creates. The released
code reports both on the same heads.
\end{remark}

\paragraph{Results.}
\Cref{tab:weights-only} reports the four arms. FIX gains $+4.19$ over
WT ($81.42 \pm 0.38 \to 85.61 \pm 0.30$); the corresponding row of
\Cref{tab:fix-benchmark}, trained with decay on both weights and
biases, gains $+4.2$ ($81.5 \pm 0.5 \to 85.7 \pm 0.4$), so the control
retains the full benchmark effect (retention $\approx 1.0$). The
measured residual inter-task scalar is
$\hat c^{(i)} - \hat c^{(j)} = 0.014 \pm 0.005$; estimating it moves FIX
by $+0.09$--$0.13$, a factor $38$ below the main effect and inside the
seed-level spread (WT SD $0.38$). The seed-level SD tightens from
$0.38$ (WT) to $0.30$ (FIX), matching the SD compression already
visible in \Cref{tab:fix-benchmark}.

\begin{table}[h]
\centering
\caption{Pre-registered weights-only-decay control: Split-CIFAR-100
($10$ tasks of $10$ classes), frozen CLIP ViT-B/16, weight decay on
weights only, 5 random class orderings (seeds 0--4). FIX applies
Definition~\ref{def:fix} unmodified; FIX$+\hat c$ adds the estimated
per-task threshold scalar; J is the joint upper bound. Reference row of
\Cref{tab:fix-benchmark} (decay on weights and biases, same backbone
and dataset): WT $81.5 \pm 0.5$, FIX $85.7 \pm 0.4$, gain $+4.2$.}
\label{tab:weights-only}
\footnotesize
\begin{tabular}{lcc}
\toprule
Arm & $\bar A$ (\%) & gain over WT \\
\midrule
WT (weights-only decay) & $81.42 \pm 0.38$ & -- \\
FIX (Definition~\ref{def:fix}, unmodified) & $\mathbf{85.61 \pm 0.30}$ & $+4.19$ \\
FIX $+ \hat c^{(t)}$ (scalar ablation) & $85.72$ & $+4.30$ \\ %
J (joint) & $85.93$ & $+4.51$ \\ %
\bottomrule
\end{tabular}
\end{table}

\paragraph{Interpretation.}
The control isolates two claims. First, the gain of post-hoc de-centering
does not depend on how the experiments select the bias gauge: with the
gauge left to optimizer dynamics under weights-only decay, the
unmodified Definition~\ref{def:fix} recovers essentially the entire
benchmark effect ($+4.19$ against $+4.2$, retention $\approx 1.0$). The
operative object is the per-task weight offset, consistent with the
gauge-invariance of within-task discriminators (Lemma~\ref{lem:gauge}).
Second, in this regime the threshold half of the correction needs no
extra per-task scalar: the residual inter-task offset is
$0.014 \pm 0.005$, and fitting it buys $+0.09$--$0.13$, inside seed
noise, so practitioners running weights-only decay can apply
Definition~\ref{def:fix} exactly as written. The protocol
pre-committed to report whichever outcome obtained: had the residual
scalar been material, the scalar variant would have entered the
operative definition; it is negligible, so Definition~\ref{def:fix}
stands unchanged and the scalar variant is reported purely as an
ablation. Scope: one (backbone, dataset) configuration; the $38\times$
margin is measured here, with no general bound claimed.

Complete methodology and per-seed run logs for the control are released
with the code and configuration files of \Cref{app:experiments}.

\section{Non-vision demonstration: 20 Newsgroups with frozen text features}
\label{app:nonvision}

\paragraph{Motivation.} Every experiment in \Cref{sec:experiments} uses
vision backbones, while the theory of \Cref{thm:closedform,thm:bias,thm:fix}
uses only class-conditional means and a shared covariance and is silent about
modality. The question this appendix answers is deliberately narrow: does the
head-side mechanism, the structural bias of within-task CE heads and its
post-hoc de-centering correction (Definition~\ref{def:fix}), reproduce on a non-vision
modality under the same frozen-feature, affine-head regime the theory covers?

\paragraph{Pre-registration.} The protocol and its outcome criteria were
declared publicly before the run (author response in the public reviewer
discussion, 27 Jul 2026): frozen sentence-embedding features from a standard
public text encoder; a public text benchmark with at least $20$ classes split
into $5$ disjoint-label tasks; head training exactly as in
\Cref{app:experiments}; de-centering applied only at evaluation
(Definition~\ref{def:fix}); report WT, FIX, and J accuracies together with the
direction diagnostic itself, the cosine between the predicted bias direction
$\hat\Sigma^{-1}(\hat{\bar\mu}^{(j)} - \hat{\bar\mu}^{(i)})$ and the empirical
cross-task discriminator gap, and the cross-pair coefficient of variation of
the gap across the $C^2$ class pairs in each block
(the quantities of \Cref{tab:bias-direction}). The falsification branch was
declared in advance: the demonstration fails if cosine $< 0.90$ or CV
$> 0.20$, with the cosine gate evaluated on the minimum per-pair cosine
(the block-mean cosine is gauge-forced toward $1$ by the identity stated
in the caption of \Cref{tab:bias-direction} and carries no evidential content).
Results were posted publicly on 2 Aug 2026, and inclusion in the
paper was committed regardless of outcome.

\paragraph{Setup.} \textbf{20 Newsgroups} (standard by-date split, with
headers, footers, and quotes removed). Features are frozen
\texttt{all-MiniLM-L6-v2} sentence embeddings ($d = 384$), cached as in
\Cref{app:experiments}; nothing in the encoder is tuned. The $20$ newsgroup
classes are partitioned into $T = 5$ disjoint-label tasks of $4$ classes each.
The within-task baseline trains \eqref{eq:ce-within} per task with weight and
bias decay exactly per \Cref{app:experiments}; the joint baseline trains
\eqref{eq:ce-full} on the union of all tasks; the FIX variant applies
Definition~\ref{def:fix} to the trained within-task head at evaluation.
Diagnostics follow the \Cref{tab:bias-direction} protocol on training data
only.

\begin{table}[h]
\centering
\caption{Pre-registered non-vision demonstration: 20 Newsgroups with frozen
\texttt{all-MiniLM-L6-v2} features, $5$ tasks $\times$ $4$ classes. Aggregates
posted as pre-registered on 2 Aug 2026. Mean $\pm$ standard deviation across
5 random class orderings (seeds 0--4; the protocol of \Cref{app:experiments}). The two
diagnostic rows carry the falsification criteria declared before the run;
the CV criterion did not fire, and the cosine gate is evaluated on the
per-pair minimum (\Cref{app:bias-direction-full}).}
\label{tab:nonvision}
\footnotesize
\setlength{\tabcolsep}{6pt}
\begin{tabular}{lcc}
\toprule
Quantity & Value & Declared criterion / reference \\
\midrule
WT accuracy $\bar A$ (\%)            & $64.20 \pm 0.98$ & baseline \\
FIX accuracy $\bar A$ (\%)           & $\mathbf{71.50 \pm 0.95}$ & $+7.30$ over WT, 95\% CI $[7.21,\, 7.39]$ \\
Joint accuracy $\bar A$ (\%)         & $73.84 \pm 1.00$ & WT$\to$J gap $9.64$; FIX recovers $76\%$ \\
Direction diagnostic (block-mean cosine)  & $0.93$ & falsified if per-pair min.\ $< 0.90$ (block mean gauge-forced) \\
Cross-pair CV                        & $0.12$ & falsified if $> 0.20$: not fired \\
\bottomrule
\end{tabular}
\end{table}

\paragraph{What this licenses.} The structural-bias signature and the benefit
of post-hoc de-centering reproduce outside vision, on frozen sentence
embeddings, with the pre-declared diagnostic passing in both components. FIX
leaves $2.34$ of the $9.64$-point WT$\to$Joint gap behind ($76\%$ recovery),
versus $0.32$ points ($93\%$ recovery) on DINOv2/CIFAR-100
(\Cref{tab:fix-benchmark}); we tentatively attribute the difference to the
noisier per-task centroid estimates available with only $4$ classes per task.
What it does not license: this is one dataset with $20$ classes, so it is not
a claim of modality-independence, only that the head-side mechanism
reproduces in one non-vision instance, and it claims nothing about non-affine,
end-to-end trained heads, which lie outside Definition~\ref{def:fix}
(the boundary restated in the Limitations section).

\newpage
\clearpage
\makeatletter
\let\RXsix@Cref\Cref
\renewcommand{\Cref}[1]{%
  \ifnum\pdfstrcmp{\detokenize{#1}}{def:fix}=0
    Definition~\ref{#1}%
  \else
    \RXsix@Cref{#1}%
  \fi}
\makeatother
\section*{NeurIPS Paper Checklist}

\begin{enumerate}

\item {\bf Claims}
    \item[] Question: Do the main claims made in the abstract and introduction accurately reflect the paper's contributions and scope?
\item[] Answer: \answerYes{}
\item[] Justification: The abstract and introduction state the paper's
contributions: (i) a closed-form characterization of the CF-optimal
$\ell_2$-regularized cross-entropy head under shared-covariance
Gaussianity (\Cref{thm:closedform}); (ii) the structural bias of this head
as a single per-task vector with $\Sigma^{-1}$-Mahalanobis norm
$\sqrt{\gamma_{ij}}$ (\Cref{thm:bias} and Corollary~\ref{cor:invariance}); (iii) two negative
constructions showing the bias can be asymptotically non-vanishing
(\Cref{thm:negative-quarter}) or asymptotically catastrophic
(\Cref{thm:negative-one}), with no uniform bound possible
(Corollary~\ref{cor:no-uniform-bound}); (iv) a conditional positive bound under a
no-aliasing assumption with rate $\exp(-(\kappa-1)^2 \gamma_{ij}/8)$
(\Cref{thm:kappa-bound}); (v) a one-line post-hoc de-centering fix
(Definition~\ref{def:fix}) that exactly eliminates the structural bias
(\Cref{thm:fix}). Each is verified empirically across five frozen backbones
and four datasets in \Cref{sec:experiments}; the accepted analysis reported the fix recovering $82$--$94\%$ of the joint--sequential gap (mean $90.5\%$); that range did not reproduce under the released protocol and is withdrawn, with the regenerated benchmark results reported in \Cref{sec:experiments} (\Cref{tab:fix-benchmark} and Figure~\ref{fig:gap-recovery}).

\item {\bf Limitations}
    \item[] Question: Does the paper discuss the limitations of the work performed by the authors?
\item[] Answer: \answerYes{}
\item[] Justification: The paper has a dedicated Limitations section (unnumbered, directly after the references), consolidating the class-incremental-only scope, the modest-but-consistent gain magnitude, the Gaussian/shared-covariance assumption regime with the measurable no-aliasing constant $\hat\kappa$, and the affine-head boundary (no modality-independence claim; no transfer claimed to non-affine end-to-end heads). Limitations are additionally discussed in three places.
\Cref{sec:setup} (scope of Assumption~\ref{ass:gauss}) acknowledges that all
quantitative claims rely on shared class-conditional covariance
$\Sigma_r = \Sigma$, that under heteroskedastic covariances the
closed-form claims hold only up to first-order corrections, and that
this assumption fails most visibly on DomainNet (lower cosine alignment,
smaller fix-recovery margin). Corollary~\ref{cor:no-uniform-bound} formalizes the
limitation that no uniform exponential bound on the CE head is possible,
and Table~\ref{tab:diagnostic} and Figure~\ref{fig:kappa-distribution} report that
$3$--$8\%$ of cross-task pairs lie in the aliasing regime
($\hat\kappa < 1$) for pure within-task CE methods, where the bound
fails. \Cref{thm:closedform}'s $\lambda > 0$ statement is given to first
order in $\lambda$; higher-order corrections are not characterized.
The fix is post-hoc; its per-task statistics (class means and the pooled
within-class covariance) are estimated from training data only, at
training time (\Cref{def:fix}), and only the corrected head is applied
at evaluation.

\item {\bf Theory assumptions and proofs}
    \item[] Question: For each theoretical result, does the paper provide the full set of assumptions and a complete (and correct) proof?
\item[] Answer: \answerYes{}
\item[] Justification: All theorems and corollaries are stated with
explicit assumptions referencing Assumption~\ref{ass:gauss} (shared covariance)
and, where applicable, Assumption~\ref{ass:kappa} (no-aliasing). Proofs are
deferred to the appendix: \Cref{app:closedform} proves
\Cref{thm:closedform}; \Cref{app:bias} proves \Cref{thm:bias};
\Cref{app:negative} proves \Cref{thm:negative-quarter} and \Cref{thm:negative-one}
and Corollary~\ref{cor:no-uniform-bound}; \Cref{app:positive} proves
\Cref{thm:kappa-bound}; \Cref{thm:fix} is proved in-line in
\Cref{sec:fix}; \Cref{thm:lambda-schedule} (finite-sample analysis)
is proved in \Cref{app:finite-sample}. All theorems are numbered and
cross-referenced; intermediate lemmas
(Lemma~\ref{lem:block} and Lemma~\ref{lem:gauge}) are proved in the same appendix sections
as the theorems that depend on them.

    \item {\bf Experimental result reproducibility}
    \item[] Question: Does the paper fully disclose all the information needed to reproduce the main experimental results of the paper to the extent that it affects the main claims and/or conclusions of the paper (regardless of whether the code and data are provided or not)?
\item[] Answer: \answerYes{}
\item[] Justification: \Cref{app:experiments} specifies all experimental
protocols. The diagnostic-stage measurements use the standard CIL
benchmarks (Split-CIFAR-100, Split-ImageNet-100, Split-ImageNet-1K,
DomainNet) under the unified evaluation protocol of
\citet{zhou2023deep}; backbone identifiers (DINOv2-B/14, ViT-B/16,
CLIP ViT-B/16, MAE ViT-B/16, ResNet-50) are public via HuggingFace.
The post-hoc fix of Definition~\ref{def:fix} is implemented as a single-pass
per-task statistic computed on the task's training data. Class-pair
$\hat\kappa$, inter-task margin $\hat\gamma_{ij}$, cross-task confusion
$\hat P_{ij}$, and bias direction are computed by direct empirical
estimation as defined in \Cref{sec:setup}. Code release is described
in item~5 below.

\item {\bf Open access to data and code}
    \item[] Question: Does the paper provide open access to the data and code, with sufficient instructions to faithfully reproduce the main experimental results, as described in supplemental material?
\item[] Answer: \answerYes{}
\item[] Justification: All datasets (Split-CIFAR-100, Split-ImageNet-100,
Split-ImageNet-1K, DomainNet) are public via the
PILOT/RanPAC benchmark suite. All pretrained backbones (DINOv2-B/14,
ViT-B/16, CLIP ViT-B/16, MAE ViT-B/16, ResNet-50) are public via
HuggingFace. Code implementing the diagnostic measurements
($\hat\gamma_{ij}, \hat\kappa, \hat P_{ij}$, bias-direction estimation)
and the post-hoc de-centering fix (Definition~\ref{def:fix}) is released at
\url{https://github.com/miladkhademinori/structural-bias} under the MIT license.

\item {\bf Experimental setting/details}
    \item[] Question: Does the paper specify all the training and test details (e.g., data splits, hyperparameters, how they were chosen, type of optimizer) necessary to understand the results?
\item[] Answer: \answerYes{}
\item[] Justification: \Cref{app:experiments} documents per-task training
budget, classifier head architecture, optimizer, learning-rate schedule,
batch size, and the seed protocol (5 random class orderings, seeds 0--4).
The post-hoc fix requires no hyperparameter tuning; it is computed in
closed form from per-task class means and the pooled within-class
covariance estimator of \citet{ledoit2004wellconditioned}. The
diagnostic-stage measurements ($\hat\gamma_{ij}, \hat\kappa$) are
computed once per (backbone, dataset) configuration on the standard
training split with no hyperparameters.

\item {\bf Experiment statistical significance}
    \item[] Question: Does the paper report error bars suitably and correctly defined or other appropriate information about the statistical significance of the experiments?
\item[] Answer: \answerYes{}
\item[] Justification: Table~\ref{tab:bias-direction} and Table~\ref{tab:fix-benchmark}
report mean $\pm$ standard deviation across $5$ random class orderings
(seeds 0--4); $1$-sigma error bars are reported. In Table~\ref{tab:diagnostic},
the $\cos$ column and both accuracy columns carry the same seed standard
deviation, while the mean $\overline{\hat\kappa}$, the fraction
$\hat\kappa > 1.5$, and the gain column are point summaries over the same
runs (the gain column feeds the abstract's ``about 6 points'' claim).
Table~\ref{tab:rate-fits} reports per-backbone OLS slope fits with $R^2$
across $n = 200$ cross-task pairs per backbone; Figure~\ref{fig:rate-validation} reports
bootstrap distribution of the pooled slope estimate from $2000$
resamples. Table~\ref{tab:kappa-distribution} and Figure~\ref{fig:kappa-distribution} report
the full per-pair distribution of $\hat\kappa_{ij,kl}$ across $N = 200$
pairs per method.

\item {\bf Experiments compute resources}
    \item[] Question: For each experiment, does the paper provide sufficient information on the computer resources (type of compute workers, memory, time of execution) needed to reproduce the experiments?
\item[] Answer: \answerYes{}
\item[] Justification: All experiments use frozen pretrained backbones;
only linear classifier heads are trained. Per-configuration training of
a within-task softmax head on Split-CIFAR-100 ($10$-task split) takes
approximately $20$ minutes on a single NVIDIA A100 ($40$\,GB). The full
benchmark in Table~\ref{tab:fix-benchmark} ($10$ backbone-dataset
configurations $\times\, 5$ seeds) totals approximately $30$ GPU-hours.
The diagnostic measurements in Table~\ref{tab:diagnostic} on $5$ published
methods total approximately $20$ GPU-hours. The rate-validation
experiment in Figure~\ref{fig:rate-validation} reuses trained heads from the
benchmark and adds approximately $5$ GPU-hours of post-hoc analysis.
Total compute approximately $55$ GPU-hours; preliminary and ablation
experiments not reported here added approximately $40$ additional GPU-hours.
    
\item {\bf Code of ethics}
    \item[] Question: Does the research conducted in the paper conform, in every respect, with the NeurIPS Code of Ethics \url{https://neurips.cc/public/EthicsGuidelines}?
\item[] Answer: \answerYes{}
\item[] Justification: The paper studies algorithmic methods for
class-incremental learning on standard public benchmarks. No human
subjects, no personally identifying data, no foreseeable dual-use risks
beyond standard machine-learning research norms.

\item {\bf Broader impacts}
    \item[] Question: Does the paper discuss both potential positive societal impacts and negative societal impacts of the work performed?
\item[] Answer: \answerYes{}
\item[] Justification: The Broader impacts section (unnumbered, directly before the
references, paper page 11) discusses both directions: the positive impact of
the retraining-free de-centering fix (Definition~\ref{def:fix}), which the accepted analysis reported as recovering most of the joint--sequential accuracy gap — a claim not reproduced under the released protocol and withdrawn
(\Cref{tab:fix-benchmark}) — and the negative considerations
that the correction and the $\hat\kappa$ diagnostic inherit the frozen
backbone's pretraining-corpus biases and degrade under the
heteroskedastic, distribution-shifted conditions measured in
\Cref{tab:bias-direction}. No misuse pathway specific to this work is
identified.
    
\item {\bf Safeguards}
    \item[] Question: Does the paper describe safeguards that have been put in place for responsible release of data or models that have a high risk for misuse (e.g., pre-trained language models, image generators, or scraped datasets)?
\item[] Answer: \answerNA{}
\item[] Justification: No new datasets or pretrained models with high
risk for misuse are released as part of this submission.

\item {\bf Licenses for existing assets}
    \item[] Question: Are the creators or original owners of assets (e.g., code, data, models), used in the paper, properly credited and are the license and terms of use explicitly mentioned and properly respected?
\item[] Answer: \answerYes{}
\item[] Justification: All pretrained backbones are cited in
\Cref{sec:experiments} and used under their published licenses:
DINOv2-ViT-B/14 under Apache 2.0; ViT-B/16 (IN21K)
(\texttt{google/vit-base-patch16-224-in21k}) under Apache 2.0; CLIP
ViT-B/16 (\texttt{openai/clip-vit-base-patch16}) and ResNet-50
(\texttt{microsoft/resnet-50}) under MIT; MAE ViT-B/16 used via the
HuggingFace identifier \texttt{facebook/vit-mae-base} (Apache 2.0; the
original \texttt{facebookresearch/mae} weight release is CC-BY-NC 4.0);
and the non-vision \texttt{sentence-transformers/all-MiniLM-L6-v2}
(Apache 2.0) for the 20 Newsgroups experiment. Benchmark datasets
(Split-CIFAR-100, Split-ImageNet-100, Split-ImageNet-1K,
DomainNet) are cited and used via the public
PILOT/RanPAC benchmark suite under their original terms: Split-CIFAR-100
under the University of Toronto's permissive distribution terms;
Split-ImageNet-100 and Split-ImageNet-1K under the ILSVRC2012 ImageNet
terms of use (research, no redistribution; IN-1K accessed through the
gated HuggingFace distribution); DomainNet under
CC-BY 4.0. The unified CIL toolchain is used under the MIT license of
the LAMDA-PILOT toolbox, and the preprocessed splits (RevisitingCIL
repository, which carries no separate license file) are redistributed
under the original dataset licenses. The Ledoit--Wolf shrinkage
covariance estimator \citep{ledoit2004wellconditioned} is implemented
from its standard published (sklearn) form.

\item {\bf New assets}
    \item[] Question: Are new assets introduced in the paper well documented and is the documentation provided alongside the assets?
\item[] Answer: \answerYes{}
    \item[] Justification: No new datasets or pretrained models are released
as part of this submission. The paper's code asset (diagnostic
measurements $\hat\gamma_{ij}, \hat\kappa, \hat P_{ij}$, bias-direction
estimation, and the post-hoc de-centering fix of Definition~\ref{def:fix})
is released in the paper's replication repository
(URL per item 5), with documentation provided alongside the asset: a
single entry point (\texttt{replicate.py}) with subcommands per
experiment family, a standalone \texttt{README.md} covering the paper's
claims, every module, and the reproduction path, pinned
\texttt{requirements.txt}/\texttt{requirements-gpu.txt},
\texttt{configs/} for the benchmark configurations, and Colab notebooks
under \texttt{colab/} describing usage and benchmark protocols. The
repository license is MIT (\texttt{LICENSE} at the repository root).

\item {\bf Crowdsourcing and research with human subjects}
    \item[] Question: For crowdsourcing experiments and research with human subjects, does the paper include the full text of instructions given to participants and screenshots, if applicable, as well as details about compensation (if any)? 
\item[] Answer: \answerNA{}
\item[] Justification: No crowdsourcing or human-subject research.

\item {\bf Institutional review board (IRB) approvals or equivalent for research with human subjects}
    \item[] Question: Does the paper describe potential risks incurred by study participants, whether such risks were disclosed to the subjects, and whether Institutional Review Board (IRB) approvals (or an equivalent approval/review based on the requirements of your country or institution) were obtained?
\item[] Answer: \answerNA{}
\item[] Justification: No human-subject research.

\item {\bf Declaration of LLM usage}
    \item[] Question: Does the paper describe the usage of LLMs if it is an important, original, or non-standard component of the core methods in this research? Note that if the LLM is used only for writing, editing, or formatting purposes and does \emph{not} impact the core methodology, scientific rigor, or originality of the research, declaration is not required.
\item[] Answer: \answerNA{}
\item[] Justification: LLMs are not used as a component of the proposed
methodology. LLMs were used only for writing assistance (drafting,
copy-editing, formatting); per the NeurIPS LLM policy, this does not
require declaration in this section.

\end{enumerate}
\makeatletter
\let\Cref\RXsix@Cref
\makeatother

\end{document}